\documentclass[10pt,twocolumn,letterpaper]{article}

\usepackage[pagenumbers]{cvpr}

\usepackage[T1]{fontenc}
\usepackage{cuted}
\usepackage{caption}
\usepackage{multirow}
\usepackage{colortbl}
\definecolor{ourshade}{HTML}{E6EEF6}\definecolor{speedgrey}{HTML}{555555}\definecolor{seqshade}{HTML}{DADADA}
\newcommand{\bc}[2]{\begin{tabular}[t]{@{}c@{}}#1\\[-2.5pt]{\footnotesize\color{speedgrey}#2$\times$}\end{tabular}}
\newcommand{\bcb}[2]{\begin{tabular}[t]{@{}c@{}}\textbf{#1}\\[-2.5pt]{\footnotesize\color{speedgrey}#2$\times$}\end{tabular}}

\newcommand{\nc}{\textemdash}
\newcommand{\qc}[2]{\begin{tabular}[t]{@{}c@{}}#1\\[-2.5pt]{\footnotesize\color{speedgrey}#2}\end{tabular}}
\newcommand{\qcb}[2]{\begin{tabular}[t]{@{}c@{}}\textbf{#1}\\[-2.5pt]{\footnotesize\color{speedgrey}#2}\end{tabular}}

\usepackage{tabularx}
\newcolumntype{Y}{>{\raggedright\arraybackslash}X}

\newcommand{\method}{HINT}
\newcommand{\cache}{HintCache}
\definecolor{devcolor}{RGB}{166,84,0}

\newtheorem{proposition}{Proposition}

\AtEndPreamble{\crefname{claim}{Claim}{Claims}\Crefname{claim}{Claim}{Claims}}

\providecommand{\tablerows}[1]{\csname @@input\endcsname{#1}}
\newcommand{\bodyrows}[2]{\IfFileExists{#1}{\gdef\tablebody{\tablerows{#1}}}{\gdef\tablebody{#2}}}
\newcommand{\bodyextra}[1]{\IfFileExists{#1}{\gdef\tableextra{\midrule\tablerows{#1}}}{\gdef\tableextra{}}}
\newcommand{\fitwidth}[1]{\resizebox{\ifdim\width>\linewidth\linewidth\else\width\fi}{!}{#1}}

\definecolor{cvprblue}{rgb}{0.21,0.49,0.74}
\usepackage[pagebackref,breaklinks,colorlinks,allcolors=cvprblue]{hyperref}

\title{Skip Now, Correct Later: Hindsight Integration for Step-Skipping Diffusion Caching}

\author{Yazan Masoud \qquad Anand Jayarajan \qquad Gennady Pekhimenko\\
NVIDIA\\
{\tt\small ymasoud@nvidia.com}\\[-28pt]}

\begin{document}
\maketitle
\setlength{\stripsep}{9pt plus 3pt minus 3pt}%
\begin{strip}
\centering
\includegraphics[width=\textwidth]{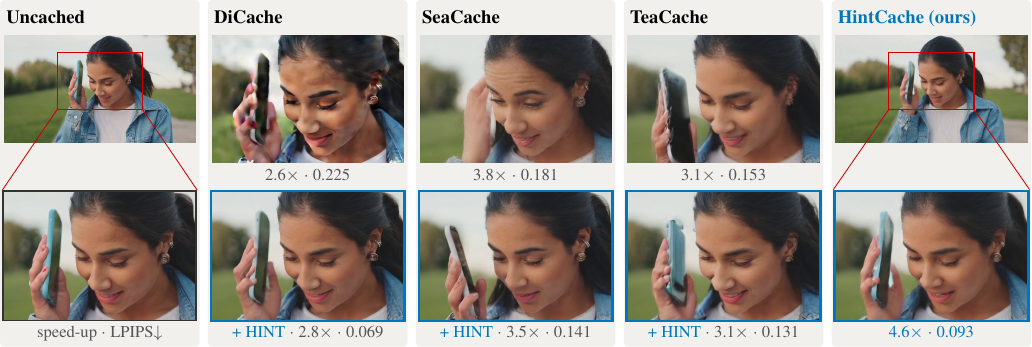}
\captionsetup{hypcap=false}
\captionof{figure}{Step-skipping caching methods break the picture: artifacts appear, objects go missing or change, hands and faces distort. Adding \method{} repairs each, and \cache{} stays faithful at a higher speed-up than all three. One frame of a Wan2.1-14B video.}
\captionsetup{hypcap=true}
\label{fig:teaser}
\end{strip}

\begin{abstract}
Diffusion models underpin state-of-the-art image and video generation, but their iterative sampling remains expensive.
Many caching methods offset the cost of repeated network evaluations by reusing or skipping network outputs, at the price of error that accumulates and samples that drift from their uncached counterparts.
We show that the network outputs already computed during sampling can also correct much of this drift, by re-integrating the skipped steps once the next output arrives.
We call this hindsight integration (\method{}), a training-free correction that plugs into any step-skipping caching method and adds at most $1.4\%$ to generation time.
Building on \method{}, we introduce \cache{}, a caching method that uses the correction to skip more network evaluations, with one tunable hyperparameter and no per-model calibration.
On eight image and video models under Euler and multistep solvers, \method{} improves each of seven existing caching methods on LPIPS, PSNR and SSIM, reducing LPIPS distance to uncached outputs by up to $77\%$.
\cache{} outperforms all seven, with a median $1.5$ to $7.2\times$ lower LPIPS at the same speed-up, and runs up to $7\times$ faster than uncached sampling.
\end{abstract}

\section{Introduction}
\label{sec:intro}

\begin{figure}[t]
  \centering
  \includegraphics[width=\linewidth]{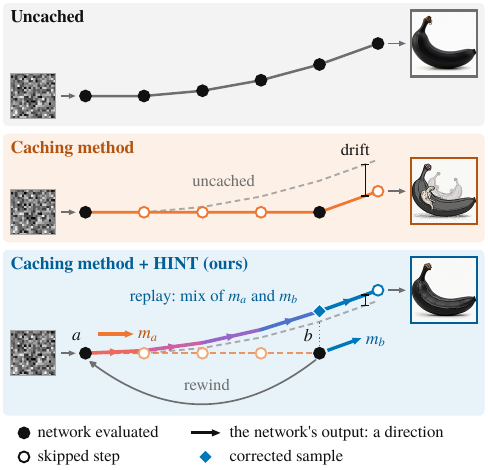}
  \caption{A caching method reuses one network output ($m_a$) and drifts from the uncached run. With the next output ($m_b$), \method{} rewinds to step $a$ and replays with both, ending closer with no extra network evaluation. Schematic.}
  \label{fig:concept}
\end{figure}

Diffusion models generate an image or a video by iteratively denoising random noise, typically over tens of sampling steps.
Each step evaluates a large denoising network on the current sample, and the network's output predicts how the sample should change.
A solver then computes the next sample from this output with a fixed update rule.
The simplest solver, Euler's method~\cite{hairer1993multistep}, uses this output alone.
Multistep solvers~\cite{dpmsolverpp,unipc} also use outputs retained from earlier steps, to estimate how the output is changing and take a more accurate step.
These updates are only weighted sums, so almost all of the generation time is spent evaluating the network.

The network's outputs at consecutive steps are similar, so step-skipping caching methods~\cite{easycache,teacache,magcache,seacache,softcache,taylorseer,dicache} evaluate the full network at only some of the steps.
At the skipped steps, the solver receives an approximation computed from stored (cached) results of earlier evaluations.
This training-free approach accelerates generation severalfold, but the approximation errors accumulate and the generated image or video drifts from the one the model produces without caching (\cref{fig:teaser}).
State-of-the-art methods limit this drift with a decision rule that chooses which steps to skip and with better approximations, from reusing the last output to forecasting the next one from several earlier outputs.
Either way, a skipped step is approximated from results already at hand, before the network's next output exists.
The next evaluation then shows how far the output moved over the skipped steps.
These methods use the new output only for the steps that follow, so the errors already made at the skipped steps remain in the sample (\cref{fig:concept}, middle).

We introduce hindsight integration (\method{}; \cref{fig:concept}, bottom), which uses the new output to go back and correct the skipped steps.
At every network evaluation \method{} saves a copy of the solver's state, which is the current sample and any earlier outputs the solver retains.
When the network is next evaluated, \method{} rewinds the solver to the saved state and replays the skipped steps.
This time each step receives an output interpolated between the two actual outputs, the one before the skipped steps and the one after, in place of the approximation.
For a multistep solver, the interpolated outputs also replace the approximations retained from the skipped steps.
Since cached sampling already computes the two actual outputs, the correction requires no network evaluation of its own.
The only cost is the memory for one saved state and the time to replay the solver's updates.
\method{} has no hyperparameter to tune and leaves the caching method's decision rule and stored results unchanged, and therefore plugs into any step-skipping caching method.

By reducing drift, \method{} allows a caching method to skip more network evaluations at the same fidelity to the uncached output.
Existing methods were not designed to use this margin, and some also need preparation for each new model, such as fitted coefficients~\cite{teacache} or calibrated ratios~\cite{magcache}.
We further introduce \cache{}, a caching method designed around \method{} that needs no such preparation.
\cache{} makes the simplest approximation, reusing the last network output at skipped steps, and relies on \method{} to reduce the resulting drift.
The decision rule compares an estimate of the output's accumulated change~\cite{easycache} with a tolerance set relative to the change measured in the first steps of each run.
A single tunable hyperparameter scales this tolerance and sets the trade-off between speed and fidelity.

We evaluate \method{} and \cache{} with seven existing caching methods~\cite{easycache,teacache,magcache,seacache,softcache,taylorseer,dicache} on eight image and video models, under Euler's method and the multistep solvers UniPC~\cite{unipc} and DPM-Solver++~\cite{dpmsolverpp}.
\method{} improves each of the seven methods on LPIPS~\cite{lpips}, PSNR and SSIM~\cite{ssim}, lowering LPIPS by up to $77\%$.
The correction adds no more than $1.4\%$ to the generation time and $0.82$\,GiB to peak memory.
At the same speed-up, \cache{} has a median $1.5$ to $7.2\times$ lower LPIPS than each of the seven methods, and \cache{}'s median LPIPS stays lower when \method{} is added to these methods.
\cache{} runs up to $7\times$ faster than uncached sampling.

\paragraph{Contributions.}
\begin{itemize}\setlength{\itemsep}{1pt}
  \item We show that the network evaluation that follows skipped steps can be used to go back and correct those steps, and propose hindsight integration (\method{}), a training-free and plug-and-play correction that does so for the Euler, UniPC and DPM-Solver++ solvers without any additional network evaluation.
  \item We propose \cache{}, a caching method designed around \method{}, whose single tunable hyperparameter sets the trade-off between speed and fidelity with no per-model calibration.
  \item On eight image and video models under three solvers, \method{} improves each of seven existing caching methods, and \cache{} outperforms all seven at the same speed-up.
\end{itemize}

\section{Related Work}
\label{sec:related}

\paragraph{Diffusion sampling acceleration.}
Diffusion sampling typically takes tens of steps, each requiring an expensive evaluation of the denoising network~\cite{edm}.
This process can be accelerated by taking fewer steps or by making each step cheaper.
Improved solvers~\cite{ddim,dpmsolver,dpmsolverpp,unipc} reach a given quality in fewer steps, and distillation~\cite{salimans2022progressive,consistency} trains a new model that needs fewer steps.
Quantization~\cite{qdit} makes each step cheaper by lowering the precision of the model's weights and activations.
Caching also makes each step cheaper, by reusing results computed at earlier steps.
Unlike distillation, caching usually requires no training, and unlike quantization it leaves the model unchanged.

\paragraph{Caching-based acceleration.}
Caching methods exploit the similarity between consecutive sampling steps to reuse earlier computations~\cite{deepcache,pab,toca,adacache}.
Among these, step-skipping methods skip the full network evaluation at some steps and give the solver an approximation computed from stored results.
The network evaluation is the expensive part of a step, so skipping it saves most of the step's cost.
Each method pairs a decision rule for when to evaluate the network~\cite{sencache,adaptivediffusion,precisecache,speca,erc} with an approximation for the steps it skips~\cite{spectrum2026,l2p,lesa,foca,predit,abcache,sada,tacache,vde,resilphase,gprefiner,goc,learnibridge}.
Most rules accumulate a cheap estimate of how much the output has changed since the last evaluation and evaluate the network again once it crosses a threshold.
TeaCache~\cite{teacache}, EasyCache~\cite{easycache} and SeaCache~\cite{seacache} derive the estimate from the change in the network's input.
MagCache~\cite{magcache} derives it from the magnitude of the network's residual (output minus input), and DiCache~\cite{dicache} from running only the first layers.
The simplest approximation reuses a stored output or residual.
TaylorSeer~\cite{taylorseer} instead forecasts the network's features (layer outputs) from earlier evaluations, and SoftCache~\cite{softcache} extrapolates the residual.
In these methods a skipped step is settled before the next full network evaluation.

\paragraph{Retrospective correction.}
Outside caching, solver correctors~\cite{unipc,dcsolver} use the next network evaluation to refine a step, but only the step just taken.
Among caching methods, Z-Cache~\cite{zcache} and the concurrent PoSTCache~\cite{postcache} return to skipped steps once the network is next evaluated.
Z-Cache uses the underlying caching method's predictor to revise the features at skipped steps, then re-runs those steps with partial network evaluations.
PoSTCache measures the approximation's error at the next evaluation, adds a weighted share of it to the approximation at each skipped step and re-integrates those steps.
It pairs this correction with an evaluation schedule calibrated offline.

\method{} changes only the solver's state: it interpolates between the two network outputs on either side of the skipped steps and replays those steps with the solver's own update.
It therefore needs no further network evaluation, no predictor and no cached features.
PoSTCache weights its correction by step index, whereas \method{} interpolates by noise level.
Under Euler's method, interpolating at each step's midpoint makes the replay Heun's second-order step (\cref{sec:correction}; ablation in \cref{sec:ablations}).
For multistep solvers, we further show that a reused output leaves the solver's stored outputs stale, and the replay rebuilds them (\cref{sec:analysis}).
\cache{} builds on \method{} with a decision rule that needs no offline schedule and no per-model calibration.

\section{Method}
\label{sec:method}

\begin{figure*}[t]
  \centering
  \IfFileExists{figures/fig_hint_effect_measured.pdf}{\includegraphics[width=\textwidth]{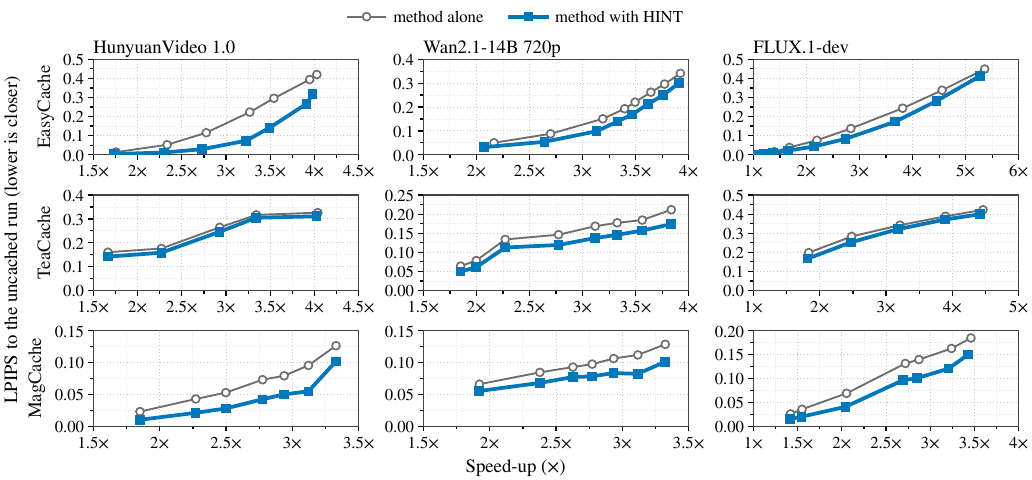}}{\fbox{\parbox[c][1.6cm][c]{0.95\textwidth}{\centering Three existing caching methods alone and with \method{} over their grids on three models, from the evaluation run's records.}}}
  \caption{Adding \method{} to an existing caching method lowers its drift across the method's sweep, with no extra network evaluation. Each point is one setting of the method's parameter. All eight models in \cref{fig:hint-effect-all}.}
  \label{fig:hint-effect}
\end{figure*}

\subsection{Skipping network evaluations}
\label{sec:background}

Sampling starts from noise and lowers the noise level over $N$ steps, $\sigma_0>\sigma_1>\cdots>\sigma_N=0$.
At step $i$ the network is evaluated on the current sample $x_i$ and returns an output $m_i=m(x_i,\sigma_i)$, from which the solver computes the next sample.
When the output is a velocity, it gives the rate at which the sample should change as the noise level changes.
The simplest solver is Euler's method, which follows the velocity~\cite{flowmatching} for one step (flow Euler):
\begin{equation}
  x_{i+1}=x_i+(\sigma_{i+1}-\sigma_i)\,m_i .
  \label{eq:euler}
\end{equation}
\Cref{eq:euler} treats the velocity as constant over the step.

A step-skipping caching method evaluates the network at only some of the steps.
Let $a<b$ be two successive evaluated steps, with $n=b-a-1\ge 1$ skipped steps between them (\cref{fig:concept}).
Between evaluations the solver still updates the sample, using an approximation in place of the network's output.
The simplest approximation reuses $m_a$.
On flow Euler, steps $a$ to $b-1$ then all apply \cref{eq:euler} with the same velocity and add up to one long Euler step from $\sigma_a$ to $\sigma_b$~\cite{autotarget}:
\begin{equation}
  x_b^{-}=x_a+(\sigma_b-\sigma_a)\,m_a ,
  \label{eq:longstep-euler}
\end{equation}
where $x_b^{-}$ is the uncorrected sample at step $b$.
Reuse thus holds the velocity constant over the whole skipped interval, of width $H=\sigma_a-\sigma_b$ and $n+1$ steps long.
This ignores how the velocity changes inside the interval, so the sample drifts from the one that uncached sampling produces.

At step $b$ the network is evaluated again, on $x_b^{-}$, and returns $m_b$.
The cached run uses $m_b$ to continue sampling.
Together, $m_a$ and $m_b$ also show how much the velocity changed over the skipped interval.

\subsection{Hindsight integration (\method{})}
\label{sec:correction}
\label{sec:analysis}

\method{} redoes the interval with a velocity estimate that changes linearly from $m_a$ at $\sigma_a$ to $m_b$ at $\sigma_b$.
Its average over the interval is the average of the two outputs, which gives the corrected sample
\begin{equation}
  x_b^{+}=x_a+\tfrac12(\sigma_b-\sigma_a)(m_a+m_b).
  \label{eq:closedform}
\end{equation}
\Cref{eq:closedform} is Heun's method~\cite{edm}.
Cached sampling has already made the two network evaluations it requires, so the correction needs no evaluation of its own.
For a smooth velocity, the long Euler step of \cref{eq:longstep-euler} departs from the trajectory that exactly follows the velocity by $O(H^2)$ over the interval, and Heun's method by $O(H^3)$~\cite{edm}.

To extend this correction to the multistep solvers and to other caching methods, \method{} replays the interval with the solver's own update.
At each evaluated step it saves the output and the solver's state at the start of the step.
The state is all the solver needs to continue from that step, and for flow Euler it is the sample.
When $m_b$ arrives, \method{} rewinds to the state saved at $a$ and replays steps $i=a,\ldots,b-1$ (\cref{fig:concept}, bottom).
Each replayed step receives the linear estimate at its midpoint $s_i=(\sigma_i+\sigma_{i+1})/2$:
\begin{equation}
  \hat m_i=(1-w_i)\,m_a+w_i\,m_b,\qquad w_i=\frac{s_i-\sigma_a}{\sigma_b-\sigma_a}.
  \label{eq:blend}
\end{equation}
With the midpoints, the replayed steps on flow Euler add up to exactly \cref{eq:closedform} for any step spacing (\cref{sec:proof-quadrature}).
Step $a$ is replayed too, because its update also held $m_a$ constant over its step.
The replayed state replaces the cached one, and step $b$ proceeds from $x_b^{+}$ with $m_b$.
The replay costs $n+1$ solver updates and one saved state.

\paragraph{Multistep solvers.}
\method{} also supports two multistep solvers, UniPC~\cite{unipc} and DPM-Solver++~\cite{dpmsolverpp}.
Where Euler's method assumes that the output stays constant over a step, these solvers in their second-order form estimate how it is changing from the difference between the outputs at the current and the previous step.
They therefore keep a history of earlier outputs, which is part of the solver's state.
Under reuse, the sample again crosses the skipped interval with a constant output, and the history goes stale as well: every entry stored during the interval is computed from the same $m_a$.
When $m_b$ arrives, the difference between the two newest entries is the change across the whole interval.
The solver takes it for the change over one step and so overestimates how fast the output is changing (\cref{sec:proof-unipc}).

Correcting the sample alone would leave this history in place.
The replay rebuilds it along with the sample.
It starts from the state saved at $a$, history included, and the solver stores each $\hat m_i$ of \cref{eq:blend} as it would a network output.
The difference formed at $b$ then no longer spans the interval.

\paragraph{Guard.}
Step $b$ keeps the output $m_b$, which was evaluated at $x_b^{-}$.
This avoids another network evaluation, but a large correction can make $m_b$ inaccurate at the corrected sample.
On flow Euler, \method{} therefore withholds a correction that moves the sample by more than $10\%$ of its $\ell_1$ norm:
\begin{equation}
  \lVert x_b^{+}-x_b^{-}\rVert_1>0.1\,\lVert x_b^{-}\rVert_1 .
  \label{eq:guard}
\end{equation}
On UniPC and DPM-Solver++ the bound is $20\%$ and applies only when $b$ is the run's last step, where large corrections proved harmful.
When a correction is withheld, sampling continues from the cached state.
Both bounds are the same for every model and caching method.

\providecommand{\pluginclaim}{}\IfFileExists{tables/generated/plugin_claim.tex}{\renewcommand{\pluginclaim}{\method{} lowers LPIPS in $36$ of the $38$ cells shown. }
}{}
\begin{table*}[tp]\centering
\caption{\pluginclaim Beneath each LPIPS: the run's speed-up, or with \method{} the change in LPIPS. Bold: lower with \method{}. Dash: no run near that speed-up.}
\label{tab:plugin}
\small\setlength{\tabcolsep}{3.5pt}\renewcommand{\arraystretch}{0.92}
\begin{tabular}{@{}l cc cc @{\hspace{10pt}} cc cc @{\hspace{10pt}} cc cc@{}}
\toprule
 & \multicolumn{4}{c}{HunyuanVideo 1.0} & \multicolumn{4}{c}{Wan2.1-14B 720p} & \multicolumn{4}{c}{FLUX.1-dev} \\
\cmidrule(lr){2-5}\cmidrule(lr){6-9}\cmidrule(lr){10-13}
 & \multicolumn{2}{c}{$\approx$2$\times$} & \multicolumn{2}{c}{$\approx$3$\times$} & \multicolumn{2}{c}{$\approx$2$\times$} & \multicolumn{2}{c}{$\approx$3$\times$} & \multicolumn{2}{c}{$\approx$2$\times$} & \multicolumn{2}{c}{$\approx$3$\times$} \\
\multicolumn{1}{r}{\footnotesize LPIPS$\downarrow$} & alone & +\method{} & alone & +\method{} & alone & +\method{} & alone & +\method{} & alone & +\method{} & alone & +\method{} \\
\midrule
\multicolumn{13}{@{}l}{\footnotesize\emph{Methods that reuse a stored output}} \\
EasyCache & \qc{0.014}{1.76$\times$} & \qcb{0.003}{$-$75\%} & \qc{0.116}{2.78$\times$} & \qcb{0.029}{$-$75\%} & \qc{0.050}{2.17$\times$} & \qcb{0.032}{$-$37\%} & \qc{0.151}{3.19$\times$} & \qcb{0.098}{$-$35\%} & \qc{0.076}{2.20$\times$} & \qcb{0.043}{$-$44\%} & \qc{0.137}{2.84$\times$} & \qcb{0.084}{$-$39\%} \\
MagCache & \qc{0.023}{1.85$\times$} & \qcb{0.010}{$-$56\%} & \qc{0.079}{2.94$\times$} & \qcb{0.050}{$-$37\%} & \qc{0.066}{1.92$\times$} & \qcb{0.055}{$-$16\%} & \qc{0.106}{2.93$\times$} & \qcb{0.084}{$-$21\%} & \qc{0.069}{2.05$\times$} & \qcb{0.041}{$-$41\%} & \qc{0.140}{2.87$\times$} & \qcb{0.100}{$-$28\%} \\
SeaCache & \qc{0.016}{1.77$\times$} & \qcb{0.008}{$-$52\%} & \qc{0.093}{2.76$\times$} & \qcb{0.063}{$-$32\%} & \qc{0.042}{1.98$\times$} & \qcb{0.029}{$-$30\%} & \qc{0.143}{3.08$\times$} & \qcb{0.118}{$-$18\%} & \qc{0.050}{1.82$\times$} & \qcb{0.027}{$-$46\%} & \qc{0.166}{2.97$\times$} & \qcb{0.123}{$-$26\%} \\
TeaCache & \qc{0.176}{2.27$\times$} & \qcb{0.158}{$-$10\%} & \qc{0.265}{2.93$\times$} & \qcb{0.246}{$-$7\%} & \qc{0.078}{2.00$\times$} & \qcb{0.061}{$-$22\%} & \qc{0.168}{3.12$\times$} & \qcb{0.137}{$-$18\%} & \qc{0.198}{1.83$\times$} & \qcb{0.167}{$-$16\%} & \qc{0.342}{3.21$\times$} & \qcb{0.321}{$-$6\%} \\
\addlinespace[2pt]\multicolumn{13}{@{}l}{\footnotesize\emph{Methods that forecast the skipped output}} \\
SoftCache & \qc{0.014}{1.93$\times$} & \qc{0.015}{$+$7\%} & \qc{0.053}{2.76$\times$} & \qcb{0.045}{$-$15\%} & \nc & \nc & \nc & \nc & \qc{0.042}{1.93$\times$} & \qcb{0.038}{$-$8\%} & \qc{0.108}{2.88$\times$} & \qcb{0.096}{$-$11\%} \\
DiCache & \qc{0.022}{1.91$\times$} & \qcb{0.016}{$-$25\%} & \qc{0.068}{3.00$\times$} & \qcb{0.059}{$-$12\%} & \qc{0.057}{1.93$\times$} & \qcb{0.054}{$-$6\%} & \qc{0.128}{3.10$\times$} & \qc{0.142}{$+$12\%} & \qc{0.067}{2.05$\times$} & \qcb{0.060}{$-$11\%} & \qc{0.191}{3.05$\times$} & \qcb{0.180}{$-$6\%} \\
TaylorSeer & \qc{0.340}{1.95$\times$} & \qcb{0.331}{$-$3\%} & \qc{0.419}{2.81$\times$} & \qcb{0.411}{$-$2\%} & \nc & \nc & \nc & \nc & \qc{0.236}{2.27$\times$} & \qcb{0.214}{$-$9\%} & \qc{0.349}{3.01$\times$} & \qcb{0.314}{$-$10\%} \\
\bottomrule
\end{tabular}
\end{table*}

\paragraph{Other caching methods.}
The replay uses only $m_a$, $m_b$ and the saved state, never the approximations a caching method substituted at the skipped steps.
It therefore also applies to methods that reuse a residual or forecast the output.
For methods that forecast, the interpolation is evaluated at each step's noise level $\sigma_i$ instead of its midpoint, which gave lower drift in our experiments.

\subsection{\cache{}}
\label{sec:leapcache}
\label{sec:design}
\label{sec:schedule}

\cache{} reuses the last evaluated output at skipped steps and corrects each skipped interval with \method{}.
That leaves one decision: when to evaluate the network.
\cache{} takes EasyCache's estimate~\cite{easycache} of the output's relative change since the last evaluation,
\begin{equation}
  T_i=T_{i-1}+k\,\frac{\operatorname{mean}\lvert x_i-x_{i-1}\rvert}{\operatorname{mean}\lvert q\rvert},
  \label{eq:rule}
\end{equation}
where $q$ is the last evaluated output and means are taken over tensor entries.
The factor $k$ is the ratio of the output's change to the sample's change between the last two evaluations.
It converts the sample's changes at skipped steps, where the output is not available, into estimated output changes.
Once $T_i$ reaches the tolerance $\tau(\sigma_i)$, the network is evaluated and $T$ resets to zero.
Under classifier-free guidance~\cite{cfg}, a model runs two passes at each evaluation: a prompt pass and an unconditional or negative-prompt pass.
Wherever the rule uses an output, it reads the prompt pass.

EasyCache compares this estimate with a fixed threshold.
\cache{} evaluates the network at the first four steps of every run, and from them measures $u$, the mean relative change between consecutive outputs.
Its tolerance is
\begin{equation}
  \tau(\sigma)=G\,u\,2^{\,p(\sigma)}.
  \label{eq:tolerance}
\end{equation}
The single tunable hyperparameter $G$ sets how much change may accumulate, in units of $u$, so a larger $G$ skips more steps.
Measuring $u$ afresh in each run avoids per-model calibration.
The exponent $p$ rises linearly from $0$ to $1$ as $\sigma$ falls from $0.86$ to $0.60$ and is constant outside this range (sampling starts at $\sigma=1$).
The tolerance therefore doubles late in sampling, where we observed that an error in the output changes the final sample less.

Below $\sigma=0.60$, \cache{} drops the second pass on the two-pass video models, halving the number of network passes at evaluated steps.
This cutoff is limited-interval guidance~\cite{kynkaanniemi2024guidance} with only a lower limit, and with the correction it also lowers drift (\cref{sec:ablations}).

\section{Experiments}
\label{sec:experiments}

\begin{figure*}[t]
  \centering
  \IfFileExists{figures/fig_curves_hosts_measured.pdf}{\includegraphics[width=\textwidth]{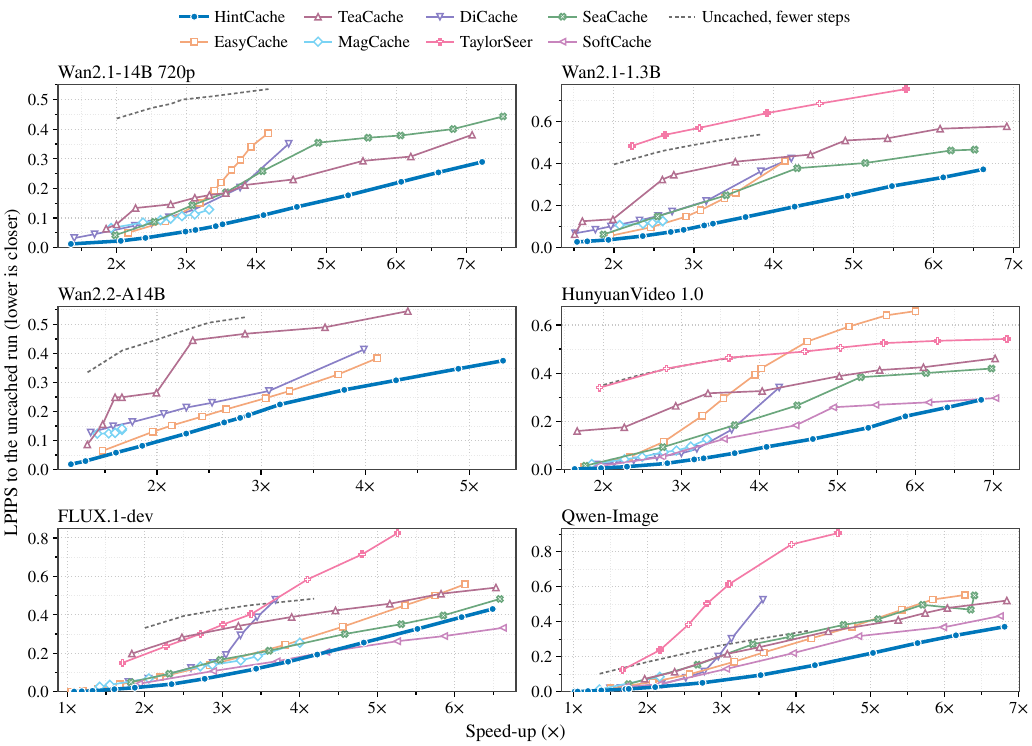}}{\fbox{\parbox[c][1.6cm][c]{0.95\textwidth}{\centering \cache{}'s curve and every existing method's curve on six models, from the evaluation run's records.}}}
  \caption{\cache{} drifts least at matched speed-ups, except for SoftCache on FLUX above $5\times$. All eight models in \cref{fig:curves-hosts-all}.}
  \label{fig:curves-hosts}
\end{figure*}

\subsection{Setup}
\label{sec:setup}

\paragraph{Models and caching methods.}
We evaluate eight models (\cref{tab:models}).
The video models are Wan2.1-1.3B and Wan2.1-14B~\cite{wan2025}, Wan2.2~\cite{wan22}, HunyuanVideo 1.0~\cite{hunyuanvideo}, HunyuanVideo-1.5~\cite{hunyuanvideo15} and MiniMax H3~\cite{minimaxh3}, which also generates audio.
The image models are FLUX.1-dev~\cite{flux2024} and Qwen-Image-2512~\cite{qwenimage}.
The Wan models use UniPC~\cite{unipc} and the rest use flow Euler.
We also run Wan2.1-1.3B under DPM-Solver++~\cite{dpmsolverpp}.

The baselines are seven existing caching methods (each method's models in \cref{tab:supp-ports}).
At skipped steps, EasyCache~\cite{easycache}, TeaCache~\cite{teacache}, MagCache~\cite{magcache} and SeaCache~\cite{seacache} reuse a stored output or residual, while SoftCache~\cite{softcache}, TaylorSeer~\cite{taylorseer} and DiCache~\cite{dicache} forecast features or residuals from earlier steps.
All ports and reimplementations are checked against the released code.
Following the authors' procedures, we fitted TeaCache on four models and constructed MagCache calibration tables on two (\cref{tab:supp-ports}).

\paragraph{Prompts and metrics.}
Prompts come from VBench~\cite{vbench} for video and from DrawBench~\cite{imagen} and PartiPrompts~\cite{parti} for images, $100$ or $200$ per model setting with one seed each (\cref{tab:models}).
We measure fidelity to the uncached output for the same prompt and seed using LPIPS~\cite{lpips} as our primary drift metric, alongside PSNR and SSIM~\cite{ssim}.
We assess quality independently of this reference with VBench for video and ImageReward~\cite{imagereward} and CLIP score~\cite{clip,clipscore} for images.
Speed-up is the ratio of uncached to cached denoising-loop wall-clock time, measured for every run on one NVIDIA B200.
When we compare two runs, we report the mean paired difference across prompts with a $95\%$ bootstrap confidence interval.

\providecommand{\mainclaim}{}\IfFileExists{tables/generated/main_claim.tex}{\renewcommand{\mainclaim}{\cache{} has the lowest LPIPS at every target speed-up on every model. }
}{}
\begin{table*}[t]\centering
\caption{\mainclaim Beneath each LPIPS: the run's speed-up. The quality scores are those of the $\approx3\times$ runs. Bold: best. Darker cells: higher LPIPS. Dash: no run near that speed-up. All models in \cref{tab:supp-bands}.}
\label{tab:main}
\small\setlength{\tabcolsep}{4pt}\renewcommand{\arraystretch}{0.92}
\begin{tabular}{l ccc c @{\hspace{12pt}} ccc c @{\hspace{12pt}} ccc c}
\toprule
\IfFileExists{tables/generated/main_header.tex}{Method & \multicolumn{4}{c}{HunyuanVideo 1.0} & \multicolumn{4}{c}{Wan2.1-14B 720p} & \multicolumn{4}{c}{FLUX.1-dev} \\
\cmidrule(lr){2-5}\cmidrule(lr){6-9}\cmidrule(lr){10-13}
\multicolumn{1}{r}{\begin{tabular}[c]{@{}r@{}}\footnotesize LPIPS$\downarrow$\\[-2.5pt]{\footnotesize\color{speedgrey}speed-up}\end{tabular}} & $\approx$2$\times$ & $\approx$3$\times$ & $\approx$4$\times$ & {\footnotesize VBench$\uparrow$} & $\approx$2$\times$ & $\approx$3$\times$ & $\approx$4$\times$ & {\footnotesize VBench$\uparrow$} & $\approx$2$\times$ & $\approx$3$\times$ & $\approx$4$\times$ & {\footnotesize ImageReward$\uparrow$} \\}{Method & \multicolumn{4}{c}{HunyuanVideo 1.0} & \multicolumn{4}{c}{Wan2.1-14B 720p} & \multicolumn{4}{c}{FLUX.1-dev} \\
\cmidrule(lr){2-5}\cmidrule(lr){6-9}\cmidrule(lr){10-13}
\multicolumn{1}{r}{\begin{tabular}[c]{@{}r@{}}\footnotesize LPIPS$\downarrow$\\[-2.5pt]{\footnotesize\color{speedgrey}speed-up}\end{tabular}} & $\approx$2$\times$ & $\approx$3$\times$ & $\approx$4$\times$ & {\footnotesize VBench$\uparrow$} & $\approx$2$\times$ & $\approx$3$\times$ & $\approx$4$\times$ & {\footnotesize VBench$\uparrow$} & $\approx$2$\times$ & $\approx$3$\times$ & $\approx$4$\times$ & {\footnotesize ImageReward$\uparrow$} \\}
\midrule
Uncached & -- & -- & -- & 0.813 & -- & -- & -- & 0.820 & -- & -- & -- & 0.996 \\
DiCache & \cellcolor{seqshade!4}\bc{0.022}{1.91} & \cellcolor{seqshade!7}\bc{0.068}{3.00} & \cellcolor{seqshade!65}\bc{0.341}{4.26} & 0.811 & \cellcolor{seqshade!8}\bc{0.057}{1.93} & \cellcolor{seqshade!16}\bc{0.128}{3.10} & \cellcolor{seqshade!22}\bc{0.203}{3.77} & 0.818 & \cellcolor{seqshade!15}\bc{0.067}{2.05} & \cellcolor{seqshade!34}\bc{0.191}{3.05} & \cellcolor{seqshade!75}\bc{0.478}{3.69} & 0.954 \\
EasyCache & \cellcolor{seqshade!2}\bc{0.014}{1.76} & \cellcolor{seqshade!19}\bc{0.116}{2.78} & \cellcolor{seqshade!86}\bc{0.420}{4.03} & 0.799 & \cellcolor{seqshade!7}\bc{0.050}{2.17} & \cellcolor{seqshade!22}\bc{0.151}{3.19} & \cellcolor{seqshade!54}\bc{0.341}{3.92} & 0.807 & \cellcolor{seqshade!18}\bc{0.076}{2.20} & \cellcolor{seqshade!20}\bc{0.137}{2.84} & \cellcolor{seqshade!21}\bc{0.244}{3.81} & 1.003 \\
MagCache & \cellcolor{seqshade!5}\bc{0.023}{1.85} & \cellcolor{seqshade!10}\bc{0.079}{2.94} & \nc & 0.808 & \cellcolor{seqshade!10}\bc{0.066}{1.92} & \cellcolor{seqshade!12}\bc{0.106}{2.93} & \nc & 0.817 & \cellcolor{seqshade!15}\bc{0.069}{2.05} & \cellcolor{seqshade!20}\bc{0.140}{2.87} & \cellcolor{seqshade!23}\bc{0.255}{4.00} & 0.995 \\
SeaCache & \cellcolor{seqshade!3}\bc{0.016}{1.77} & \cellcolor{seqshade!13}\bc{0.093}{2.76} & \cellcolor{seqshade!24}\bc{0.185}{3.68} & 0.809 & \cellcolor{seqshade!5}\bc{0.042}{1.98} & \cellcolor{seqshade!20}\bc{0.143}{3.08} & \cellcolor{seqshade!35}\bc{0.259}{4.09} & 0.804 & \cellcolor{seqshade!9}\bc{0.050}{1.82} & \cellcolor{seqshade!27}\bc{0.166}{2.97} & \cellcolor{seqshade!13}\bc{0.213}{3.61} & 0.982 \\
SoftCache & \cellcolor{seqshade!2}\bc{0.014}{1.93} & \cellcolor{seqshade!3}\bc{0.053}{2.76} & \cellcolor{seqshade!9}\bc{0.127}{3.55} & 0.809 & \nc & \nc & \nc & \nc & \cellcolor{seqshade!7}\bc{0.042}{1.93} & \cellcolor{seqshade!11}\bc{0.108}{2.88} & \cellcolor{seqshade!1}\bc{0.158}{3.70} & 0.992 \\
TaylorSeer & \cellcolor{seqshade!97}\bc{0.340}{1.95} & \cellcolor{seqshade!98}\bc{0.419}{2.81} & \cellcolor{seqshade!98}\bc{0.464}{3.61} & 0.794 & \nc & \nc & \nc & \nc & \cellcolor{seqshade!69}\bc{0.236}{2.27} & \cellcolor{seqshade!79}\bc{0.349}{3.01} & \cellcolor{seqshade!100}\bc{0.584}{4.10} & 0.943 \\
TeaCache & \cellcolor{seqshade!49}\bc{0.176}{2.27} & \cellcolor{seqshade!58}\bc{0.265}{2.93} & \cellcolor{seqshade!61}\bc{0.326}{4.04} & \textbf{0.813} & \cellcolor{seqshade!13}\bc{0.078}{2.00} & \cellcolor{seqshade!26}\bc{0.168}{3.12} & \cellcolor{seqshade!24}\bc{0.212}{3.84} & 0.803 & \cellcolor{seqshade!57}\bc{0.198}{1.83} & \cellcolor{seqshade!77}\bc{0.342}{3.21} & \cellcolor{seqshade!54}\bc{0.389}{3.90} & 0.983 \\
\addlinespace[3pt]
Uncached, fewer steps & \cellcolor{seqshade!100}\bc{0.351}{2.00} & \cellcolor{seqshade!100}\bc{0.426}{2.94} & \cellcolor{seqshade!100}\bc{0.472}{3.85} & 0.791 & \cellcolor{seqshade!100}\bc{0.436}{2.00} & \cellcolor{seqshade!100}\bc{0.500}{2.94} & \cellcolor{seqshade!100}\bc{0.536}{4.17} & 0.816 & \cellcolor{seqshade!100}\bc{0.332}{2.00} & \cellcolor{seqshade!100}\bc{0.426}{2.95} & \cellcolor{seqshade!77}\bc{0.484}{4.19} & 0.958 \\
\midrule
\rowcolor{ourshade}\cache{} & \bcb{0.006}{1.97} & \bcb{0.042}{3.16} & \bcb{0.094}{4.09} & 0.810 & \bcb{0.023}{2.06} & \bcb{0.054}{2.99} & \bcb{0.110}{4.10} & \textbf{0.822} & \bcb{0.021}{1.87} & \bcb{0.067}{2.77} & \bcb{0.156}{3.85} & \textbf{1.010} \\
\bottomrule
\end{tabular}
\end{table*}

\paragraph{Protocol.}
To measure \method{}'s effect, each method runs with and without it at the same parameter value, prompt and seed, and makes its own skip decisions both times.
Each method's parameter is swept over a range that includes the authors' value for the model, when available (\cref{tab:supp-values}).

We compare \cache{} at matched speed-ups with the seven caching methods and, as a control, with uncached sampling using fewer steps.
The sweeps trace each method's curve of drift against speed-up, with $G$ as \cache{}'s parameter (\cref{tab:config}).
For each run of an existing method or of the control, we read \cache{}'s drift from its own curve at that speed-up (\cref{sec:supp-setup}).

\cache{} drops the second guidance pass late in sampling (\cref{sec:schedule}) on the video models that use two passes per step: Wan2.1 at both sizes, Wan2.2 and HunyuanVideo-1.5.
The uncached run, the control and the existing methods retain both passes throughout, as released, and \cref{sec:matched} also reports the comparison with the cutoff disabled.

\subsection{Adding \method{} to existing caching methods}
\label{sec:mechanism}

\paragraph{Drift.}
\method{} improves all seven caching methods on LPIPS, PSNR and SSIM (\cref{fig:hint-effect,tab:plugin,tab:mech-range}).
Median LPIPS reductions over parameter values range from $11$ to $25\%$ for methods that reuse outputs or residuals and from $2$ to $7\%$ for those that forecast.
The largest reduction is $77\%$, for EasyCache on HunyuanVideo 1.0 at $2.3\times$ speed-up.

\method{} lowers LPIPS in $311$ of the $332$ swept settings, and the increases in the remaining settings never exceed $0.02$ (\cref{sec:supp-models}).
Under the multistep solvers LPIPS falls in $111$ of $119$ cases, and every exception is a method that forecasts.
On MiniMax H3, \method{} also improves audio fidelity under every method, lowering the log-mel distance to the uncached audio by a median of $16\%$.

\paragraph{Mechanism.}
Fixing a method's skip decisions to those of its run without \method{} changes the LPIPS gain by at most $0.006$ (\cref{sec:supp-models}), so the gain persists without any change in decisions.

The local-error analysis predicts larger drift reductions over wider skipped intervals (\cref{sec:proof-order}).
We test this in otherwise uncached runs that reuse one output over a single interval of one to five skipped steps.
\method{} removes more drift at the widest interval than at one step in $12$ of $13$ combinations of model and starting step (\cref{fig:supp-holdwidth}).

\paragraph{Cost.}
The correction adds at most $1.4\%$ to the denoising loop and $0.82$\,GiB to peak memory (\cref{tab:supp-cost}).

\subsection{Comparison with existing caching methods}
\label{sec:matched}

\paragraph{Drift at matched speed-ups.}
The seven methods have $1.5$ to $7.2$ times \cache{}'s LPIPS at matched speed-ups, at the median over each method's runs (\cref{fig:curves-hosts,tab:main,tab:range}).
On each of LPIPS, PSNR and SSIM, \cache{} outperforms the compared method in $321$ of $323$ comparisons.
The two LPIPS exceptions are SoftCache on FLUX above $5\times$.
With \method{} added to the seven methods, their median LPIPS ratios to \cache{} are still $1.3$ to $6.9$ (\cref{tab:range}).

\cache{} reaches a speed-up of $6\times$ or more on seven of the eight models, and $7.2\times$ on Wan2.1-14B.
With the methods' sweeps extended past their own range to \cache{}'s speeds, it has the lower LPIPS in all $102$ comparisons (\cref{tab:pushed}).
Uncached sampling with fewer steps has $1.8$ to $52$ times \cache{}'s drift at matched speed-ups.

\paragraph{Without the guidance cutoff.}
With the cutoff disabled, at the two tested values of $G$ near $3\times$, \cache{} still has the lower LPIPS in all $46$ comparisons (\cref{tab:cutoff-off}).

\begin{figure*}[t]
  \centering
  \includegraphics[width=\textwidth]{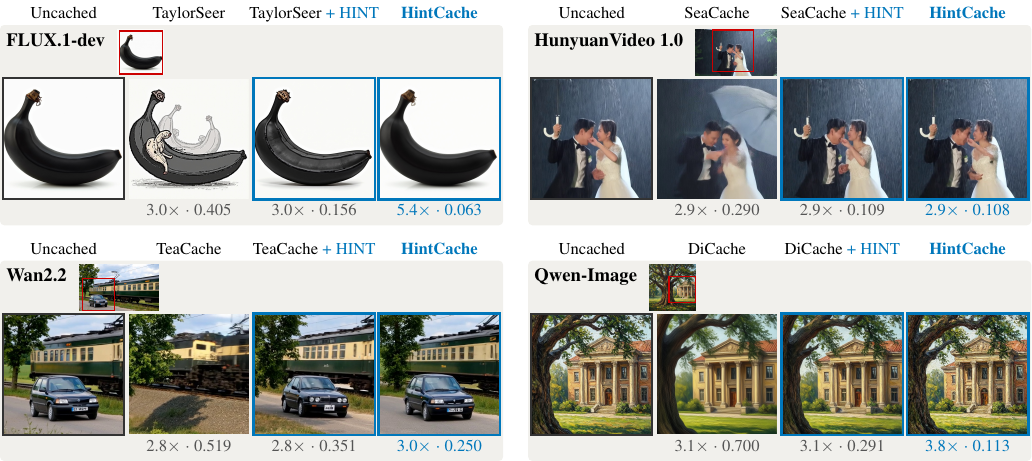}
  \caption{Caching methods can change what a picture shows and degrade its quality: objects vanish or change, a photograph becomes a drawing, detail is lost. \method{} repairs each, and \cache{} stays faithful at the same speed or faster. Beneath: speed-up and LPIPS.}
  \label{fig:qual}
\end{figure*}

\paragraph{Quality and visual comparison.}
At $3\times$ speed-up, \cache{}'s VBench total is within $0.003$ of the uncached model's on HunyuanVideo 1.0 and Wan2.1-14B, and its ImageReward on FLUX is above the uncached model's.
The existing methods lose as much as $0.02$ in VBench total and $0.05$ in ImageReward (\cref{tab:main}).
In \cref{fig:qual}, a caching method changes what the picture shows, \method{} restores it and \cache{} preserves it at the same speed or faster.

\subsection{Ablations}
\label{sec:ablations}

\begin{table}[tp]\centering
\caption{Each component of \cache{} removed or replaced in turn, at $G$ near $3\times$. The difference to the full design is at the same speed-up, or at the same $G$ for the guard and the step-index weights. $\dagger$: both runs at the neighbouring $G$.}
\label{tab:ablation}
\small\setlength{\tabcolsep}{2.4pt}\renewcommand{\arraystretch}{0.92}
\begin{tabular}{l cc @{\hspace{6pt}} cc}
\toprule
Variant & \multicolumn{2}{c}{Wan2.1-1.3B} & \multicolumn{2}{c}{FLUX.1-dev} \\
\cmidrule(lr){2-3}\cmidrule(lr){4-5}
 & Speed-up & \begin{tabular}[c]{@{}c@{}}LPIPS$\downarrow$\\[-2.5pt]{\footnotesize\color{speedgrey}vs.\ full}\end{tabular} & Speed-up & \begin{tabular}[c]{@{}c@{}}LPIPS$\downarrow$\\[-2.5pt]{\footnotesize\color{speedgrey}vs.\ full}\end{tabular} \\
\midrule
\rowcolor{ourshade}\cache{} (full design) & 2.87$\times$ & 0.084 & 3.42$\times$ & 0.117 \\
\midrule
Correction off & 2.97$\times$ & \qc{0.150}{$+$0.057} & 3.50$\times$ & \qc{0.163}{$+$0.037} \\
Guard off & \nc & \nc & 3.44$\times$ & \qc{0.134\rlap{$^\dagger$}}{$+$0.014} \\
Tolerance doubling off & 2.68$\times$ & \qc{0.072}{$-$0.001} & 2.90$\times$ & \qc{0.083}{$+$0.006} \\
Guidance cutoff off & 2.71$\times$ & \qc{0.093}{$+$0.018} & \nc & \nc \\
Step-index weights & 2.87$\times$ & \qc{0.090}{$+$0.005} & 3.43$\times$ & \qc{0.126}{$+$0.008} \\
\bottomrule
\end{tabular}
\end{table}

\Cref{tab:ablation} evaluates the contribution of each component of \cache{}, with more model settings in \cref{tab:ablation-full}.
Unless stated otherwise, we compare each variant with the full design at the variant's speed-up.

\paragraph{The correction.}
At matched speed-up, the correction reduces LPIPS by $0.057$ (over a third) on Wan2.1-1.3B and by $0.037$ (almost a quarter) on FLUX.

\paragraph{The guard.}
Without the guard, LPIPS at the same $G$ rises by $0.014$ on FLUX and by up to $0.038$ at higher speed-ups.
At the setting in \cref{tab:ablation}, the guard withholds about $8\%$ of corrections, mostly in the final interval.

\paragraph{Tolerance doubling.}
Removing tolerance doubling lowers PSNR by $0.3$ to $2.0$\,dB on seven of the eight models and changes LPIPS by at most $0.013$ (\cref{tab:ablation-full}).

\paragraph{The guidance cutoff.}
The cutoff's effect on fidelity depends on the correction.
At fixed $G$, it saves $5$ to $8\%$ of network passes with and without the correction, but LPIPS rises by $0.005$ to $0.024$ without the correction and falls by $0.001$ to $0.014$ with it.
At matched speed-up, enabling the cutoff with the correction lowers LPIPS by $0.013$ to $0.028$.

\paragraph{Midpoint weights.}
Weighting each replayed step by step index, as PoSTCache~\cite{postcache} does, in place of the midpoint of its noise levels (\cref{sec:correction}) raises LPIPS by $0.005$ to $0.008$ at the same $G$, with the skip decisions held fixed.

\section{Conclusion}
\label{sec:conclusion}

\method{} uses the network evaluation that follows a caching method's skipped steps to correct those steps, revising the solver's state without another network evaluation.
On flow Euler, reusing an output across skipped steps amounts to one long step, which the solver can correct once the next output arrives.
On a multistep solver the reused output also leaves the solver's history stale, and replaying the steps rebuilds it.
\method{} improves each of seven existing caching methods on LPIPS, PSNR and SSIM, across eight image and video models under flow Euler and multistep solvers.
LPIPS reductions reach $77\%$, and computing the correction adds at most $1.4\%$ to the generation time.
\cache{} builds on this correction to skip more network evaluations, with a single tunable hyperparameter and no per-model calibration.
\cache{} runs up to $7\times$ faster than uncached sampling and has a median $1.5$ to $7.2\times$ lower LPIPS than each of the seven methods at matched speed-ups.

\section*{LLM Usage Statement}
We used Claude Code (Anthropic) and Codex (OpenAI) under our direction to implement code, execute experiments, aid in searching for related work, draft sections and figures, and polish text.
We guided their work and made the research and design decisions.

\par
{
  \small
  \bibliographystyle{ieeenat_fullname}
  \bibliography{main}
}

\clearpage
\hypersetup{pageanchor=false}
\maketitlesupplementary
\appendix
\crefalias{section}{appendix}\crefalias{subsection}{appendix}
\makeatletter\let\Hy@backout\@gobble\makeatother
\setcounter{figure}{0}\renewcommand{\thefigure}{S\arabic{figure}}\renewcommand{\theHfigure}{S\arabic{figure}}
\setcounter{table}{0}\renewcommand{\thetable}{S\arabic{table}}\renewcommand{\theHtable}{S\arabic{table}}
\setcounter{equation}{0}\renewcommand{\theequation}{S\arabic{equation}}\renewcommand{\theHequation}{S\arabic{equation}}
\newcommand{\mh}[2]{\begin{tabular}[b]{@{}c@{}}\footnotesize #1\\[-1.5pt]\footnotesize #2\end{tabular}}
\newcommand{\modelheads}{\mh{Wan2.1-14B}{720p} & \mh{Wan2.1-}{1.3B} & \mh{Wan2.1-1.3B}{DPM-Solver++} & \mh{Wan2.2-}{A14B} & \mh{HunyuanVideo}{1.0} & \mh{HunyuanVideo-}{1.5} & \mh{MiniMax}{H3} & \mh{FLUX.1-}{dev} & \mh{Qwen-Image-}{2512}}
\newcommand{\modelheadseight}{\mh{Wan2.1-14B}{720p} & \mh{Wan2.1-}{1.3B} & \mh{Wan2.2-}{A14B} & \mh{HunyuanVideo}{1.0} & \mh{HunyuanVideo-}{1.5} & \mh{MiniMax}{H3} & \mh{FLUX.1-}{dev} & \mh{Qwen-Image-}{2512}}
\definecolor{nsgrey}{HTML}{8C8C8C}
\renewcommand{\dbltopfraction}{0.9}\renewcommand{\topfraction}{0.9}\renewcommand{\dblfloatpagefraction}{0.8}\renewcommand{\floatpagefraction}{0.8}
\setcounter{dbltopnumber}{4}
\noindent This supplement gives the setup (\cref{sec:supp-setup}), the compared caching methods (\cref{sec:supp-ports}), the results on every model (\cref{sec:supp-models}), the ablations (\cref{sec:supp-ablations}), the analysis of the correction (\cref{app:proof}) and the release (\cref{sec:supp-release}).

\section{Setup details}
\label{sec:supp-setup}
\label{sec:supp-landmarks}
\label{sec:supp-prompts}

\Cref{tab:config} gives \cache{}'s configuration and \cref{tab:models} the models and their settings.
The negative prompt is the Wan default on the Wan models, a single space on Qwen-Image and none elsewhere.
Wan2.2 switches experts after $26$ of its $40$ steps, with guidance $4$ before and $3$ after.
The shift is the time shift of each model's noise schedule, set from the image size on the two image models, and HunyuanVideo 1.0 and FLUX.1-dev take their guidance scale as an input and run one pass per step.
HunyuanVideo-1.5 and MiniMax H3 run below their default sizes ($848\times 480$ at $121$ frames and $1344\times 768$), and H3's $49$ steps are its default $50$-point grid.
The HunyuanVideo models carry the latent in float32 with a tiled VAE, and every model runs through diffusers 0.40.0 in bfloat16.

\begin{table*}[t]\centering\small\setlength{\tabcolsep}{6pt}
\caption{\cache{}'s configuration, the same on every model. $G$ is the one hyperparameter a user sets.}
\label{tab:config}
\begin{tabularx}{\textwidth}{@{}lY@{}}
\toprule
Component & Setting \\
\midrule
Warm-up & the first four steps evaluate the network \\
Tolerance & $\tau_0=G\,u$ (\cref{eq:tolerance}), with $u$ the mean relative change of the prompt pass's output between consecutive steps among the first four of the run at hand \\
Values of $G$ & 0.06, 0.08, 0.12, 0.16, 0.24, 0.32, 0.48, 0.72, 1.0, 1.5 and 2.1, to 1.5 on Wan2.1-14B, with two to four further values per model, on four models above 2.1 (the dots of \cref{fig:curves-hosts-all}) \\
Tolerance doubling & $\tau_0$ at and above noise level 0.86, a geometric rise to $2\tau_0$ at 0.60, $2\tau_0$ below \\
Guidance cutoff & on the two-pass video models the negative pass is dropped below noise level 0.60 (\cref{sec:schedule}) \\
Guard & the correction is withheld when its relative move exceeds 0.1 on flow Euler; on UniPC and DPM-Solver++ only a correction at the run's last step is checked, against 0.2 \\
Forced evaluations & the final step; any pass with no stored output \\
\bottomrule
\end{tabularx}
\end{table*}

\begin{table*}[t]\centering\small\setlength{\tabcolsep}{7pt}
\caption{The models and their settings. Passes are network evaluations per uncached step.}
\label{tab:models}
\begin{tabular}{@{}lllccccc@{}}
\toprule
Model & Solver & Size & Steps & Shift & Guidance & Passes & Prompts \\
\midrule
Wan2.1-T2V-14B & UniPC & $1280\times720\times81$ & 50 & 5 & 5.0 & 2 & 100 \\
Wan2.1-T2V-1.3B & UniPC & $832\times480\times81$ & 50 & 8 & 6.0 & 2 & 200 \\
\quad under DPM-Solver++ & DPM-Solver++ & $832\times480\times81$ & 50 & 8 & 6.0 & 2 & 200 \\
Wan2.2-T2V-A14B & UniPC & $832\times480\times81$ & 40 & 12 & 4, then 3 & 2 & 100 \\
HunyuanVideo 1.0 & Euler & $960\times544\times129$ & 50 & 7 & 6.0, embedded & 1 & 100 \\
HunyuanVideo-1.5 & Euler & $832\times480\times81$ & 50 & 5 & 6.0 & 2 & 100 \\
MiniMax H3, video and audio & Euler & $960\times544\times124$ & 49 & 12 & distilled & 1 & 100 \\
FLUX.1-dev & Euler & $1024\times1024$ & 50 & dynamic & 3.5 & 1 & 200 \\
Qwen-Image-2512 & Euler & $1328\times1328$ & 50 & dynamic & 4.0 & 2 & 200 \\
\bottomrule
\end{tabular}
\end{table*}

\newcommand{\rh}[1]{\rotatebox{90}{\footnotesize #1}}\newcommand{\on}{$\bullet$}
\IfFileExists{tables/views/ports_marks.tex}{\providecommand{\marksDiCache}{}\renewcommand{\marksDiCache}{\on & \on & \on & \on & \on & \on & \on & \on & \on}%
\providecommand{\marksEasyCache}{}\renewcommand{\marksEasyCache}{\on & \on & \on & \on & \on & \on & \on & \on & \on}%
\providecommand{\marksMagCache}{}\renewcommand{\marksMagCache}{\on & \on & \on & \on & \on & \on & \on & \on & \on}%
\providecommand{\marksSeaCache}{}\renewcommand{\marksSeaCache}{\on & \on &  &  & \on & \on & \on & \on & \on}%
\providecommand{\marksSoftCache}{}\renewcommand{\marksSoftCache}{ &  &  &  & \on & \on & \on & \on & \on}%
\providecommand{\marksTaylorSeer}{}\renewcommand{\marksTaylorSeer}{ & \on & \on &  & \on & \on & \on & \on & \on}%
\providecommand{\marksTeaCache}{}\renewcommand{\marksTeaCache}{\on & \on & \on & \on & \on & \on & \on & \on & \on}%
}{}
\begin{table*}[tp]\centering\small\setlength{\tabcolsep}{3pt}
\caption{The seven caching methods: what a skipped step reuses, the model settings each runs on ($\bullet$) and where its settings come from. The values are in \cref{tab:supp-values}.}
\label{tab:supp-ports}
\begin{tabularx}{\textwidth}{@{}l>{\raggedright\arraybackslash}p{0.23\textwidth} ccccccccc @{\hspace{8pt}}Y@{}}
\toprule
Method & A skipped step reuses & \rh{Wan2.1-14B} & \rh{Wan2.1-1.3B} & \rh{\ \ DPM-Solver++} & \rh{Wan2.2-A14B} & \rh{HunyuanVideo 1.0} & \rh{HunyuanVideo-1.5} & \rh{MiniMax H3} & \rh{FLUX.1-dev} & \rh{Qwen-Image-2512} & Its settings come from \\
\midrule
\multicolumn{12}{@{}l}{\emph{Methods that reuse a stored output}} \\
EasyCache~\cite{easycache} & output minus input, added to the input & \marksEasyCache & the recommended threshold per model; carried over from another model on HunyuanVideo-1.5, MiniMax H3, FLUX and Qwen-Image, where no threshold is published \\
\addlinespace[2pt]
MagCache~\cite{magcache} & the block-stack residual & \marksMagCache & shipped ratios and presets per model; our table by the official calibration on HunyuanVideo-1.5 and MiniMax H3, where none is shipped, with HunyuanVideo 1.0's skip limit and retention \\
\addlinespace[2pt]
SeaCache~\cite{seacache} & the block-stack residual & \marksSeaCache & the thresholds its paper or code use; carried over from HunyuanVideo 1.0 on HunyuanVideo-1.5 and MiniMax H3 and from FLUX on Qwen-Image \\
\addlinespace[2pt]
TeaCache~\cite{teacache} & the block-stack residual & \marksTeaCache & shipped polynomial per model; our fit by the authors' recipe on Wan2.2, HunyuanVideo-1.5, MiniMax H3 and Qwen-Image, where none is shipped, with a ten-step warm-up on HunyuanVideo-1.5 \\
\addlinespace[4pt]
\multicolumn{12}{@{}l}{\emph{Methods that forecast the skipped output}} \\
SoftCache~\cite{softcache} & the stack residual, extrapolated along its last two anchors, with a cached step jumping past scheduled nodes & \marksSoftCache & $\tau$ with the official $\beta$ rule \\
\addlinespace[2pt]
DiCache~\cite{dicache} & two past residuals, extrapolated with a probe & \marksDiCache & the thresholds its paper and released scripts use; carried over on Wan2.1-14B, Wan2.2, HunyuanVideo-1.5, MiniMax H3 and Qwen-Image \\
\addlinespace[2pt]
TaylorSeer~\cite{taylorseer} & a first-order forecast of block features, the released code's order & \marksTaylorSeer & forecast interval $N$ with the released code's warm-up, both carried over on HunyuanVideo-1.5, MiniMax H3 and Qwen-Image \\
\bottomrule
\end{tabularx}
\end{table*}

\paragraph{Comparing at the same speed-up.}
Each method's curve, drawn for LPIPS in \cref{fig:curves-hosts,fig:curves-hosts-all}, is its mean LPIPS, PSNR and SSIM against its mean speed-up at each parameter value.
A table at a target speed-up prints each method's measured run nearest it, with that run's own speed-up, when one lies within half a unit.
The comparisons at the same speed-up (\cref{tab:range}) take each run of an existing method inside \cache{}'s range of speed-ups and read \cache{}'s curve at that run's speed-up, interpolating linearly between its two neighbouring runs.
The last column of its panel (a) is the largest speed-up at which \cache{}'s curve is at or below the method's LPIPS, over the method's speed-up.
The same-speed-up columns of \cref{tab:ablation-full} read the full design at each variant's speed-up, as \cref{tab:ablation} does: per prompt, along the full design's runs at every value of $G$, linearly in log speed-up.
The guard and the step-index weights leave the speed-up within $1\%$, and for these two \cref{tab:ablation} prints the difference at the same $G$.
Panel (b) of \cref{tab:cutoff-off} reads \cache{} per prompt in the same way, at each method's speed-up and inside \cache{}'s range.

\paragraph{The skip rule.}
With $q$ and $x$ the prompt pass's output and input at its latest evaluation and $q'$ and $x'$ at the one before, the sensitivity of \cref{eq:rule} is
\begin{equation}
  k=\frac{\operatorname{mean}\lvert q-q'\rvert}{\operatorname{mean}\lvert x-x'\rvert},
  \label{eq:rule-k}
\end{equation}
and $u$ (\cref{eq:tolerance}) averages $\operatorname{mean}\lvert q-q'\rvert/\operatorname{mean}\lvert q'\rvert$ over the first four steps.
After a correction the rule measures its next input change from $x_b^{-}$, the latent the network saw, so that change includes the correction's own move.
One decision serves both guidance passes, and on MiniMax H3 the rule reads the video latent.

\paragraph{Guidance.}
On the two-pass video models \cache{} drops the negative pass below noise level $0.60$ (\cref{sec:schedule}), and Qwen-Image keeps both passes.
The one interval that crosses $0.60$ is re-integrated between a guided output and a prompt-pass one.

\paragraph{Audio.}
On MiniMax H3 the audio latent is reused and re-integrated over the same intervals as the video latent, and the guard decides for each latent on its own.

\paragraph{Prompts.}
Video prompts are a stratified draw from VBench's $944$ distinct prompts.
FLUX uses the $200$ DrawBench prompts, and Qwen-Image $200$ of the $1{,}632$ PartiPrompts~\cite{parti}.

\paragraph{Timing.}
Every run is timed on the same NVIDIA B200 and environment as its uncached run, under device synchronization after a warm-up.
Speed-up is the ratio of the two denoising-loop times.
Over the whole run, with text encoding and decoding, \cache{} is $2.6$ to $2.9$ times faster at its setting nearest $3\times$ and $5.0$ to $7.0$ times faster at its fastest setting.

\paragraph{Metrics.}
LPIPS~\cite{lpips} (version 0.1.4, AlexNet) is computed against the same-seed uncached output on lossless decoded frames and averaged over frames.
PSNR and SSIM~\cite{ssim} are per frame on $8$-bit RGB, and MiniMax H3's audio is scored by the log-mel distance to the uncached audio.
An output identical to its reference has no PSNR and counts as $60$\,dB, above every measured value.
VBench~\cite{vbench} is scored in all sixteen dimensions on each video setting's own prompts, at one seed, so its total is over those prompts and not the suite's.
On the image models we score ImageReward~\cite{imagereward} and CLIP score~\cite{clip,clipscore}, $100$ times the cosine similarity of OpenAI CLIP ViT-L/14's image and text embeddings, clipped at zero.
Paired differences carry $95\%$ percentile intervals from $10{,}000$ resamples of the prompts.

\section{Baseline ports}
\label{sec:supp-ports}

Every compared method runs in the same pipeline as \cache{}, with the same uncached run and timer (\cref{tab:supp-ports}), and \cref{tab:supp-values} gives the values of its sweep.
All seven are our implementations, written from the methods' papers and released code.
MagCache on Qwen-Image runs at its shipped preset alone.
TaylorSeer does not run on Wan2.1-14B and Wan2.2, where it would need $346$\,GiB and $150$\,GiB of memory.
SoftCache steps with Euler's method and does not run on the Wan models, which use multistep solvers, and SeaCache was not run on Wan2.2 or under DPM-Solver++.
\method{} acts only where a caching method evaluates the whole network on every guidance pass, and a step at which it runs a probe alone counts as skipped.
DiCache decides each guidance pass on its own and at some steps runs one pass and reuses the other; \method{} leaves any skipped interval that contains such a step uncorrected.
The control is uncached sampling at five or six lower step counts per model, from $37$ down to $12$ ($11$ on MiniMax H3).

\begin{table*}[tp]\centering\small\setlength{\tabcolsep}{5pt}
\caption{The parameter of each compared caching method on each model. Bold: the value the method's paper or code uses for the model or, where none is published, the one carried over from another model or set after fitting or calibrating the method by its authors' procedure (\cref{tab:supp-ports}). Beneath it: the range of the sweep. Wan2.1-1.3B runs the same values under both solvers.}
\label{tab:supp-values}
\begin{tabular}{@{}l cccccccc@{}}
\toprule
Method & \modelheadseight \\
\midrule
DiCache & \qcb{0.08}{0.04--0.55} & \qcb{0.08}{0.04--0.3} & \qcb{0.08}{0.04--0.3} & \qcb{0.1}{0.06--0.45} & \qcb{0.1}{0.06--0.45} & \qcb{0.1}{0.06--0.45} & \qcb{0.4}{0.075--0.8} & \qcb{0.4}{0.075--0.8} \\
EasyCache & \qcb{0.05}{0.03--0.3} & \qcb{0.05}{0.03--0.2} & \qcb{0.06}{0.03--0.2} & \qcb{0.025}{0.015--0.085} & \qcb{0.05}{0.03--0.2} & \qcb{0.05}{0.03--0.21} & \qcb{0.025}{0.015--0.5} & \qcb{0.025}{0.015--0.1} \\
MagCache & \qcb{0.24}{0.06--1.2} & \qcb{0.12}{0.06--0.36} & \qcb{0.06}{0.03--0.36} & \qcb{0.24}{0.06--1.2} & \qcb{0.034}{0.034--0.513} & \qcb{0.194}{0.027--0.5} & \qcb{0.24}{0.02--0.36} & \qcb{0.06}{\,} \\
SeaCache & \qcb{0.2}{0.2--0.6} & \qcb{0.2}{0.2--0.5} & \nc & \qcb{0.2}{0.2--0.8} & \qcb{0.2}{0.16--0.6} & \qcb{0.2}{0.2--0.6} & \qcb{0.3}{0.21--0.9} & \qcb{0.3}{0.3--1.05} \\
SoftCache & \nc & \nc & \nc & \qcb{0.5}{0.18--1.3} & \qcb{0.5}{0.114--1.3} & \qcb{0.5}{0.3--1.3} & \qcb{0.5}{0.15--1.1} & \qcb{0.5}{0.2--1.1} \\
TaylorSeer & \nc & \qcb{5}{3--5} & \nc & \qcb{5}{2--6} & \qcb{5}{2--5} & \qcb{5}{2--5} & \qcb{6}{2--6} & \qcb{6}{2--6} \\
TeaCache & \qcb{0.1, 0.2}{0.08--0.3} & \qcb{0.08}{0.05--0.2} & \qcb{0.259}{0.241--0.484} & \qcb{0.15}{0.1--0.3} & \qcb{0.216}{0.111--1.429} & \qcb{0.15}{0.1--0.35} & \qcb{0.6}{0.25--1} & \qcb{0.6}{0.18--1} \\
\bottomrule
\end{tabular}
\end{table*}

\paragraph{Agreement with the official code.}
We compared the skip decisions of six implementations with their official code's on Wan2.1-1.3B, and those of EasyCache, TeaCache, MagCache and DiCache also on HunyuanVideo 1.0.
MagCache, TaylorSeer and SeaCache reproduce every decision, and TeaCache every decision in $14$ of its $18$ runs.
Where a run of TeaCache, EasyCache or DiCache differs, the difference usually comes from a single decision that flips at its threshold and shifts the evaluations that follow.
SoftCache was checked against the official code's own run on FLUX.

\section{Results on every model setting}
\label{sec:supp-models}
\label{sec:supp-qualitative}
\providecommand{\mechunchanged}{0}\providecommand{\mechunchangedreasons}{}\IfFileExists{tables/generated/mech_unchanged.tex}{\providecommand{\mechunchanged}{}\renewcommand{\mechunchanged}{0}
\providecommand{\mechunchangedsettings}{}\renewcommand{\mechunchangedsettings}{}
\providecommand{\mechunchangedreasons}{}\renewcommand{\mechunchangedreasons}{}
}{}
\providecommand{\cutoffoffcompared}{?}\providecommand{\cutoffoffahead}{?}\providecommand{\cutoffmatchedcompared}{0}\providecommand{\cutoffmatchedahead}{?}\providecommand{\cutoffmatchedminspeedgain}{?}\providecommand{\cutoffmatchedmaxspeedgain}{?}\providecommand{\cutoffmatchedmaxlpipsrise}{?}\providecommand{\cutoffmatchedabovezero}{0}\IfFileExists{tables/generated/cutoff_off_values.tex}{\providecommand{\cutoffoffcompared}{}\renewcommand{\cutoffoffcompared}{46}
\providecommand{\cutoffoffahead}{}\renewcommand{\cutoffoffahead}{46}
\providecommand{\cutoffoffminratio}{}\renewcommand{\cutoffoffminratio}{1.0779}
\providecommand{\cutoffoffpushedcompared}{}\renewcommand{\cutoffoffpushedcompared}{2}
\providecommand{\cutoffoffpushedahead}{}\renewcommand{\cutoffoffpushedahead}{2}
\providecommand{\cutoffoffpushedminratio}{}\renewcommand{\cutoffoffpushedminratio}{2.4550}
}{}\IfFileExists{tables/generated/cutoff_matched_values.tex}{\providecommand{\cutoffmatchedcompared}{}\renewcommand{\cutoffmatchedcompared}{27}%
\providecommand{\cutoffmatchedahead}{}\renewcommand{\cutoffmatchedahead}{27}%
\providecommand{\cutoffmatchedmedianratio}{}\renewcommand{\cutoffmatchedmedianratio}{1.7442}%
\providecommand{\cutoffmatchedminratio}{}\renewcommand{\cutoffmatchedminratio}{1.1708}%
\providecommand{\cutoffmatchedminspeedgain}{}\renewcommand{\cutoffmatchedminspeedgain}{4}%
\providecommand{\cutoffmatchedmaxspeedgain}{}\renewcommand{\cutoffmatchedmaxspeedgain}{25}%
\providecommand{\cutoffmatchedmaxlpipsrise}{}\renewcommand{\cutoffmatchedmaxlpipsrise}{0.018}%
\providecommand{\cutoffmatchedabovezero}{}\renewcommand{\cutoffmatchedabovezero}{27}%
}{}
\providecommand{\dashmain}{}\providecommand{\dashplugin}{}\providecommand{\dashbands}{}\IfFileExists{tables/generated/dash_reasons.tex}{\renewcommand{\dashmain}{A dash marks a speed the method cannot reach: MagCache is capped by its shipped skip limit (K $6$, retention $0.2$) at $3.33\times$ (HunyuanVideo 1.0); MagCache is capped by its shipped skip limit (K $6$, retention $0.2$) at $3.32\times$ (Wan2.1-14B); SoftCache steps with Euler's method and is not defined on a multistep solver (Wan2.1-14B); TaylorSeer's feature cache does not fit one GPU (Wan2.1-14B). }
\renewcommand{\dashplugin}{A dash marks a speed the method cannot reach: SoftCache steps with Euler's method and is not defined on a multistep solver (Wan2.1-14B); TaylorSeer's feature cache does not fit one GPU (Wan2.1-14B). }
\renewcommand{\dashbands}{A dash marks a speed the method cannot reach: SeaCache was not run on this setting (Wan2.1-1.3B under DPM-Solver++ and Wan2.2-A14B); TaylorSeer's feature cache does not fit one GPU (Wan2.1-14B and Wan2.2-A14B); SoftCache steps with Euler's method and does not take two experts (Wan2.2-A14B); MagCache is capped by its shipped skip limit (K $2$) at $1.69\times$ (Wan2.2-A14B); DiCache is capped by its retained steps and the probe it runs at every step at $4.26\times$ (HunyuanVideo 1.0); EasyCache is capped by its $10$ forced warm-up steps and forced last step at $4.48\times$ (HunyuanVideo-1.5); TeaCache is capped by its $10$ forced warm-up steps at $4.46\times$ (HunyuanVideo-1.5); MagCache is capped by its shipped skip limit (K $2$, retention $0.2$) at $2.17\times$ (Qwen-Image-2512); MagCache is capped by its skip limit (K $6$, retention $0.2$) at $3.45\times$ (MiniMax H3); DiCache is capped by its retained steps and the probe it runs at every step at $3.70\times$ (FLUX.1-dev); DiCache is capped by its retained steps and the probe it runs at every step at $3.80\times$ (Qwen-Image-2512); EasyCache is capped by its $10$ forced warm-up steps and forced last step at $4.38\times$ (MiniMax H3). }
}{}
\providecommand{\mechpushedsettings}{0}\providecommand{\mechpushedunchanged}{0}\providecommand{\mechpushedunchangedreasons}{}\IfFileExists{tables/generated/mech_pushed.tex}{\providecommand{\mechpushedsettings}{}\renewcommand{\mechpushedsettings}{116}
\providecommand{\mechpushedlowered}{}\renewcommand{\mechpushedlowered}{93}
\providecommand{\mechpushedunchanged}{}\renewcommand{\mechpushedunchanged}{9}
\providecommand{\mechpushedraised}{}\renewcommand{\mechpushedraised}{14}
\providecommand{\mechpushedmedian}{}\renewcommand{\mechpushedmedian}{3}
\providecommand{\mechpushedunchangedreasons}{}\renewcommand{\mechpushedunchangedreasons}{in $5$ no evaluation follows the method's skipped steps and in $4$ the guard rejects every correction}
}{}\IfFileExists{tables/generated/range_pushed.tex}{\providecommand{\rangepushedruns}{}\renewcommand{\rangepushedruns}{102}
\providecommand{\rangepushedaheadlpips}{}\renewcommand{\rangepushedaheadlpips}{102}
\providecommand{\rangepushedaheadpsnr}{}\renewcommand{\rangepushedaheadpsnr}{100}
\providecommand{\rangepushedaheadssim}{}\renewcommand{\rangepushedaheadssim}{102}
\providecommand{\rangepushedmedian}{}\renewcommand{\rangepushedmedian}{1.7846}
}{}
\IfFileExists{tables/generated/cost_values.tex}{\providecommand{\costmemoryscope}{}\renewcommand{\costmemoryscope}{the whole pipeline call}%
\providecommand{\costpairs}{}\renewcommand{\costpairs}{225}%
\providecommand{\costshare}{}\renewcommand{\costshare}{1.33}%
\providecommand{\costsharemethod}{}\renewcommand{\costsharemethod}{TaylorSeer}%
\providecommand{\costsharevalue}{}\renewcommand{\costsharevalue}{24}%
\providecommand{\costsharemodel}{}\renewcommand{\costsharemodel}{FLUX.1-dev}%
\providecommand{\costmemory}{}\renewcommand{\costmemory}{0.81}%
\providecommand{\costmemorymethod}{}\renewcommand{\costmemorymethod}{MagCache}%
\providecommand{\costmemoryvalue}{}\renewcommand{\costmemoryvalue}{0.06}%
\providecommand{\costmemorymodel}{}\renewcommand{\costmemorymodel}{Wan2.1-14B}%
}{}\providecommand{\costpairs}{?}\providecommand{\costshare}{?}\providecommand{\costsharemethod}{?}\providecommand{\costsharevalue}{?}\providecommand{\costsharemodel}{?}\providecommand{\costmemory}{?}\providecommand{\costmemorymethod}{?}\providecommand{\costmemoryvalue}{?}\providecommand{\costmemorymodel}{?}
\providecommand{\audioclaim}{}\IfFileExists{tables/generated/audio_claim.tex}{\renewcommand{\audioclaim}{On MiniMax H3, whose audio stream is re-integrated beside the video stream that makes the skip decisions, \method{} also lowers the log-mel distance to the uncached audio in $42$ of $44$ cases, by a median $16$ percent. }
}{}
\IfFileExists{tables/generated/taylorseer_retimed_values.tex}{\providecommand{\taylorseerretimedprinted}{}\renewcommand{\taylorseerretimedprinted}{7.23}%
\providecommand{\taylorseerretimedprintedone}{}\renewcommand{\taylorseerretimedprintedone}{7.2}%
\providecommand{\taylorseerretimedmedian}{}\renewcommand{\taylorseerretimedmedian}{5.49}%
\providecommand{\taylorseerretimedmedianone}{}\renewcommand{\taylorseerretimedmedianone}{5.5}%
\providecommand{\taylorseerretimedpoints}{}\renewcommand{\taylorseerretimedpoints}{29}%
\providecommand{\taylorseerretimedlower}{}\renewcommand{\taylorseerretimedlower}{29}%
\providecommand{\taylorseerretimedpointsprinted}{}\renewcommand{\taylorseerretimedpointsprinted}{29}%
\providecommand{\taylorseerretimedrangechanges}{}\renewcommand{\taylorseerretimedrangechanges}{0}%
\providecommand{\taylorseerretimedfactormin}{}\renewcommand{\taylorseerretimedfactormin}{1.01}%
\providecommand{\taylorseerretimedfactormax}{}\renewcommand{\taylorseerretimedfactormax}{3.28}%
\providecommand{\taylorseerretimedcontrolmin}{}\renewcommand{\taylorseerretimedcontrolmin}{1.00}%
\providecommand{\taylorseerretimedcontrolmax}{}\renewcommand{\taylorseerretimedcontrolmax}{1.01}%
\providecommand{\taylorseerretimedarms}{}\renewcommand{\taylorseerretimedarms}{105}%
\providecommand{\taylorseerretimedruns}{}\renewcommand{\taylorseerretimedruns}{1580}%
\providecommand{\taylorseerretimedprompts}{}\renewcommand{\taylorseerretimedprompts}{20}%
\providecommand{\taylorseerretimedleftout}{}\renewcommand{\taylorseerretimedleftout}{0}%
\providecommand{\taylorseerretimedlowest}{}\renewcommand{\taylorseerretimedlowest}{1.5}%
\providecommand{\taylorseerretimedupper}{}\renewcommand{\taylorseerretimedupper}{5.5}%
\providecommand{\taylorseerretimeduppermethod}{}\renewcommand{\taylorseerretimeduppermethod}{TaylorSeer}%
\providecommand{\taylorseerretimedonlymedian}{}\renewcommand{\taylorseerretimedonlymedian}{6.39}%
\providecommand{\taylorseerretimedonlymedianone}{}\renewcommand{\taylorseerretimedonlymedianone}{6.4}%
\providecommand{\taylorseercorrectedruns}{}\renewcommand{\taylorseercorrectedruns}{5200}%
\providecommand{\taylorseercorrectedprompts}{}\renewcommand{\taylorseercorrectedprompts}{200}%
\providecommand{\taylorseercorrectedlpipschange}{}\renewcommand{\taylorseercorrectedlpipschange}{0.003}%
\providecommand{\taylorseercorrectedlpipschangehint}{}\renewcommand{\taylorseercorrectedlpipschangehint}{0.003}%
\providecommand{\taylorseercorrectedbelow}{}\renewcommand{\taylorseercorrectedbelow}{0}%
\providecommand{\taylorseercorrectedcompared}{}\renewcommand{\taylorseercorrectedcompared}{12}%
\providecommand{\taylorseercorrectedcontrolmin}{}\renewcommand{\taylorseercorrectedcontrolmin}{1.00}%
\providecommand{\taylorseercorrectedcontrolmax}{}\renewcommand{\taylorseercorrectedcontrolmax}{1.01}%
}{}\providecommand{\taylorseerretimedmedianone}{?}\providecommand{\taylorseerretimedprintedone}{?}\providecommand{\taylorseerretimedlower}{?}\providecommand{\taylorseerretimedpoints}{?}\providecommand{\taylorseercorrectedlpipschange}{?}
\IfFileExists{tables/generated/same_steps_values.tex}{\providecommand{\samestepspairs}{}\renewcommand{\samestepspairs}{70}
\providecommand{\samestepsbelow}{}\renewcommand{\samestepsbelow}{64}
\providecommand{\samestepsspanning}{}\renewcommand{\samestepsspanning}{5}
\providecommand{\samestepsabove}{}\renewcommand{\samestepsabove}{1}
\providecommand{\samestepsowncompared}{}\renewcommand{\samestepsowncompared}{35}
\providecommand{\samestepsowngap}{}\renewcommand{\samestepsowngap}{0.0057}
}{}
\IfFileExists{tables/generated/mech_speed_values.tex}{\providecommand{\mechspeedcount}{}\renewcommand{\mechspeedcount}{332}%
\providecommand{\mechspeedmedian}{}\renewcommand{\mechspeedmedian}{-0.3}%
\providecommand{\mechspeedmedianabs}{}\renewcommand{\mechspeedmedianabs}{0.3}%
\providecommand{\mechspeedmin}{}\renewcommand{\mechspeedmin}{-6.2}%
\providecommand{\mechspeedminabs}{}\renewcommand{\mechspeedminabs}{6.2}%
\providecommand{\mechspeedmax}{}\renewcommand{\mechspeedmax}{+2.4}%
\providecommand{\mechspeedwithinone}{}\renewcommand{\mechspeedwithinone}{251}%
\providecommand{\mechspeedslowerthree}{}\renewcommand{\mechspeedslowerthree}{17}%
}{}\providecommand{\mechspeedcount}{?}\providecommand{\mechspeedmedianabs}{?}\providecommand{\mechspeedminabs}{?}
\providecommand{\samestepsbelow}{?}\providecommand{\samestepspairs}{?}\providecommand{\samestepsowngap}{?}
\providecommand{\mechclaim}{}\IfFileExists{tables/generated/mech_claim.tex}{\renewcommand{\mechclaim}{\method{} lowers LPIPS in $311$ of $332$ cases, by up to $77$ percent. }
}{}
\begin{table*}[tp]\centering\small
\caption{\mechclaim (a) Over the models each caching method runs on and its whole sweep: the parameter values run with and without \method{}, how many of them \method{} improves on each metric, the median share of the method's LPIPS it removes and the largest share, with its speed-up. (b) Per model setting: the median share of LPIPS removed and, beneath it, the values at which LPIPS falls of those run.}
\label{tab:mech-range}
(a) All models\\[3pt]
\setlength{\tabcolsep}{7pt}
\begin{tabular}{@{}l r rrr r l@{}}
\toprule
 & & \multicolumn{3}{c}{improved, of the values} & \multicolumn{2}{c}{share of LPIPS removed} \\
\cmidrule(lr){3-5}\cmidrule(l){6-7}
Method & values & LPIPS & PSNR & SSIM & median & largest \\
\midrule
DiCache & 65 & 59 & 63 & 57 & 5\% & 45\% {\color{speedgrey}at 3.0$\times$} \\
EasyCache & 64 & 64 & 63 & 64 & 25\% & 77\% {\color{speedgrey}at 2.3$\times$} \\
MagCache & 49 & 48 & 47 & 43 & 18\% & 56\% {\color{speedgrey}at 1.9$\times$} \\
SeaCache & 30 & 30 & 26 & 26 & 19\% & 52\% {\color{speedgrey}at 1.8$\times$} \\
SoftCache & 38 & 32 & 33 & 29 & 7\% & 40\% {\color{speedgrey}at 4.8$\times$} \\
TaylorSeer & 29 & 22 & 17 & 16 & 2\% & 19\% {\color{speedgrey}at 2.8$\times$} \\
TeaCache & 57 & 56 & 52 & 52 & 11\% & 42\% {\color{speedgrey}at 2.4$\times$} \\
\bottomrule
\end{tabular}

\vspace{10pt}
(b) Per model setting\\[3pt]
\setlength{\tabcolsep}{4pt}\renewcommand{\arraystretch}{0.92}
\begin{tabular}{@{}l ccccccccc@{}}
\toprule
Method & \modelheads \\
\midrule
DiCache & \qc{5\%}{5/8} & \qc{5\%}{6/7} & \qc{4\%}{6/7} & \qc{3\%}{7/7} & \qc{13\%}{7/7} & \qc{4\%}{7/7} & \qc{1\%}{8/8} & \qc{6\%}{6/7} & \qc{23\%}{7/7} \\
EasyCache & \qc{25\%}{8/8} & \qc{23\%}{6/6} & \qc{22\%}{6/6} & \qc{11\%}{7/7} & \qc{67\%}{7/7} & \qc{15\%}{6/6} & \qc{27\%}{8/8} & \qc{39\%}{9/9} & \qc{41\%}{7/7} \\
MagCache & \qc{20\%}{7/7} & \qc{18\%}{5/5} & \qc{17\%}{5/5} & \qc{10\%}{6/6} & \qc{43\%}{7/7} & \qc{3\%}{4/5} & \qc{4\%}{6/6} & \qc{28\%}{7/7} & \qc{23\%}{1/1} \\
SeaCache & \qc{18\%}{5/5} & \qc{21\%}{3/3} & \nc & \nc & \qc{27\%}{4/4} & \qc{4\%}{6/6} & \qc{6\%}{3/3} & \qc{26\%}{5/5} & \qc{44\%}{4/4} \\
SoftCache & \nc & \nc & \nc & \nc & \qc{11\%}{7/8} & \qc{1\%}{7/11} & \qc{1\%}{6/7} & \qc{8\%}{7/7} & \qc{27\%}{5/5} \\
TaylorSeer & \nc & \qc{0\%}{1/3} & \qc{0\%}{2/3} & \nc & \qc{2\%}{5/5} & \qc{-1\%}{0/4} & \qc{1\%}{4/4} & \qc{10\%}{5/5} & \qc{17\%}{5/5} \\
TeaCache & \qc{18\%}{8/8} & \qc{9\%}{6/6} & \qc{6\%}{6/6} & \qc{7\%}{6/6} & \qc{7\%}{5/5} & \qc{9\%}{5/5} & \qc{12\%}{7/8} & \qc{6\%}{5/5} & \qc{28\%}{8/8} \\
\bottomrule
\end{tabular}
\end{table*}

\begin{figure*}[tp]
  \centering
  \IfFileExists{figures/fig_supp_holdwidth_measured.pdf}{\includegraphics[width=\textwidth]{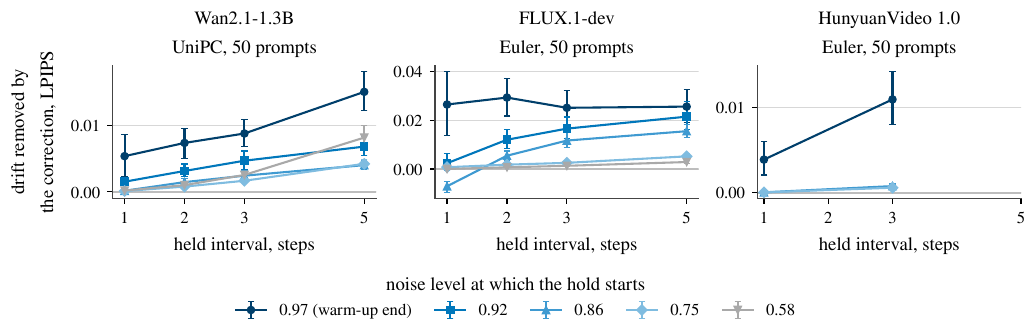}}{\fbox{\parbox[c][1.6cm][c]{0.95\textwidth}{\centering The hold probe on evaluation prompts: drift removed by the correction against the width and the start of one held interval, on the probe's three models, from the evaluation run's records.}}}
  \caption{The correction removes more drift the wider the skipped interval, at all but one starting point. Each point reuses one output over $1$, $2$, $3$ or $5$ steps ($1$ or $3$ on HunyuanVideo 1.0) of an otherwise uncached run, from the noise level named in the legend: LPIPS to the uncached run without the correction minus with it, the mean over prompts with its $95\%$ interval. Five starting noise levels on Wan2.1-1.3B (UniPC) and FLUX.1-dev, three on HunyuanVideo 1.0 (both flow Euler).}
  \label{fig:supp-holdwidth}
\end{figure*}

\begin{figure*}[tp]
  \centering
  \IfFileExists{figures/fig_curves_hosts_all_measured.pdf}{\includegraphics[width=\textwidth]{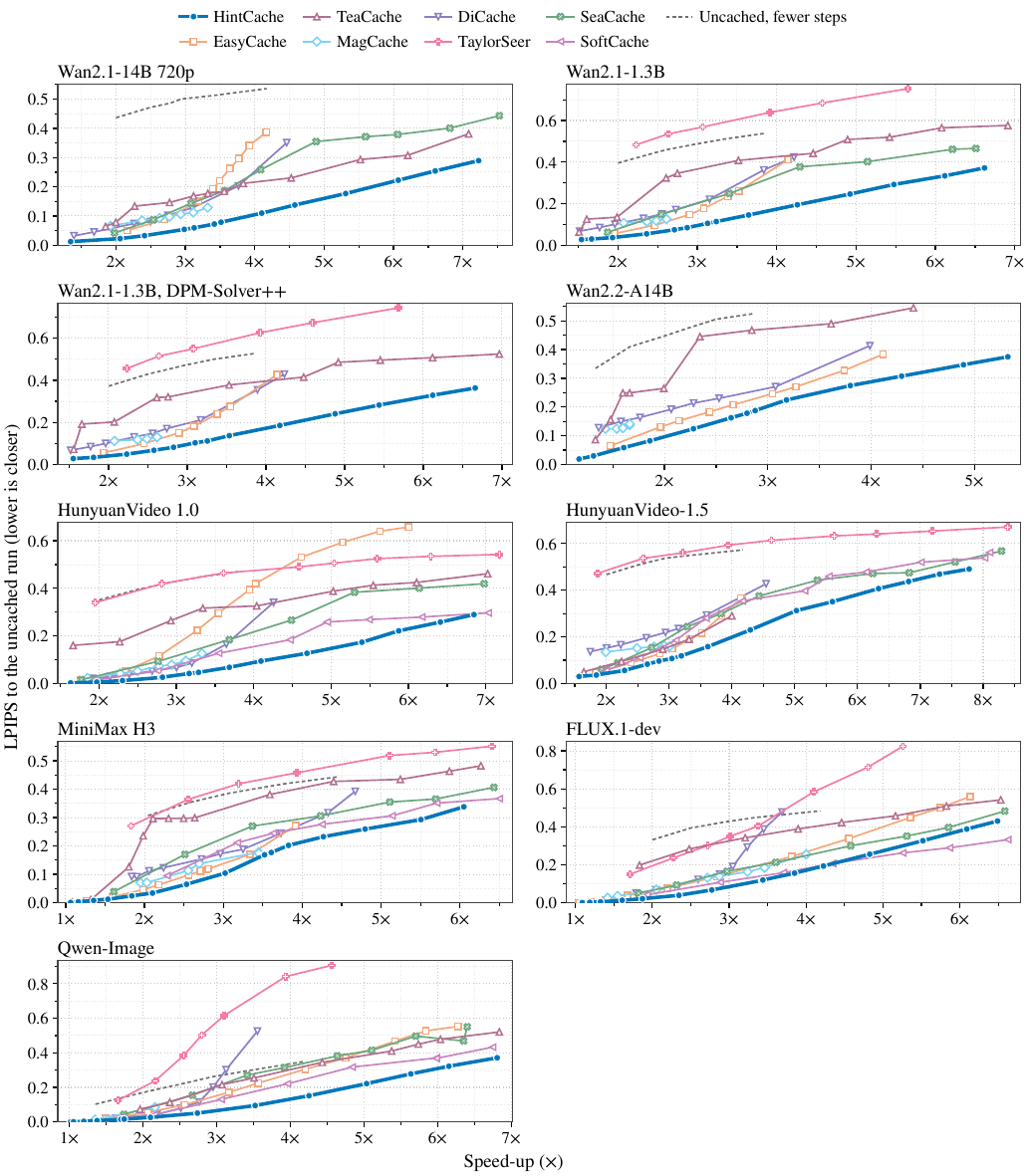}}{\fbox{\parbox[c][1.6cm][c]{0.95\textwidth}{\centering \cache{}'s curve and every existing method's curve on every model, from the evaluation run's records.}}}
  \caption{\Cref{fig:curves-hosts} on every model, the y axis per panel: LPIPS to the uncached output against speed-up; \cache{} with a dot at each value of $G$, each existing caching method over its sweep and at the faster settings we add past it (\cref{tab:pushed}), uncached sampling with fewer steps dashed.}
  \label{fig:curves-hosts-all}
\end{figure*}

\Cref{tab:mech-range} gives \method{}'s effect on every caching method and model, and \cref{fig:hint-effect-all} draws it for three of them.
Over the $332$ settings of the methods' sweeps, LPIPS falls with \method{} in $311$, PSNR rises in $301$ and SSIM in $287$.
In the other $21$ settings LPIPS rises by a median of $0.004$ and never by more than $0.02$.
Over the same $\mechspeedcount$ settings a method's speed-up with \method{} is lower than its speed-up alone by a median of $\mechspeedmedianabs\%$ and by at most $\mechspeedminabs\%$.
At the methods' bold values (\cref{tab:supp-values}), LPIPS falls in $54$ of $56$ cases.
\ifnum\mechunchanged>0 Where \method{} applies no correction the output is the same with and without it, and \cref{tab:mech-range} counts the parameter value as not improved: \mechunchangedreasons. \fi%
\Cref{tab:supp-g} gives \cache{}'s speed-up at each value of $G$, and \cref{fig:curves-hosts-all} and \cref{tab:range} compare it with each existing method on every model.
\Cref{tab:cutoff-off} tests in both directions whether \cache{}'s lead comes from its guidance cutoff: with the cutoff disabled and with it given to six existing methods at their bold values.
With the cutoff, each of the six runs $\cutoffmatchedminspeedgain$ to $\cutoffmatchedmaxspeedgain\%$ faster at an LPIPS higher by up to $\cutoffmatchedmaxlpipsrise$, and \cache{} has the lower LPIPS in $\cutoffmatchedahead$ of $\cutoffmatchedcompared$ comparisons\ifnum\cutoffmatchedabovezero=\cutoffmatchedcompared\relax, each with its paired interval above zero\fi.
\cache{} also keeps its lead over TaylorSeer with a faster implementation of TaylorSeer, matched to the speed of its official code on Wan2.1-1.3B and FLUX.1-dev: TaylorSeer's median LPIPS is $\taylorseerretimedmedianone$ times \cache{}'s at the same speed-up, against $\taylorseerretimedprintedone$ in the main runs, and \cache{} has the lower LPIPS in $\taylorseerretimedlower$ of $\taylorseerretimedpoints$ comparisons.
Only TaylorSeer's speed-ups change, and its LPIPS stays within $\taylorseercorrectedlpipschange$.
\Cref{tab:supp-bands} gives \cref{tab:main} on every model setting and adds the target near $5\times$, \cref{tab:supp-psnr,tab:supp-ssim} give PSNR and SSIM of the same runs and \cref{tab:supp-quality} their quality scores.
\IfFileExists{tables/views/dash_note.tex}{A dash marks a target with no run of the method within half a unit of it: the method does not run on the model (\cref{tab:supp-ports}) or cannot go that fast. MagCache is capped by its skip limit, DiCache by its retained steps and the probe it runs at every step, and EasyCache and TeaCache by their forced warm-up steps.
}{}%
\Cref{tab:pushed} pushes each method past its sweep, to the speeds \cache{} reaches.
These added runs are not counted in \cref{tab:range}, and in \cref{tab:supp-bands} they fill the targets that a sweep does not reach: near $4\times$ and $5\times$ on FLUX.1-dev TaylorSeer's forecast interval is $10$ and $16$, where its sweep ends at $6$.
\Cref{fig:supp-holdwidth} measures the correction on single skipped intervals of growing width, \cref{tab:supp-cost} gives its cost, and \cref{fig:frames-hint,fig:frames} show frames with and without \method{} and beside \cache{}.
Over the $\costpairs$ pairs of \cref{tab:supp-cost} the largest cost is $\costshare\%$ of the loop and $\costmemory$\,GiB of memory.
\audioclaim

\renewcommand{\dblfloatpagefraction}{2}\renewcommand{\floatpagefraction}{2}
\paragraph{Fixed skip decisions.}
EasyCache, DiCache, SeaCache, SoftCache and, except on the Wan models, TeaCache decide from the latent or from features computed from it, so their skip decisions can change once \method{} is on.
Each is therefore also run with the skip decisions of its run without \method{}, at its bold value.
The other methods, and TeaCache on the Wan models, make the same decisions either way, and their pairs at the bold values and at MagCache's shipped presets are counted with these.
Over all of them and \cache{}'s own pair with the correction off on each model setting, LPIPS falls with its interval below zero in $\samestepsbelow$ of $\samestepspairs$, and where a method is run both ways the two effects differ by at most $\samestepsowngap$ LPIPS.

\IfFileExists{tables/generated/cost_values.tex}{\providecommand{\costmemoryscope}{}\renewcommand{\costmemoryscope}{the whole pipeline call}%
\providecommand{\costpairs}{}\renewcommand{\costpairs}{225}%
\providecommand{\costshare}{}\renewcommand{\costshare}{1.33}%
\providecommand{\costsharemethod}{}\renewcommand{\costsharemethod}{TaylorSeer}%
\providecommand{\costsharevalue}{}\renewcommand{\costsharevalue}{24}%
\providecommand{\costsharemodel}{}\renewcommand{\costsharemodel}{FLUX.1-dev}%
\providecommand{\costmemory}{}\renewcommand{\costmemory}{0.81}%
\providecommand{\costmemorymethod}{}\renewcommand{\costmemorymethod}{MagCache}%
\providecommand{\costmemoryvalue}{}\renewcommand{\costmemoryvalue}{0.06}%
\providecommand{\costmemorymodel}{}\renewcommand{\costmemorymodel}{Wan2.1-14B}%
}{}\providecommand{\costmemoryscope}{the whole pipeline call}%
\begin{table*}[tp]\centering\small
\caption{What \method{} adds on each model setting: the largest added denoising-loop time, its share of the loop and the largest added peak memory, over the setting's pairs of runs that make the same skip decisions with and without it. Memory is the peak over \costmemoryscope.}
\label{tab:supp-cost}
\setlength{\tabcolsep}{3.5pt}
\begin{tabular}{@{}l r r r r@{}}
\toprule
Model setting & pairs & time (s) & share & memory (GiB) \\
\midrule
Wan2.1-14B 720p & 25 & 0.35 & 0.3\% & 0.81 \\
Wan2.1-1.3B & 28 & 0.07 & 1.2\% & 0.42 \\
Wan2.1-1.3B, DPM-Solver++ & 27 & 0.04 & 0.5\% & 0.21 \\
Wan2.2-A14B & 20 & 0.12 & 0.3\% & 0.30 \\
HunyuanVideo 1.0 & 25 & 0.04 & 0.1\% & 0.03 \\
HunyuanVideo-1.5 & 22 & 0.11 & 0.4\% & 0.01 \\
MiniMax H3 & 34 & 0.13 & 0.3\% & 0.01 \\
FLUX.1-dev & 24 & 0.02 & 1.3\% & 0.00 \\
Qwen-Image-2512 & 20 & 0.06 & 1.2\% & 0.00 \\
\bottomrule
\end{tabular}
\end{table*}

\begin{figure*}[tp]
  \centering
  \IfFileExists{figures/fig_hint_effect_all_measured.pdf}{\includegraphics[width=\textwidth]{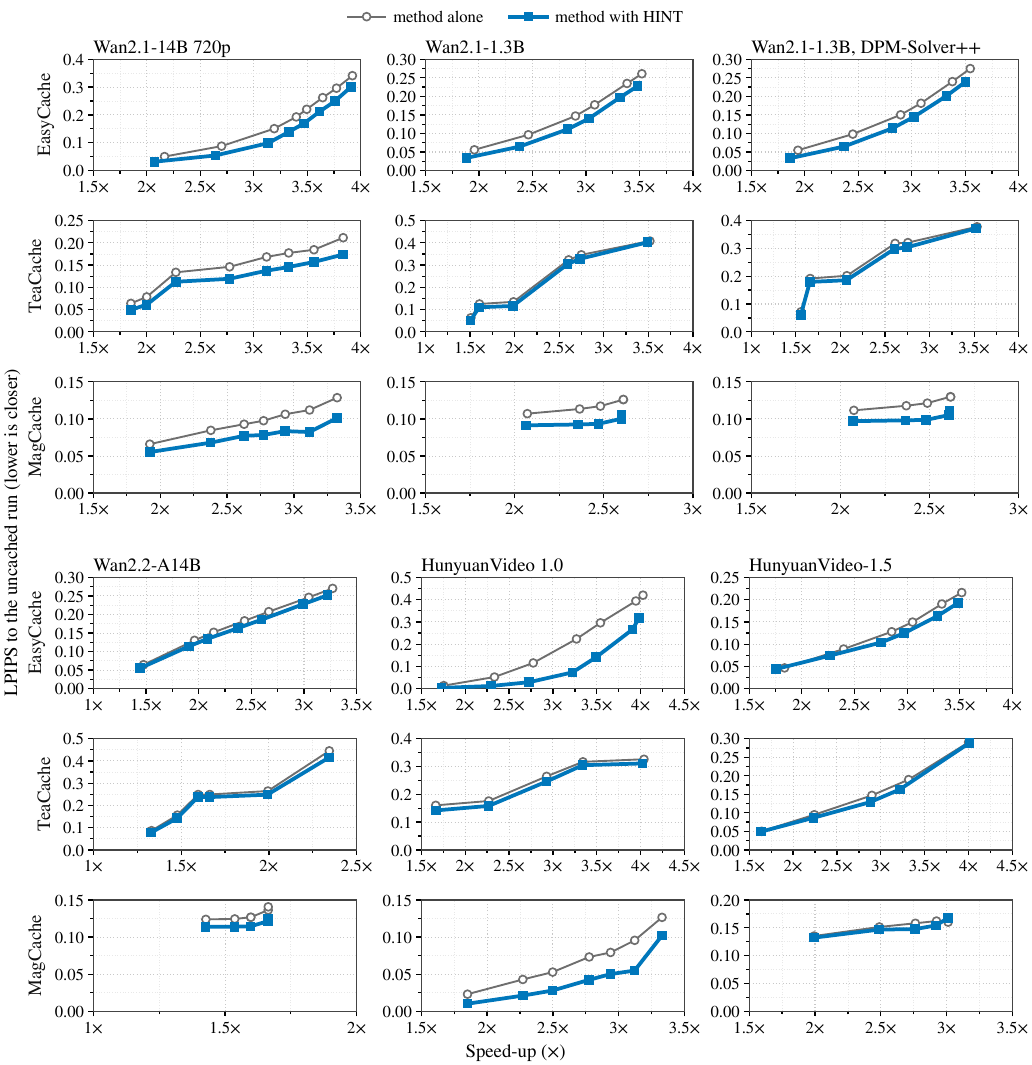}}{\fbox{\parbox[c][1.6cm][c]{0.95\textwidth}{\centering EasyCache, TeaCache and MagCache alone and with \method{} over their grids on every model, from the evaluation run's records.}}}
  \caption{\Cref{fig:hint-effect} on every model setting: EasyCache, TeaCache and MagCache alone (grey, hollow) and with \method{} (blue, filled) over each method's sweep; LPIPS to the uncached output against speed-up.}
  \label{fig:hint-effect-all}
\end{figure*}
\begin{figure*}[tp]\ContinuedFloat
  \centering
  \includegraphics[width=\textwidth]{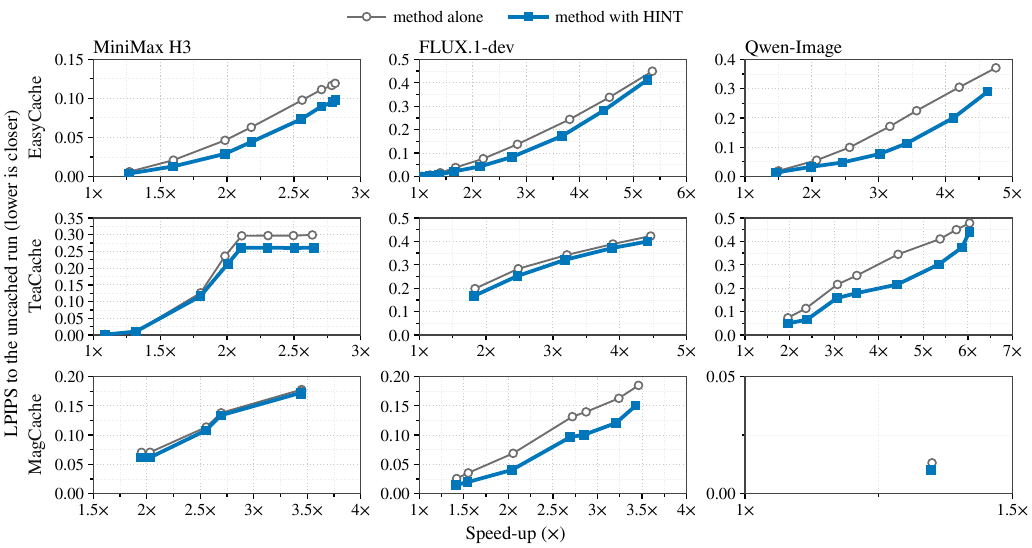}
  \caption{\Cref{fig:hint-effect} on every model setting, continued.}
\end{figure*}

\begin{table*}[tp]\centering\small\setlength{\tabcolsep}{4pt}\renewcommand{\arraystretch}{0.92}
\caption{\cache{}'s speed-up at each value of $G$ on the grid the models share and, beneath it, its LPIPS to the uncached output.}
\label{tab:supp-g}
\begin{tabular}{@{}l ccccccccc@{}}
\toprule
$G$ & \modelheads \\
\midrule
0.06 & \qc{2.06$\times$}{0.023} & \qc{1.67$\times$}{0.030} & \qc{1.55$\times$}{0.028} & \qc{1.17$\times$}{0.019} & \qc{1.97$\times$}{0.006} & \qc{1.57$\times$}{0.030} & \qc{1.06$\times$}{0.001} & \qc{1.19$\times$}{0.002} & \qc{1.02$\times$}{0.000} \\
0.08 & \qc{2.41$\times$}{0.033} & \qc{1.93$\times$}{0.037} & \qc{1.81$\times$}{0.033} & \qc{1.31$\times$}{0.030} & \qc{2.30$\times$}{0.012} & \qc{1.84$\times$}{0.037} & \qc{1.16$\times$}{0.003} & \qc{1.33$\times$}{0.005} & \qc{1.06$\times$}{0.001} \\
0.12 & \qc{2.99$\times$}{0.054} & \qc{2.36$\times$}{0.055} & \qc{2.23$\times$}{0.049} & \qc{1.61$\times$}{0.058} & \qc{2.80$\times$}{0.026} & \qc{2.29$\times$}{0.056} & \qc{1.36$\times$}{0.008} & \qc{1.61$\times$}{0.013} & \qc{1.20$\times$}{0.004} \\
0.16 & \qc{3.42$\times$}{0.072} & \qc{2.71$\times$}{0.074} & \qc{2.58$\times$}{0.067} & \qc{1.86$\times$}{0.082} & \qc{3.16$\times$}{0.042} & \qc{2.65$\times$}{0.083} & \qc{1.54$\times$}{0.012} & \qc{1.87$\times$}{0.021} & \qc{1.37$\times$}{0.007} \\
0.24 & \qc{4.10$\times$}{0.110} & \qc{3.24$\times$}{0.114} & \qc{3.10$\times$}{0.103} & \qc{2.28$\times$}{0.124} & \qc{3.68$\times$}{0.068} & \qc{3.20$\times$}{0.119} & \qc{1.84$\times$}{0.024} & \qc{2.35$\times$}{0.039} & \qc{1.75$\times$}{0.016} \\
0.32 & \qc{4.58$\times$}{0.138} & \qc{3.65$\times$}{0.145} & \qc{3.54$\times$}{0.137} & \qc{2.65$\times$}{0.162} & \qc{4.09$\times$}{0.094} & \qc{3.62$\times$}{0.158} & \qc{2.10$\times$}{0.034} & \qc{2.77$\times$}{0.067} & \qc{2.10$\times$}{0.026} \\
0.48 & \qc{5.31$\times$}{0.177} & \qc{4.26$\times$}{0.195} & \qc{4.18$\times$}{0.185} & \qc{3.18$\times$}{0.224} & \qc{4.69$\times$}{0.127} & \qc{4.29$\times$}{0.230} & \qc{2.53$\times$}{0.065} & \qc{3.44$\times$}{0.120} & \qc{2.74$\times$}{0.051} \\
0.72 & \qc{6.07$\times$}{0.222} & \qc{4.92$\times$}{0.246} & \qc{4.88$\times$}{0.241} & \qc{3.80$\times$}{0.275} & \qc{5.40$\times$}{0.174} & \qc{5.03$\times$}{0.312} & \qc{3.02$\times$}{0.104} & \qc{4.23$\times$}{0.193} & \qc{3.52$\times$}{0.095} \\
1.0 & \qc{6.60$\times$}{0.254} & \qc{5.48$\times$}{0.292} & \qc{5.44$\times$}{0.282} & \qc{4.30$\times$}{0.307} & \qc{5.87$\times$}{0.221} & \qc{5.60$\times$}{0.351} & \qc{3.61$\times$}{0.177} & \qc{4.83$\times$}{0.256} & \qc{4.25$\times$}{0.152} \\
1.5 & \qc{7.23$\times$}{0.289} & \qc{6.12$\times$}{0.334} & \qc{6.12$\times$}{0.329} & \qc{4.90$\times$}{0.347} & \qc{6.41$\times$}{0.258} & \qc{6.34$\times$}{0.407} & \qc{4.27$\times$}{0.233} & \qc{5.52$\times$}{0.327} & \qc{5.04$\times$}{0.222} \\
\bottomrule
\end{tabular}
\end{table*}

\providecommand{\rangeclaim}{}\IfFileExists{tables/generated/range_claim.tex}{\renewcommand{\rangeclaim}{\cache{} is ahead of the existing caching methods on LPIPS in $321$ of $323$ comparisons, on PSNR in $321$ and on SSIM in $321$. }
}{}
\begin{table*}[tp]\centering\small
\caption{\rangeclaim (a) Over the models each caching method runs on: its runs inside \cache{}'s range of speed-ups, how many of them \cache{} leads on each metric, three medians at the same speed-up (the method's LPIPS over \cache{}'s, \cache{}'s PSNR lead and the LPIPS ratio once \method{} is added to the method) and the median factor by which \cache{} is faster at the method's LPIPS ($\geq$ where \cache{} at its fastest still drifts less). (b) Per model setting: the median LPIPS ratio and, beneath it, the runs \cache{} leads on LPIPS of those compared.}
\label{tab:range}
(a) All models\\[3pt]
\setlength{\tabcolsep}{7pt}
\begin{tabular}{@{}l r rrr r rr r@{}}
\toprule
 & & \multicolumn{3}{c}{\cache{} ahead} & \multicolumn{3}{c}{medians at the same speed-up} & speed-up at \\
\cmidrule(lr){3-5}\cmidrule(lr){6-8}
Method & runs & LPIPS & PSNR & SSIM & LPIPS ratio & PSNR (dB) & +\method{} & equal LPIPS \\
\midrule
DiCache & 63 & 63 & 63 & 63 & 2.3 & 5.2 & 2.2 & 1.44 \\
EasyCache & 63 & 63 & 61 & 63 & 1.8 & 2.5 & 1.3 & $\geq$1.26 \\
MagCache & 49 & 49 & 49 & 49 & 2.1 & 4.5 & 1.7 & 1.35 \\
SeaCache & 30 & 30 & 30 & 30 & 2.3 & 4.5 & 1.7 & 1.40 \\
SoftCache & 33 & 31 & 33 & 31 & 1.5 & 2.6 & 1.3 & $\geq$1.22 \\
TaylorSeer & 29 & 29 & 29 & 29 & 7.2 & 13.2 & 6.9 & $\geq$2.35 \\
TeaCache & 56 & 56 & 56 & 56 & 3.3 & 7.5 & 2.9 & $\geq$1.76 \\
\bottomrule
\end{tabular}

\vspace{10pt}
(b) Per model setting\\[3pt]
\setlength{\tabcolsep}{4pt}\renewcommand{\arraystretch}{0.92}
\begin{tabular}{@{}l ccccccccc@{}}
\toprule
Method & \modelheads \\
\midrule
DiCache & \qc{2.4}{8/8} & \qc{2.4}{6/6} & \qc{2.3}{6/6} & \qc{1.9}{7/7} & \qc{2.5}{7/7} & \qc{2.4}{7/7} & \qc{2.4}{8/8} & \qc{2.4}{7/7} & \qc{1.9}{7/7} \\
EasyCache & \qc{2.8}{8/8} & \qc{1.7}{6/6} & \qc{1.8}{6/6} & \qc{1.3}{7/7} & \qc{4.6}{7/7} & \qc{1.4}{6/6} & \qc{1.4}{8/8} & \qc{2.1}{8/8} & \qc{2.2}{7/7} \\
MagCache & \qc{2.1}{7/7} & \qc{1.9}{5/5} & \qc{1.9}{5/5} & \qc{2.2}{6/6} & \qc{2.9}{7/7} & \qc{1.7}{5/5} & \qc{1.7}{6/6} & \qc{2.1}{7/7} & \qc{2.0}{1/1} \\
SeaCache & \qc{2.3}{5/5} & \qc{2.0}{3/3} & \nc & \nc & \qc{3.3}{4/4} & \qc{1.7}{6/6} & \qc{2.6}{3/3} & \qc{2.0}{5/5} & \qc{2.9}{4/4} \\
SoftCache & \nc & \nc & \nc & \nc & \qc{1.8}{7/7} & \qc{1.3}{9/9} & \qc{1.3}{6/6} & \qc{1.1}{4/6} & \qc{1.7}{5/5} \\
TaylorSeer & \nc & \qc{7.6}{3/3} & \qc{7.3}{3/3} & \nc & \qc{7.2}{5/5} & \qc{5.7}{4/4} & \qc{4.4}{4/4} & \qc{4.7}{5/5} & \qc{8.8}{5/5} \\
TeaCache & \qc{3.0}{8/8} & \qc{4.4}{5/5} & \qc{4.4}{6/6} & \qc{3.4}{6/6} & \qc{8.4}{5/5} & \qc{1.5}{5/5} & \qc{5.2}{8/8} & \qc{3.4}{5/5} & \qc{2.4}{8/8} \\
\bottomrule
\end{tabular}
\end{table*}

\begin{table*}[tp]\centering\small
\caption{Each caching method pushed past its sweep, to the speeds \cache{} reaches, over the models it runs on: its added runs inside \cache{}'s range of speed-ups, how many of them \cache{} leads on LPIPS and the median of the method's LPIPS over \cache{}'s at the same speed-up.}
\label{tab:pushed}
\setlength{\tabcolsep}{6pt}
\begin{tabular}{@{}l rrr@{}}
\toprule
Method & runs & \cache{} ahead & LPIPS ratio \\
\midrule
DiCache & 12 & 12 & 2.2 \\
EasyCache & 18 & 18 & 1.7 \\
MagCache & 2 & 2 & 2.2 \\
SeaCache & 24 & 24 & 1.4 \\
SoftCache & 3 & 3 & 1.2 \\
TaylorSeer & 19 & 19 & 2.7 \\
TeaCache & 24 & 24 & 1.8 \\
\midrule
All methods & 102 & 102 & 1.8 \\
\bottomrule
\end{tabular}
\end{table*}

\begin{table*}[tp]\centering\footnotesize\setlength{\tabcolsep}{5pt}
\caption{\cache{} keeps its lead with its guidance cutoff disabled (a) and with the cutoff given to the existing caching methods (b). At the same speed-up, per model: the comparisons, how many of them \cache{} leads on LPIPS and the median and lowest of the compared method's LPIPS over \cache{}'s.}
\label{tab:cutoff-off}
\begin{minipage}[t]{0.49\textwidth}\centering
(a) \cache{} with its cutoff disabled\\[3pt]
\begin{tabular}{@{}l r r r r@{}}
\toprule
 & & & \multicolumn{2}{c}{LPIPS ratio} \\
\cmidrule(l){4-5}
Model & compared & ahead & median & lowest \\
\midrule
Wan2.1-14B, 720p & 10 & 10 & 1.66 & 1.32 \\
Wan2.1-1.3B & 10 & 10 & 1.81 & 1.35 \\
Wan2.1-1.3B, DPM-Solver++ & 8 & 8 & 2.28 & 1.36 \\
Wan2.2-A14B & 4 & 4 & 1.22 & 1.13 \\
HunyuanVideo-1.5 & 14 & 14 & 1.41 & 1.08 \\
\midrule
All models & 46 & 46 & 1.63 & 1.08 \\
\bottomrule
\end{tabular}
\end{minipage}\hfill
\begin{minipage}[t]{0.49\textwidth}\centering
(b) The existing methods with the cutoff\\[3pt]
\begin{tabular}{@{}l r r r r@{}}
\toprule
 & & & \multicolumn{2}{c}{LPIPS ratio} \\
\cmidrule(l){4-5}
Model & compared & ahead & median & lowest \\
\midrule
Wan2.1-14B, 720p & 6 & 6 & 1.70 & 1.59 \\
Wan2.1-1.3B & 6 & 6 & 1.92 & 1.41 \\
Wan2.1-1.3B, DPM-Solver++ & 5 & 5 & 1.98 & 1.44 \\
Wan2.2-A14B & 4 & 4 & 1.60 & 1.17 \\
HunyuanVideo-1.5 & 6 & 6 & 1.61 & 1.25 \\
\midrule
All models & 27 & 27 & 1.74 & 1.17 \\
\bottomrule
\end{tabular}
\end{minipage}
\end{table*}

\begin{table*}[tp]\centering
\caption{\Cref{tab:main} on every model setting, with the target near $5\times$. Beneath each LPIPS: the run's speed-up. Bold: best. Darker cells: higher LPIPS. Dash: no run near that speed-up. The runs in a column differ in speed-up, and \cref{tab:range} and \cref{fig:curves-hosts-all} compare at the same one. The quality scores are in \cref{tab:supp-quality}.}
\label{tab:supp-bands}
\footnotesize\setlength{\tabcolsep}{3.6pt}\renewcommand{\arraystretch}{0.9}
\renewcommand{\bc}[2]{\begin{tabular}[t]{@{}c@{}}#1\\[-3pt]{\scriptsize\color{speedgrey}#2$\times$}\end{tabular}}
\renewcommand{\bcb}[2]{\begin{tabular}[t]{@{}c@{}}\textbf{#1}\\[-3pt]{\scriptsize\color{speedgrey}#2$\times$}\end{tabular}}
\begin{tabular}{l cccc @{\hspace{10pt}} cccc @{\hspace{10pt}} cccc}
\toprule
Method & \multicolumn{4}{c}{Wan2.1-14B 720p} & \multicolumn{4}{c}{Wan2.1-1.3B} & \multicolumn{4}{c}{Wan2.1-1.3B, DPM-Solver++} \\
\cmidrule(lr){2-5}\cmidrule(lr){6-9}\cmidrule(lr){10-13}
\multicolumn{1}{r}{\begin{tabular}[c]{@{}r@{}}\scriptsize LPIPS$\downarrow$\\[-2.5pt]{\scriptsize\color{speedgrey}speed-up}\end{tabular}} & $\approx$2$\times$ & $\approx$3$\times$ & $\approx$4$\times$ & $\approx$5$\times$ & $\approx$2$\times$ & $\approx$3$\times$ & $\approx$4$\times$ & $\approx$5$\times$ & $\approx$2$\times$ & $\approx$3$\times$ & $\approx$4$\times$ & $\approx$5$\times$ \\
\midrule
DiCache & \cellcolor{seqshade!8}\bc{0.057}{1.93} & \cellcolor{seqshade!17}\bc{0.128}{3.10} & \cellcolor{seqshade!22}\bc{0.203}{3.77} & \nc & \cellcolor{seqshade!14}\bc{0.101}{1.96} & \cellcolor{seqshade!28}\bc{0.221}{3.15} & \cellcolor{seqshade!38}\bc{0.362}{3.84} & \nc & \cellcolor{seqshade!16}\bc{0.100}{1.96} & \cellcolor{seqshade!24}\bc{0.211}{3.17} & \cellcolor{seqshade!39}\bc{0.355}{3.89} & \nc \\
EasyCache & \cellcolor{seqshade!7}\bc{0.050}{2.17} & \cellcolor{seqshade!22}\bc{0.151}{3.19} & \cellcolor{seqshade!54}\bc{0.341}{3.92} & \nc & \cellcolor{seqshade!4}\bc{0.056}{1.96} & \cellcolor{seqshade!19}\bc{0.177}{3.08} & \cellcolor{seqshade!49}\bc{0.411}{4.14} & \nc & \cellcolor{seqshade!5}\bc{0.055}{1.94} & \cellcolor{seqshade!18}\bc{0.182}{3.09} & \cellcolor{seqshade!55}\bc{0.427}{4.14} & \nc \\
MagCache & \cellcolor{seqshade!10}\bc{0.066}{1.92} & \cellcolor{seqshade!12}\bc{0.106}{2.93} & \nc & \nc & \cellcolor{seqshade!16}\bc{0.107}{2.07} & \cellcolor{seqshade!9}\bc{0.126}{2.61} & \nc & \nc & \cellcolor{seqshade!19}\bc{0.112}{2.08} & \cellcolor{seqshade!6}\bc{0.130}{2.62} & \nc & \nc \\
SeaCache & \cellcolor{seqshade!5}\bc{0.042}{1.98} & \cellcolor{seqshade!20}\bc{0.143}{3.08} & \cellcolor{seqshade!35}\bc{0.259}{4.09} & \cellcolor{seqshade!100}\bc{0.355}{4.88} & \cellcolor{seqshade!6}\bc{0.062}{1.87} & \cellcolor{seqshade!34}\bc{0.249}{3.40} & \cellcolor{seqshade!41}\bc{0.377}{4.29} & \cellcolor{seqshade!36}\bc{0.402}{5.14} & \nc & \nc & \nc & \nc \\
TaylorSeer & \nc & \nc & \nc & \nc & \cellcolor{seqshade!100}\bc{0.483}{2.23} & \cellcolor{seqshade!100}\bc{0.569}{3.07} & \cellcolor{seqshade!100}\bc{0.639}{3.91} & \cellcolor{seqshade!100}\bc{0.684}{4.57} & \cellcolor{seqshade!100}\bc{0.456}{2.23} & \cellcolor{seqshade!100}\bc{0.550}{3.08} & \cellcolor{seqshade!100}\bc{0.626}{3.93} & \cellcolor{seqshade!100}\bc{0.674}{4.59} \\
TeaCache & \cellcolor{seqshade!13}\bc{0.078}{2.00} & \cellcolor{seqshade!26}\bc{0.168}{3.12} & \cellcolor{seqshade!24}\bc{0.212}{3.84} & \cellcolor{seqshade!30}\bc{0.230}{4.53} & \cellcolor{seqshade!22}\bc{0.135}{1.99} & \cellcolor{seqshade!54}\bc{0.346}{2.75} & \cellcolor{seqshade!56}\bc{0.442}{4.46} & \cellcolor{seqshade!60}\bc{0.509}{4.89} & \cellcolor{seqshade!40}\bc{0.202}{2.07} & \cellcolor{seqshade!49}\bc{0.321}{2.76} & \cellcolor{seqshade!44}\bc{0.378}{3.53} & \cellcolor{seqshade!57}\bc{0.486}{4.92} \\
\addlinespace[3pt]
Uncached, fewer steps & \cellcolor{seqshade!100}\bc{0.436}{2.00} & \cellcolor{seqshade!100}\bc{0.500}{2.94} & \cellcolor{seqshade!100}\bc{0.536}{4.17} & \nc & \cellcolor{seqshade!80}\bc{0.396}{2.00} & \cellcolor{seqshade!82}\bc{0.484}{2.94} & \cellcolor{seqshade!77}\bc{0.538}{3.85} & \nc & \cellcolor{seqshade!80}\bc{0.373}{2.00} & \cellcolor{seqshade!82}\bc{0.470}{2.95} & \cellcolor{seqshade!78}\bc{0.527}{3.86} & \nc \\
\midrule
\rowcolor{ourshade}\cache{} & \bcb{0.023}{2.06} & \bcb{0.054}{2.99} & \bcb{0.110}{4.10} & \bcb{0.177}{5.31} & \bcb{0.037}{1.93} & \bcb{0.084}{2.87} & \bcb{0.195}{4.26} & \bcb{0.246}{4.92} & \bcb{0.033}{1.81} & \bcb{0.103}{3.10} & \bcb{0.185}{4.18} & \bcb{0.241}{4.88} \\
\bottomrule
\end{tabular}

\vspace{7pt}
\begin{tabular}{l ccc @{\hspace{10pt}} cccc @{\hspace{10pt}} cccc}
\toprule
Method & \multicolumn{3}{c}{Wan2.2-A14B} & \multicolumn{4}{c}{HunyuanVideo 1.0} & \multicolumn{4}{c}{HunyuanVideo-1.5} \\
\cmidrule(lr){2-4}\cmidrule(lr){5-8}\cmidrule(lr){9-12}
\multicolumn{1}{r}{\begin{tabular}[c]{@{}r@{}}\scriptsize LPIPS$\downarrow$\\[-2.5pt]{\scriptsize\color{speedgrey}speed-up}\end{tabular}} & $\approx$2$\times$ & $\approx$3$\times$ & $\approx$4$\times$ & $\approx$2$\times$ & $\approx$3$\times$ & $\approx$4$\times$ & $\approx$5$\times$ & $\approx$2$\times$ & $\approx$3$\times$ & $\approx$4$\times$ & $\approx$5$\times$ \\
\midrule
DiCache & \cellcolor{seqshade!30}\bc{0.192}{2.07} & \cellcolor{seqshade!25}\bc{0.271}{3.08} & \cellcolor{seqshade!64}\bc{0.413}{3.99} & \cellcolor{seqshade!5}\bc{0.022}{1.91} & \cellcolor{seqshade!7}\bc{0.068}{3.00} & \cellcolor{seqshade!65}\bc{0.341}{4.26} & \nc & \cellcolor{seqshade!26}\bc{0.152}{2.00} & \cellcolor{seqshade!25}\bc{0.219}{2.94} & \cellcolor{seqshade!18}\bc{0.294}{3.60} & \cellcolor{seqshade!38}\bc{0.427}{4.54} \\
EasyCache & \cellcolor{seqshade!13}\bc{0.130}{1.96} & \cellcolor{seqshade!17}\bc{0.246}{3.05} & \cellcolor{seqshade!50}\bc{0.383}{4.11} & \cellcolor{seqshade!2}\bc{0.014}{1.76} & \cellcolor{seqshade!19}\bc{0.116}{2.78} & \cellcolor{seqshade!86}\bc{0.420}{4.03} & \cellcolor{seqshade!100}\bc{0.594}{5.15} & \cellcolor{seqshade!2}\bc{0.047}{1.84} & \cellcolor{seqshade!9}\bc{0.150}{3.05} & \cellcolor{seqshade!37}\bc{0.365}{4.14} & \nc \\
MagCache & \cellcolor{seqshade!16}\bc{0.141}{1.66} & \nc & \nc & \cellcolor{seqshade!5}\bc{0.023}{1.85} & \cellcolor{seqshade!10}\bc{0.079}{2.94} & \nc & \nc & \cellcolor{seqshade!23}\bc{0.135}{1.99} & \cellcolor{seqshade!12}\bc{0.160}{3.01} & \nc & \nc \\
SeaCache & \nc & \nc & \nc & \cellcolor{seqshade!3}\bc{0.016}{1.77} & \cellcolor{seqshade!13}\bc{0.093}{2.76} & \cellcolor{seqshade!24}\bc{0.185}{3.68} & \cellcolor{seqshade!55}\bc{0.384}{5.30} & \cellcolor{seqshade!6}\bc{0.061}{1.92} & \cellcolor{seqshade!10}\bc{0.154}{2.73} & \cellcolor{seqshade!19}\bc{0.299}{3.82} & \cellcolor{seqshade!43}\bc{0.443}{5.36} \\
SoftCache & \nc & \nc & \nc & \cellcolor{seqshade!2}\bc{0.014}{1.93} & \cellcolor{seqshade!3}\bc{0.053}{2.76} & \cellcolor{seqshade!9}\bc{0.127}{3.55} & \cellcolor{seqshade!28}\bc{0.259}{4.95} & \cellcolor{seqshade!4}\bc{0.056}{2.00} & \cellcolor{seqshade!17}\bc{0.185}{3.11} & \cellcolor{seqshade!34}\bc{0.354}{4.17} & \cellcolor{seqshade!28}\bc{0.398}{5.16} \\
TaylorSeer & \nc & \nc & \nc & \cellcolor{seqshade!97}\bc{0.340}{1.95} & \cellcolor{seqshade!98}\bc{0.419}{2.81} & \cellcolor{seqshade!98}\bc{0.464}{3.61} & \cellcolor{seqshade!81}\bc{0.506}{5.04} & \cellcolor{seqshade!100}\bc{0.472}{1.86} & \cellcolor{seqshade!100}\bc{0.560}{3.22} & \cellcolor{seqshade!100}\bc{0.593}{3.94} & \cellcolor{seqshade!100}\bc{0.614}{4.63} \\
TeaCache & \cellcolor{seqshade!50}\bc{0.265}{1.99} & \cellcolor{seqshade!83}\bc{0.468}{2.85} & \cellcolor{seqshade!100}\bc{0.490}{3.61} & \cellcolor{seqshade!49}\bc{0.176}{2.27} & \cellcolor{seqshade!58}\bc{0.265}{2.93} & \cellcolor{seqshade!61}\bc{0.326}{4.04} & \cellcolor{seqshade!56}\bc{0.388}{5.03} & \cellcolor{seqshade!13}\bc{0.095}{2.24} & \cellcolor{seqshade!9}\bc{0.147}{2.90} & \cellcolor{seqshade!17}\bc{0.290}{4.00} & \nc \\
\addlinespace[3pt]
Uncached, fewer steps & \cellcolor{seqshade!100}\bc{0.447}{2.00} & \cellcolor{seqshade!100}\bc{0.525}{2.86} & \nc & \cellcolor{seqshade!100}\bc{0.351}{2.00} & \cellcolor{seqshade!100}\bc{0.426}{2.94} & \cellcolor{seqshade!100}\bc{0.472}{3.85} & \nc & \cellcolor{seqshade!99}\bc{0.467}{2.00} & \cellcolor{seqshade!95}\bc{0.537}{2.95} & \cellcolor{seqshade!94}\bc{0.573}{4.18} & \nc \\
\midrule
\rowcolor{ourshade}\cache{} & \bcb{0.082}{1.86} & \bcb{0.187}{2.88} & \bcb{0.275}{3.80} & \bcb{0.006}{1.97} & \bcb{0.042}{3.16} & \bcb{0.094}{4.09} & \bcb{0.127}{4.69} & \bcb{0.037}{1.84} & \bcb{0.107}{3.04} & \bcb{0.230}{4.29} & \bcb{0.312}{5.03} \\
\bottomrule
\end{tabular}

\vspace{7pt}
\begin{tabular}{l cccc @{\hspace{10pt}} cccc @{\hspace{10pt}} cccc}
\toprule
Method & \multicolumn{4}{c}{MiniMax H3} & \multicolumn{4}{c}{FLUX.1-dev} & \multicolumn{4}{c}{Qwen-Image-2512} \\
\cmidrule(lr){2-5}\cmidrule(lr){6-9}\cmidrule(lr){10-13}
\multicolumn{1}{r}{\begin{tabular}[c]{@{}r@{}}\scriptsize LPIPS$\downarrow$\\[-2.5pt]{\scriptsize\color{speedgrey}speed-up}\end{tabular}} & $\approx$2$\times$ & $\approx$3$\times$ & $\approx$4$\times$ & $\approx$5$\times$ & $\approx$2$\times$ & $\approx$3$\times$ & $\approx$4$\times$ & $\approx$5$\times$ & $\approx$2$\times$ & $\approx$3$\times$ & $\approx$4$\times$ & $\approx$5$\times$ \\
\midrule
DiCache & \cellcolor{seqshade!29}\bc{0.112}{2.06} & \cellcolor{seqshade!22}\bc{0.172}{2.96} & \cellcolor{seqshade!17}\bc{0.245}{3.73} & \cellcolor{seqshade!51}\bc{0.393}{4.67} & \cellcolor{seqshade!15}\bc{0.067}{2.05} & \cellcolor{seqshade!35}\bc{0.191}{3.05} & \cellcolor{seqshade!75}\bc{0.478}{3.69} & \nc & \cellcolor{seqshade!8}\bc{0.044}{2.19} & \cellcolor{seqshade!27}\bc{0.201}{2.95} & \cellcolor{seqshade!54}\bc{0.526}{3.55} & \nc \\
EasyCache & \cellcolor{seqshade!4}\bc{0.046}{1.98} & \cellcolor{seqshade!5}\bc{0.119}{2.81} & \cellcolor{seqshade!27}\bc{0.271}{3.92} & \nc & \cellcolor{seqshade!18}\bc{0.076}{2.20} & \cellcolor{seqshade!19}\bc{0.137}{2.84} & \cellcolor{seqshade!21}\bc{0.244}{3.81} & \cellcolor{seqshade!42}\bc{0.449}{5.36} & \cellcolor{seqshade!14}\bc{0.056}{2.07} & \cellcolor{seqshade!21}\bc{0.171}{3.17} & \cellcolor{seqshade!22}\bc{0.305}{4.20} & \cellcolor{seqshade!22}\bc{0.371}{4.75} \\
MagCache & \cellcolor{seqshade!14}\bc{0.071}{2.03} & \cellcolor{seqshade!11}\bc{0.138}{2.69} & \nc & \nc & \cellcolor{seqshade!15}\bc{0.069}{2.05} & \cellcolor{seqshade!20}\bc{0.140}{2.87} & \cellcolor{seqshade!23}\bc{0.255}{4.00} & \nc & \cellcolor{seqshade!28}\bc{0.085}{2.16} & \nc & \nc & \nc \\
SeaCache & \cellcolor{seqshade!2}\bc{0.039}{1.61} & \cellcolor{seqshade!53}\bc{0.270}{3.37} & \cellcolor{seqshade!41}\bc{0.306}{4.23} & \cellcolor{seqshade!37}\bc{0.355}{5.11} & \cellcolor{seqshade!9}\bc{0.050}{1.82} & \cellcolor{seqshade!28}\bc{0.166}{2.97} & \cellcolor{seqshade!13}\bc{0.213}{3.61} & \cellcolor{seqshade!21}\bc{0.351}{5.31} & \cellcolor{seqshade!8}\bc{0.043}{1.74} & \cellcolor{seqshade!18}\bc{0.155}{2.67} & \cellcolor{seqshade!24}\bc{0.314}{3.92} & \cellcolor{seqshade!28}\bc{0.414}{5.11} \\
SoftCache & \cellcolor{seqshade!22}\bc{0.095}{2.29} & \cellcolor{seqshade!34}\bc{0.211}{3.18} & \cellcolor{seqshade!29}\bc{0.276}{4.25} & \cellcolor{seqshade!18}\bc{0.306}{5.14} & \cellcolor{seqshade!7}\bc{0.042}{1.93} & \cellcolor{seqshade!11}\bc{0.108}{2.88} & \cellcolor{seqshade!0}\bc{0.158}{3.70} & \cellcolor{seqshade!1}\bc{0.262}{5.26} & \cellcolor{seqshade!8}\bc{0.042}{2.16} & \cellcolor{seqshade!14}\bc{0.130}{3.06} & \cellcolor{seqshade!10}\bc{0.221}{3.96} & \cellcolor{seqshade!14}\bc{0.317}{4.84} \\
TaylorSeer & \cellcolor{seqshade!87}\bc{0.271}{1.83} & \cellcolor{seqshade!100}\bc{0.419}{3.19} & \cellcolor{seqshade!100}\bc{0.458}{3.93} & \cellcolor{seqshade!100}\bc{0.519}{5.11} & \cellcolor{seqshade!69}\bc{0.236}{2.27} & \cellcolor{seqshade!79}\bc{0.349}{3.01} & \cellcolor{seqshade!100}\bc{0.584}{4.10} & \cellcolor{seqshade!100}\bc{0.714}{4.81} & \cellcolor{seqshade!100}\bc{0.238}{2.17} & \cellcolor{seqshade!100}\bc{0.615}{3.10} & \cellcolor{seqshade!100}\bc{0.841}{3.94} & \cellcolor{seqshade!100}\bc{0.906}{4.56} \\
TeaCache & \cellcolor{seqshade!74}\bc{0.236}{1.98} & \cellcolor{seqshade!62}\bc{0.299}{2.64} & \cellcolor{seqshade!88}\bc{0.427}{4.40} & \cellcolor{seqshade!68}\bc{0.435}{5.24} & \cellcolor{seqshade!57}\bc{0.198}{1.83} & \cellcolor{seqshade!77}\bc{0.342}{3.21} & \cellcolor{seqshade!54}\bc{0.389}{3.90} & \cellcolor{seqshade!44}\bc{0.458}{5.16} & \cellcolor{seqshade!23}\bc{0.074}{1.96} & \cellcolor{seqshade!29}\bc{0.216}{3.07} & \cellcolor{seqshade!28}\bc{0.345}{4.43} & \cellcolor{seqshade!27}\bc{0.410}{5.38} \\
\addlinespace[3pt]
Uncached, fewer steps & \cellcolor{seqshade!100}\bc{0.307}{2.04} & \cellcolor{seqshade!89}\bc{0.385}{3.07} & \cellcolor{seqshade!85}\bc{0.419}{3.78} & \nc & \cellcolor{seqshade!100}\bc{0.332}{2.00} & \cellcolor{seqshade!100}\bc{0.426}{2.95} & \cellcolor{seqshade!77}\bc{0.484}{4.19} & \nc & \cellcolor{seqshade!68}\bc{0.171}{2.00} & \cellcolor{seqshade!37}\bc{0.262}{2.95} & \cellcolor{seqshade!29}\bc{0.349}{4.18} & \nc \\
\midrule
\rowcolor{ourshade}\cache{} & \bcb{0.034}{2.10} & \bcb{0.104}{3.02} & \bcb{0.202}{3.83} & \bcb{0.260}{4.80} & \bcb{0.021}{1.87} & \bcb{0.067}{2.77} & \bcb{0.156}{3.85} & \bcb{0.256}{4.83} & \bcb{0.026}{2.10} & \bcb{0.051}{2.74} & \bcb{0.152}{4.25} & \bcb{0.222}{5.04} \\
\bottomrule
\end{tabular}
\end{table*}

\begin{table*}[tp]\centering\footnotesize\setlength{\tabcolsep}{5pt}\renewcommand{\arraystretch}{0.9}
\caption{PSNR to the uncached output, in dB, of the runs of \cref{tab:supp-bands}. Bold: best.}
\label{tab:supp-psnr}
\begin{tabular}{l cccc @{\hspace{10pt}} cccc @{\hspace{10pt}} cccc}
\toprule
Method & \multicolumn{4}{c}{Wan2.1-14B 720p} & \multicolumn{4}{c}{Wan2.1-1.3B} & \multicolumn{4}{c}{Wan2.1-1.3B, DPM-Solver++} \\
\cmidrule(lr){2-5}\cmidrule(lr){6-9}\cmidrule(lr){10-13}
 & $\approx$2$\times$ & $\approx$3$\times$ & $\approx$4$\times$ & $\approx$5$\times$ & $\approx$2$\times$ & $\approx$3$\times$ & $\approx$4$\times$ & $\approx$5$\times$ & $\approx$2$\times$ & $\approx$3$\times$ & $\approx$4$\times$ & $\approx$5$\times$ \\
\midrule
DiCache & 27.0 & 23.3 & 21.8 & \nc & 21.8 & 17.9 & 16.2 & \nc & 21.9 & 18.1 & 16.4 & \nc \\
EasyCache & 28.7 & 24.1 & 20.9 & \nc & 25.6 & 20.4 & 16.8 & \nc & 25.6 & 20.2 & 16.6 & \nc \\
MagCache & 26.6 & 25.2 & \nc & \nc & 21.9 & 21.6 & \nc & \nc & 21.7 & 21.5 & \nc & \nc \\
SeaCache & 30.1 & 23.0 & 19.3 & 16.9 & 25.7 & 17.8 & 14.8 & 14.5 & \nc & \nc & \nc & \nc \\
TaylorSeer & \nc & \nc & \nc & \nc & 12.2 & 11.3 & 10.9 & 10.9 & 12.8 & 11.7 & 11.3 & 11.3 \\
TeaCache & 26.2 & 22.3 & 21.4 & 21.1 & 20.6 & 14.7 & 13.5 & 12.5 & 18.3 & 15.3 & 14.6 & 13.1 \\
\addlinespace[2pt]
Uncached, fewer steps & 14.6 & 13.8 & 13.4 & \nc & 13.6 & 12.2 & 11.6 & \nc & 14.3 & 12.8 & 12.1 & \nc \\
\midrule
\rowcolor{ourshade}\cache{} & \textbf{32.2} & \textbf{27.9} & \textbf{24.3} & \textbf{22.0} & \textbf{27.9} & \textbf{23.7} & \textbf{19.3} & \textbf{18.0} & \textbf{28.3} & \textbf{22.7} & \textbf{19.6} & \textbf{18.1} \\
\bottomrule
\end{tabular}

\vspace{4pt}
\begin{tabular}{l ccc @{\hspace{10pt}} cccc @{\hspace{10pt}} cccc}
\toprule
Method & \multicolumn{3}{c}{Wan2.2-A14B} & \multicolumn{4}{c}{HunyuanVideo 1.0} & \multicolumn{4}{c}{HunyuanVideo-1.5} \\
\cmidrule(lr){2-4}\cmidrule(lr){5-8}\cmidrule(lr){9-12}
 & $\approx$2$\times$ & $\approx$3$\times$ & $\approx$4$\times$ & $\approx$2$\times$ & $\approx$3$\times$ & $\approx$4$\times$ & $\approx$5$\times$ & $\approx$2$\times$ & $\approx$3$\times$ & $\approx$4$\times$ & $\approx$5$\times$ \\
\midrule
DiCache & 18.2 & 16.2 & 15.1 & 36.8 & 29.8 & 22.1 & \nc & 23.6 & 21.1 & 19.5 & 18.0 \\
EasyCache & 21.0 & 17.9 & 16.1 & 39.0 & 30.0 & 24.4 & 21.6 & 31.1 & 25.0 & 20.5 & \nc \\
MagCache & 20.8 & \nc & \nc & 36.4 & 29.8 & \nc & \nc & 24.4 & 23.5 & \nc & \nc \\
SeaCache & \nc & \nc & \nc & 38.3 & 27.7 & 22.8 & 17.3 & 30.2 & 24.1 & 19.4 & 16.0 \\
SoftCache & \nc & \nc & \nc & 40.1 & 32.6 & 25.3 & 20.0 & 31.0 & 22.6 & 17.3 & 16.5 \\
TaylorSeer & \nc & \nc & \nc & 17.4 & 16.0 & 15.3 & 14.9 & 14.9 & 13.4 & 13.2 & 13.1 \\
TeaCache & 16.5 & 12.2 & 12.2 & 22.6 & 19.9 & 18.6 & 17.6 & 27.4 & 24.8 & 20.6 & \nc \\
\addlinespace[2pt]
Uncached, fewer steps & 12.4 & 11.2 & \nc & 17.3 & 16.1 & 15.5 & \nc & 15.1 & 14.1 & 13.6 & \nc \\
\midrule
\rowcolor{ourshade}\cache{} & \textbf{23.7} & \textbf{18.3} & \textbf{16.3} & \textbf{43.8} & \textbf{33.8} & \textbf{28.8} & \textbf{26.8} & \textbf{33.3} & \textbf{26.2} & \textbf{21.0} & \textbf{19.1} \\
\bottomrule
\end{tabular}

\vspace{4pt}
\begin{tabular}{l cccc @{\hspace{10pt}} cccc @{\hspace{10pt}} cccc}
\toprule
Method & \multicolumn{4}{c}{MiniMax H3} & \multicolumn{4}{c}{FLUX.1-dev} & \multicolumn{4}{c}{Qwen-Image-2512} \\
\cmidrule(lr){2-5}\cmidrule(lr){6-9}\cmidrule(lr){10-13}
 & $\approx$2$\times$ & $\approx$3$\times$ & $\approx$4$\times$ & $\approx$5$\times$ & $\approx$2$\times$ & $\approx$3$\times$ & $\approx$4$\times$ & $\approx$5$\times$ & $\approx$2$\times$ & $\approx$3$\times$ & $\approx$4$\times$ & $\approx$5$\times$ \\
\midrule
DiCache & 25.5 & 22.5 & 20.2 & 18.3 & 28.0 & 22.6 & 19.2 & \nc & 29.5 & 23.6 & 16.7 & \nc \\
EasyCache & 31.9 & 26.2 & 20.7 & \nc & 26.7 & 23.9 & 21.9 & 19.5 & 28.8 & 24.3 & 22.2 & 21.3 \\
MagCache & 28.6 & 24.9 & \nc & \nc & 28.0 & 23.2 & 19.9 & \nc & 28.0 & \nc & \nc & \nc \\
SeaCache & 32.6 & 19.8 & 19.0 & 17.7 & 29.5 & 21.9 & 20.4 & 18.0 & 31.7 & 24.1 & 19.7 & 17.6 \\
SoftCache & 27.1 & 21.8 & 20.0 & 19.1 & 30.7 & 25.6 & 22.1 & 19.0 & 30.9 & 25.8 & 21.9 & 19.8 \\
TaylorSeer & 19.5 & 16.1 & 15.5 & 14.6 & 18.2 & 15.6 & 12.5 & 10.7 & 18.4 & 11.0 & 7.3 & 5.8 \\
TeaCache & 20.5 & 18.8 & 16.1 & 16.0 & 19.7 & 16.3 & 15.6 & 14.7 & 27.3 & 20.2 & 18.1 & 16.4 \\
\addlinespace[2pt]
Uncached, fewer steps & 18.7 & 17.1 & 16.3 & \nc & 16.3 & 14.5 & 13.7 & \nc & 20.5 & 17.6 & 15.7 & \nc \\
\midrule
\rowcolor{ourshade}\cache{} & \textbf{33.7} & \textbf{26.8} & \textbf{22.3} & \textbf{20.5} & \textbf{33.7} & \textbf{27.7} & \textbf{23.2} & \textbf{20.6} & \textbf{32.7} & \textbf{29.2} & \textbf{23.7} & \textbf{21.9} \\
\bottomrule
\end{tabular}
\end{table*}

\begin{figure*}[p]\centering
\includegraphics[width=\textwidth]{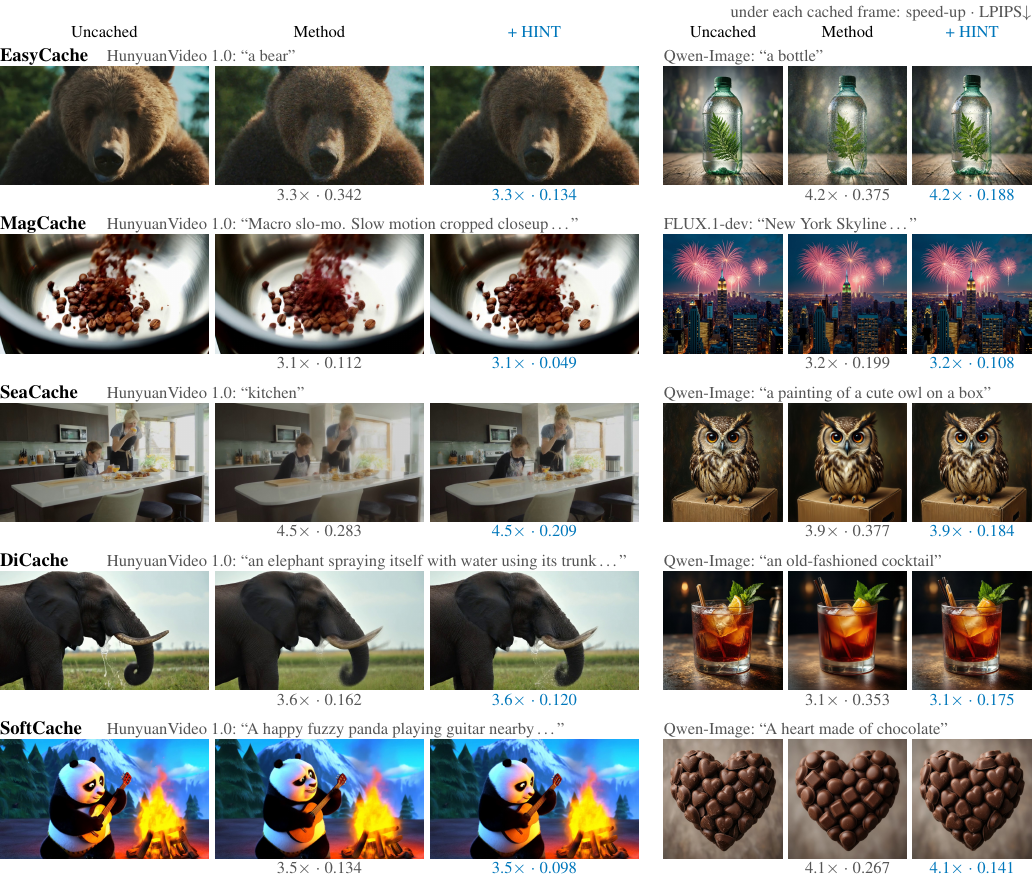}
\caption{\method{} brings each existing caching method's output closer to the uncached one. One method per row with two examples: the uncached output, the method at one of its settings and the same setting with \method{}; beneath each cached frame the run's speed-up and its LPIPS to the uncached output. Video examples show one frame.}
\label{fig:frames-hint}
\end{figure*}
\begin{figure*}[p]\ContinuedFloat\centering
\includegraphics[width=\textwidth]{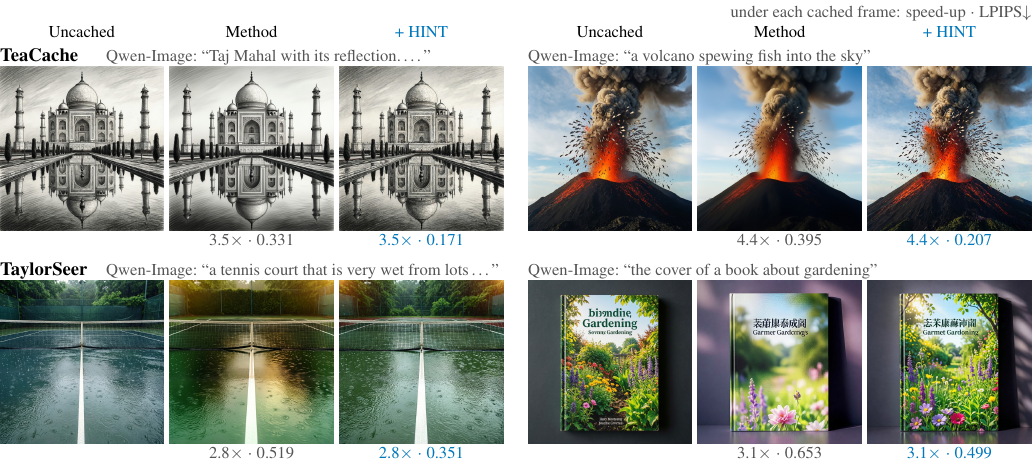}
\caption{\method{} brings each existing caching method's output closer to the uncached one, continued.}
\end{figure*}
\begin{table*}[p]\centering\footnotesize\setlength{\tabcolsep}{5pt}\renewcommand{\arraystretch}{0.9}
\caption{SSIM to the uncached output of the runs of \cref{tab:supp-bands}. Bold: best.}
\label{tab:supp-ssim}
\begin{tabular}{l cccc @{\hspace{10pt}} cccc @{\hspace{10pt}} cccc}
\toprule
Method & \multicolumn{4}{c}{Wan2.1-14B 720p} & \multicolumn{4}{c}{Wan2.1-1.3B} & \multicolumn{4}{c}{Wan2.1-1.3B, DPM-Solver++} \\
\cmidrule(lr){2-5}\cmidrule(lr){6-9}\cmidrule(lr){10-13}
 & $\approx$2$\times$ & $\approx$3$\times$ & $\approx$4$\times$ & $\approx$5$\times$ & $\approx$2$\times$ & $\approx$3$\times$ & $\approx$4$\times$ & $\approx$5$\times$ & $\approx$2$\times$ & $\approx$3$\times$ & $\approx$4$\times$ & $\approx$5$\times$ \\
\midrule
DiCache & 0.900 & 0.816 & 0.756 & \nc & 0.819 & 0.675 & 0.562 & \nc & 0.819 & 0.678 & 0.564 & \nc \\
EasyCache & 0.916 & 0.791 & 0.667 & \nc & 0.884 & 0.697 & 0.520 & \nc & 0.886 & 0.692 & 0.511 & \nc \\
MagCache & 0.889 & 0.856 & \nc & \nc & 0.813 & 0.786 & \nc & \nc & 0.805 & 0.790 & \nc & \nc \\
SeaCache & 0.936 & 0.805 & 0.704 & 0.636 & 0.883 & 0.662 & 0.570 & 0.543 & \nc & \nc & \nc & \nc \\
TaylorSeer & \nc & \nc & \nc & \nc & 0.480 & 0.432 & 0.412 & 0.407 & 0.496 & 0.442 & 0.419 & 0.414 \\
TeaCache & 0.881 & 0.789 & 0.759 & 0.745 & 0.777 & 0.584 & 0.518 & 0.485 & 0.702 & 0.604 & 0.558 & 0.496 \\
\addlinespace[2pt]
Uncached, fewer steps & 0.565 & 0.536 & 0.525 & \nc & 0.537 & 0.481 & 0.450 & \nc & 0.554 & 0.491 & 0.459 & \nc \\
\midrule
\rowcolor{ourshade}\cache{} & \textbf{0.956} & \textbf{0.908} & \textbf{0.835} & \textbf{0.773} & \textbf{0.918} & \textbf{0.849} & \textbf{0.722} & \textbf{0.675} & \textbf{0.925} & \textbf{0.826} & \textbf{0.730} & \textbf{0.678} \\
\bottomrule
\end{tabular}

\vspace{4pt}
\begin{tabular}{l ccc @{\hspace{10pt}} cccc @{\hspace{10pt}} cccc}
\toprule
Method & \multicolumn{3}{c}{Wan2.2-A14B} & \multicolumn{4}{c}{HunyuanVideo 1.0} & \multicolumn{4}{c}{HunyuanVideo-1.5} \\
\cmidrule(lr){2-4}\cmidrule(lr){5-8}\cmidrule(lr){9-12}
 & $\approx$2$\times$ & $\approx$3$\times$ & $\approx$4$\times$ & $\approx$2$\times$ & $\approx$3$\times$ & $\approx$4$\times$ & $\approx$5$\times$ & $\approx$2$\times$ & $\approx$3$\times$ & $\approx$4$\times$ & $\approx$5$\times$ \\
\midrule
DiCache & 0.682 & 0.606 & 0.528 & 0.974 & 0.931 & 0.750 & \nc & 0.824 & 0.772 & 0.736 & 0.656 \\
EasyCache & 0.772 & 0.635 & 0.543 & 0.982 & 0.910 & 0.759 & 0.637 & 0.945 & 0.841 & 0.705 & \nc \\
MagCache & 0.764 & \nc & \nc & 0.975 & 0.922 & \nc & \nc & 0.842 & 0.820 & \nc & \nc \\
SeaCache & \nc & \nc & \nc & 0.981 & 0.903 & 0.824 & 0.711 & 0.931 & 0.834 & 0.722 & 0.631 \\
SoftCache & \nc & \nc & \nc & 0.985 & 0.949 & 0.876 & 0.769 & 0.932 & 0.797 & 0.660 & 0.648 \\
TaylorSeer & \nc & \nc & \nc & 0.721 & 0.678 & 0.660 & 0.652 & 0.593 & 0.547 & 0.529 & 0.522 \\
TeaCache & 0.620 & 0.475 & 0.467 & 0.825 & 0.766 & 0.725 & 0.701 & 0.891 & 0.846 & 0.743 & \nc \\
\addlinespace[2pt]
Uncached, fewer steps & 0.482 & 0.436 & \nc & 0.721 & 0.686 & 0.672 & \nc & 0.596 & 0.561 & 0.548 & \nc \\
\midrule
\rowcolor{ourshade}\cache{} & \textbf{0.849} & \textbf{0.700} & \textbf{0.617} & \textbf{0.991} & \textbf{0.958} & \textbf{0.913} & \textbf{0.887} & \textbf{0.958} & \textbf{0.876} & \textbf{0.762} & \textbf{0.715} \\
\bottomrule
\end{tabular}

\vspace{4pt}
\begin{tabular}{l cccc @{\hspace{10pt}} cccc @{\hspace{10pt}} cccc}
\toprule
Method & \multicolumn{4}{c}{MiniMax H3} & \multicolumn{4}{c}{FLUX.1-dev} & \multicolumn{4}{c}{Qwen-Image-2512} \\
\cmidrule(lr){2-5}\cmidrule(lr){6-9}\cmidrule(lr){10-13}
 & $\approx$2$\times$ & $\approx$3$\times$ & $\approx$4$\times$ & $\approx$5$\times$ & $\approx$2$\times$ & $\approx$3$\times$ & $\approx$4$\times$ & $\approx$5$\times$ & $\approx$2$\times$ & $\approx$3$\times$ & $\approx$4$\times$ & $\approx$5$\times$ \\
\midrule
DiCache & 0.855 & 0.797 & 0.741 & 0.668 & 0.916 & 0.815 & 0.646 & \nc & 0.950 & 0.821 & 0.505 & \nc \\
EasyCache & 0.931 & 0.840 & 0.705 & \nc & 0.913 & 0.860 & 0.795 & 0.678 & 0.949 & 0.883 & 0.815 & 0.774 \\
MagCache & 0.902 & 0.832 & \nc & \nc & 0.917 & 0.846 & 0.748 & \nc & 0.916 & \nc & \nc & \nc \\
SeaCache & 0.943 & 0.736 & 0.713 & 0.684 & 0.936 & 0.825 & 0.788 & 0.700 & 0.958 & 0.858 & 0.716 & 0.612 \\
SoftCache & 0.877 & 0.774 & 0.731 & 0.711 & 0.944 & 0.875 & 0.827 & 0.750 & 0.957 & 0.874 & 0.798 & 0.719 \\
TaylorSeer & 0.729 & 0.642 & 0.615 & 0.581 & 0.759 & 0.676 & 0.510 & 0.448 & 0.772 & 0.444 & 0.276 & 0.211 \\
TeaCache & 0.757 & 0.715 & 0.647 & 0.645 & 0.799 & 0.697 & 0.669 & 0.632 & 0.925 & 0.798 & 0.687 & 0.633 \\
\addlinespace[2pt]
Uncached, fewer steps & 0.707 & 0.665 & 0.651 & \nc & 0.698 & 0.638 & 0.604 & \nc & 0.837 & 0.759 & 0.683 & \nc \\
\midrule
\rowcolor{ourshade}\cache{} & \textbf{0.946} & \textbf{0.867} & \textbf{0.782} & \textbf{0.743} & \textbf{0.969} & \textbf{0.919} & \textbf{0.838} & \textbf{0.768} & \textbf{0.971} & \textbf{0.948} & \textbf{0.861} & \textbf{0.805} \\
\bottomrule
\end{tabular}
\end{table*}

\begin{figure*}[p]\centering
\includegraphics[width=\textwidth]{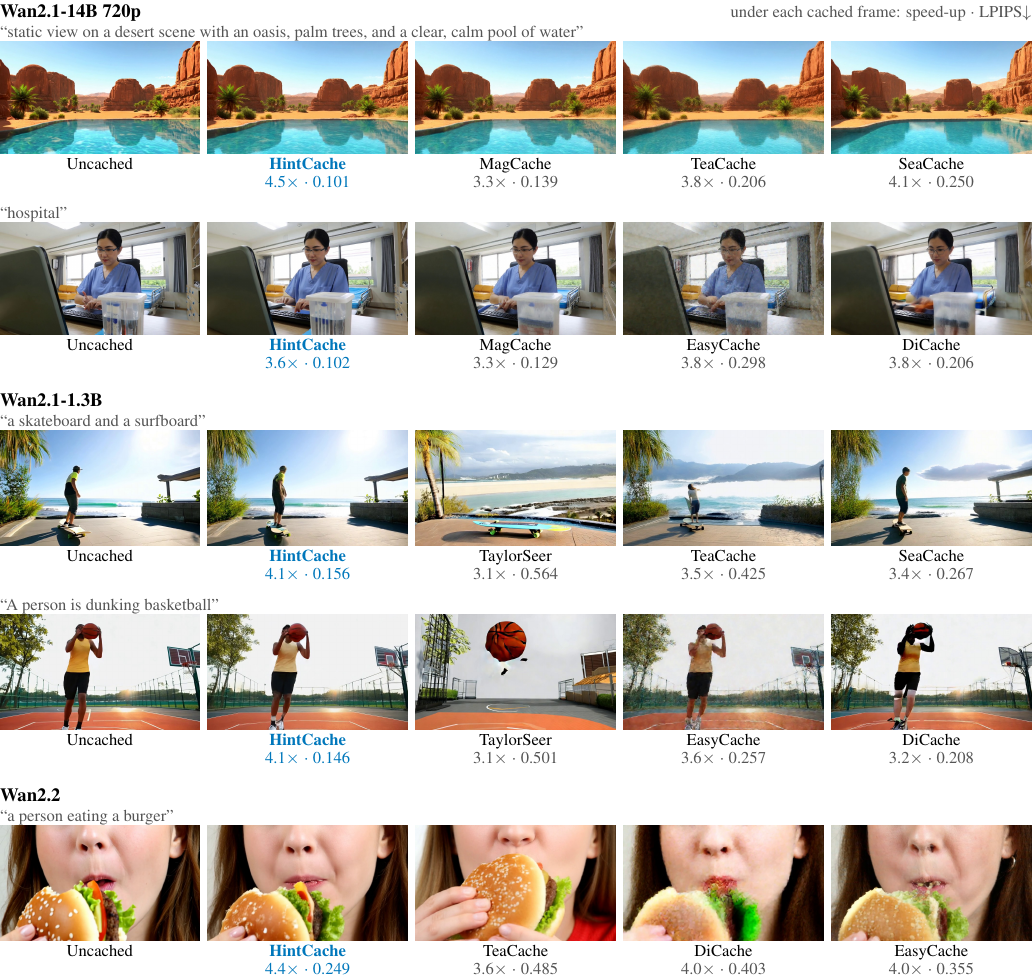}
\caption{Near $4\times$, \cache{}'s output is the closest to the uncached one in every row. One prompt per row: the uncached output, \cache{} and three existing caching methods, each at a setting near $4\times$; beneath each cached frame the run's speed-up and its LPIPS to the uncached output. Video rows show one frame.}
\label{fig:frames}
\end{figure*}
\begin{figure*}[p]\ContinuedFloat\centering
\includegraphics[width=\textwidth]{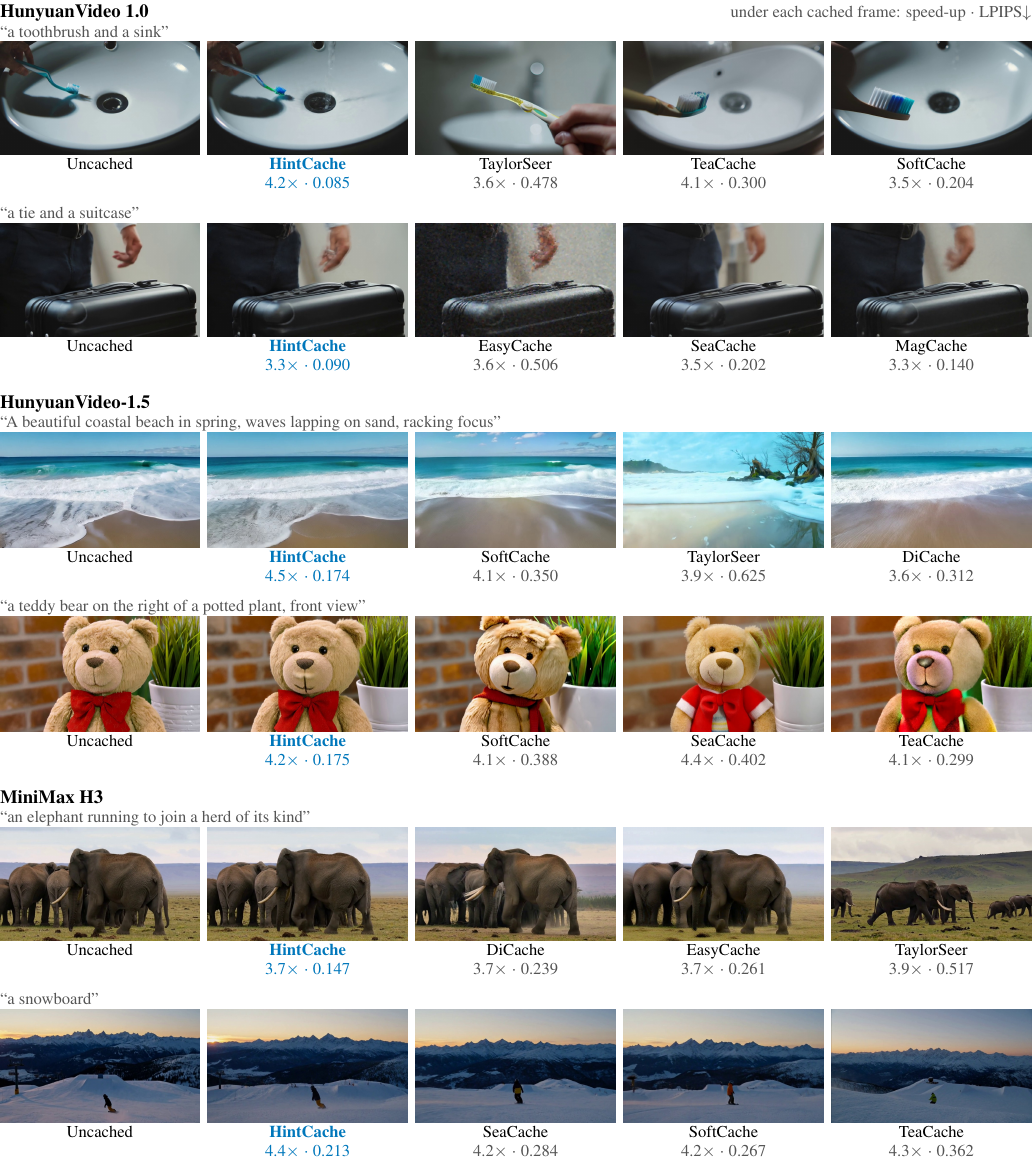}
\caption{Near $4\times$, \cache{}'s output is the closest to the uncached one in every row, continued.}
\end{figure*}
\begin{figure*}[p]\ContinuedFloat\centering
\includegraphics[width=\textwidth]{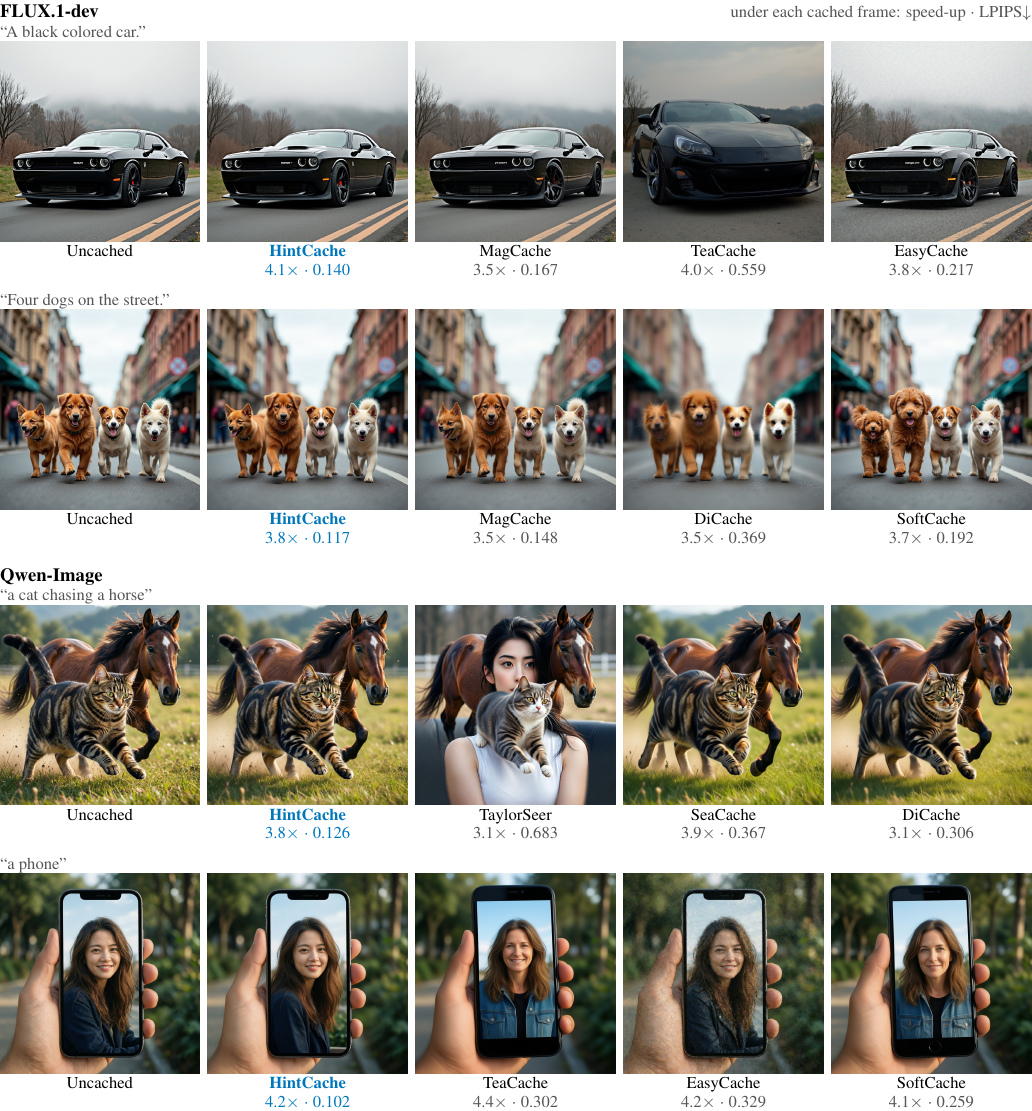}
\caption{Near $4\times$, \cache{}'s output is the closest to the uncached one in every row, continued.}
\end{figure*}
\providecommand{\qualityallgapvbench}{?}\providecommand{\qualityallgapimagereward}{?}\providecommand{\qualityallgapclip}{?}\IfFileExists{tables/views/quality_targets_note.tex}{\providecommand{\qualityallgapvbench}{}\renewcommand{\qualityallgapvbench}{0.021}%
\providecommand{\qualityallgapimagereward}{}\renewcommand{\qualityallgapimagereward}{0.065}%
\providecommand{\qualityallgapclip}{}\renewcommand{\qualityallgapclip}{0.21}%
}{}
\begin{table*}[tp]\centering\footnotesize\setlength{\tabcolsep}{5pt}\renewcommand{\arraystretch}{0.93}
\caption{The quality scores of the runs of \cref{tab:supp-bands}, under the uncached output's: the VBench total on the video models, over each setting's own prompts (\cref{sec:supp-setup}), ImageReward on the image models and, in the last block, their CLIP score. Over every target \cache{} stays within $\qualityallgapvbench$ of the uncached VBench total, $\qualityallgapimagereward$ of its ImageReward and $\qualityallgapclip$ of its CLIP score. Darker cells: further below the uncached score.}
\label{tab:supp-quality}
\begin{tabular}{l cccc @{\hspace{10pt}} cccc @{\hspace{10pt}} cccc}
\toprule
Method & \multicolumn{4}{c}{Wan2.1-14B 720p} & \multicolumn{4}{c}{Wan2.1-1.3B} & \multicolumn{4}{c}{Wan2.1-1.3B, DPM-Solver++} \\
\cmidrule(lr){2-5}\cmidrule(lr){6-9}\cmidrule(lr){10-13}
 & $\approx$2$\times$ & $\approx$3$\times$ & $\approx$4$\times$ & $\approx$5$\times$ & $\approx$2$\times$ & $\approx$3$\times$ & $\approx$4$\times$ & $\approx$5$\times$ & $\approx$2$\times$ & $\approx$3$\times$ & $\approx$4$\times$ & $\approx$5$\times$ \\
\midrule
Uncached & \multicolumn{4}{c}{0.820} & \multicolumn{4}{c}{0.803} & \multicolumn{4}{c}{0.807} \\
\addlinespace[2pt]
DiCache & \cellcolor{seqshade!0}0.820 & \cellcolor{seqshade!2}0.818 & \cellcolor{seqshade!29}0.796 & \nc & \cellcolor{seqshade!0}0.810 & \cellcolor{seqshade!7}0.797 & \cellcolor{seqshade!90}0.731 & \nc & \cellcolor{seqshade!0}0.808 & \cellcolor{seqshade!21}0.790 & \cellcolor{seqshade!71}0.750 & \nc \\
EasyCache & \cellcolor{seqshade!2}0.818 & \cellcolor{seqshade!16}0.807 & \cellcolor{seqshade!50}0.779 & \nc & \cellcolor{seqshade!0}0.804 & \cellcolor{seqshade!24}0.784 & \cellcolor{seqshade!85}0.735 & \nc & \cellcolor{seqshade!9}0.800 & \cellcolor{seqshade!26}0.786 & \cellcolor{seqshade!100}0.726 & \nc \\
MagCache & \cellcolor{seqshade!1}0.819 & \cellcolor{seqshade!4}0.817 & \nc & \nc & \cellcolor{seqshade!0}0.807 & \cellcolor{seqshade!0}0.803 & \nc & \nc & \cellcolor{seqshade!4}0.804 & \cellcolor{seqshade!6}0.802 & \nc & \nc \\
SeaCache & \cellcolor{seqshade!1}0.819 & \cellcolor{seqshade!20}0.804 & \cellcolor{seqshade!22}0.802 & \cellcolor{seqshade!13}0.809 & \cellcolor{seqshade!0}0.804 & \cellcolor{seqshade!0}0.805 & \cellcolor{seqshade!26}0.782 & \cellcolor{seqshade!35}0.775 & \nc & \nc & \nc & \nc \\
TaylorSeer & \nc & \nc & \nc & \nc & \cellcolor{seqshade!16}0.790 & \cellcolor{seqshade!34}0.776 & \cellcolor{seqshade!81}0.738 & \cellcolor{seqshade!100}0.687 & \cellcolor{seqshade!25}0.787 & \cellcolor{seqshade!43}0.772 & \cellcolor{seqshade!87}0.737 & \cellcolor{seqshade!100}0.686 \\
TeaCache & \cellcolor{seqshade!4}0.817 & \cellcolor{seqshade!21}0.803 & \cellcolor{seqshade!33}0.793 & \cellcolor{seqshade!32}0.794 & \cellcolor{seqshade!0}0.809 & \cellcolor{seqshade!11}0.794 & \cellcolor{seqshade!10}0.795 & \cellcolor{seqshade!36}0.774 & \cellcolor{seqshade!0}0.808 & \cellcolor{seqshade!12}0.797 & \cellcolor{seqshade!12}0.797 & \cellcolor{seqshade!43}0.772 \\
\addlinespace[2pt]
Uncached, fewer steps & \cellcolor{seqshade!10}0.812 & \cellcolor{seqshade!5}0.816 & \cellcolor{seqshade!16}0.807 & \nc & \cellcolor{seqshade!0}0.806 & \cellcolor{seqshade!12}0.793 & \cellcolor{seqshade!19}0.788 & \nc & \cellcolor{seqshade!17}0.793 & \cellcolor{seqshade!22}0.789 & \cellcolor{seqshade!33}0.780 & \nc \\
\midrule
\rowcolor{ourshade}\cache{} & \cellcolor{seqshade!0!ourshade}0.820 & \cellcolor{seqshade!0!ourshade}0.822 & \cellcolor{seqshade!4!ourshade}0.817 & \cellcolor{seqshade!20!ourshade}0.804 & \cellcolor{seqshade!0!ourshade}0.804 & \cellcolor{seqshade!1!ourshade}0.802 & \cellcolor{seqshade!1!ourshade}0.802 & \cellcolor{seqshade!1!ourshade}0.802 & \cellcolor{seqshade!0!ourshade}0.807 & \cellcolor{seqshade!6!ourshade}0.802 & \cellcolor{seqshade!10!ourshade}0.799 & \cellcolor{seqshade!11!ourshade}0.798 \\
\bottomrule
\end{tabular}

\vspace{4pt}
\begin{tabular}{l ccc @{\hspace{10pt}} cccc @{\hspace{10pt}} cccc}
\toprule
Method & \multicolumn{3}{c}{Wan2.2-A14B} & \multicolumn{4}{c}{HunyuanVideo 1.0} & \multicolumn{4}{c}{HunyuanVideo-1.5} \\
\cmidrule(lr){2-4}\cmidrule(lr){5-8}\cmidrule(lr){9-12}
 & $\approx$2$\times$ & $\approx$3$\times$ & $\approx$4$\times$ & $\approx$2$\times$ & $\approx$3$\times$ & $\approx$4$\times$ & $\approx$5$\times$ & $\approx$2$\times$ & $\approx$3$\times$ & $\approx$4$\times$ & $\approx$5$\times$ \\
\midrule
Uncached & \multicolumn{3}{c}{0.830} & \multicolumn{4}{c}{0.813} & \multicolumn{4}{c}{0.824} \\
\addlinespace[2pt]
DiCache & \cellcolor{seqshade!4}0.827 & \cellcolor{seqshade!18}0.815 & \cellcolor{seqshade!100}0.740 & \cellcolor{seqshade!0}0.814 & \cellcolor{seqshade!2}0.811 & \cellcolor{seqshade!98}0.733 & \nc & \cellcolor{seqshade!4}0.821 & \cellcolor{seqshade!24}0.804 & \cellcolor{seqshade!53}0.780 & \cellcolor{seqshade!100}0.722 \\
EasyCache & \cellcolor{seqshade!1}0.829 & \cellcolor{seqshade!17}0.816 & \cellcolor{seqshade!61}0.779 & \cellcolor{seqshade!0}0.813 & \cellcolor{seqshade!17}0.799 & \cellcolor{seqshade!30}0.789 & \cellcolor{seqshade!64}0.761 & \cellcolor{seqshade!2}0.822 & \cellcolor{seqshade!8}0.817 & \cellcolor{seqshade!74}0.763 & \nc \\
MagCache & \cellcolor{seqshade!10}0.822 & \nc & \nc & \cellcolor{seqshade!2}0.811 & \cellcolor{seqshade!6}0.808 & \nc & \nc & \cellcolor{seqshade!0}0.825 & \cellcolor{seqshade!0}0.829 & \nc & \nc \\
SeaCache & \nc & \nc & \nc & \cellcolor{seqshade!0}0.813 & \cellcolor{seqshade!5}0.809 & \cellcolor{seqshade!15}0.801 & \cellcolor{seqshade!16}0.800 & \cellcolor{seqshade!1}0.823 & \cellcolor{seqshade!10}0.816 & \cellcolor{seqshade!29}0.800 & \cellcolor{seqshade!21}0.807 \\
SoftCache & \nc & \nc & \nc & \cellcolor{seqshade!5}0.809 & \cellcolor{seqshade!5}0.809 & \cellcolor{seqshade!2}0.811 & \cellcolor{seqshade!0}0.815 & \cellcolor{seqshade!2}0.822 & \cellcolor{seqshade!0}0.825 & \cellcolor{seqshade!16}0.811 & \cellcolor{seqshade!29}0.800 \\
TaylorSeer & \nc & \nc & \nc & \cellcolor{seqshade!4}0.810 & \cellcolor{seqshade!23}0.794 & \cellcolor{seqshade!26}0.792 & \cellcolor{seqshade!33}0.786 & \cellcolor{seqshade!15}0.812 & \cellcolor{seqshade!16}0.811 & \cellcolor{seqshade!41}0.790 & \cellcolor{seqshade!64}0.771 \\
TeaCache & \cellcolor{seqshade!4}0.827 & \cellcolor{seqshade!12}0.820 & \cellcolor{seqshade!18}0.815 & \cellcolor{seqshade!14}0.802 & \cellcolor{seqshade!0}0.813 & \cellcolor{seqshade!21}0.796 & \cellcolor{seqshade!32}0.787 & \cellcolor{seqshade!2}0.822 & \cellcolor{seqshade!5}0.820 & \cellcolor{seqshade!52}0.781 & \nc \\
\addlinespace[2pt]
Uncached, fewer steps & \cellcolor{seqshade!16}0.817 & \cellcolor{seqshade!10}0.822 & \nc & \cellcolor{seqshade!11}0.804 & \cellcolor{seqshade!27}0.791 & \cellcolor{seqshade!32}0.787 & \nc & \cellcolor{seqshade!7}0.818 & \cellcolor{seqshade!0}0.825 & \cellcolor{seqshade!24}0.804 & \nc \\
\midrule
\rowcolor{ourshade}\cache{} & \cellcolor{seqshade!0!ourshade}0.831 & \cellcolor{seqshade!2!ourshade}0.828 & \cellcolor{seqshade!10!ourshade}0.822 & \cellcolor{seqshade!1!ourshade}0.812 & \cellcolor{seqshade!4!ourshade}0.810 & \cellcolor{seqshade!10!ourshade}0.805 & \cellcolor{seqshade!15!ourshade}0.801 & \cellcolor{seqshade!0!ourshade}0.827 & \cellcolor{seqshade!7!ourshade}0.818 & \cellcolor{seqshade!0!ourshade}0.824 & \cellcolor{seqshade!25!ourshade}0.803 \\
\bottomrule
\end{tabular}

\vspace{4pt}
\begin{tabular}{l cccc @{\hspace{10pt}} cccc @{\hspace{10pt}} cccc}
\toprule
Method & \multicolumn{4}{c}{MiniMax H3} & \multicolumn{4}{c}{FLUX.1-dev} & \multicolumn{4}{c}{Qwen-Image-2512} \\
\cmidrule(lr){2-5}\cmidrule(lr){6-9}\cmidrule(lr){10-13}
 & $\approx$2$\times$ & $\approx$3$\times$ & $\approx$4$\times$ & $\approx$5$\times$ & $\approx$2$\times$ & $\approx$3$\times$ & $\approx$4$\times$ & $\approx$5$\times$ & $\approx$2$\times$ & $\approx$3$\times$ & $\approx$4$\times$ & $\approx$5$\times$ \\
\midrule
Uncached & \multicolumn{4}{c}{0.807} & \multicolumn{4}{c}{0.996} & \multicolumn{4}{c}{1.327} \\
\addlinespace[2pt]
DiCache & \cellcolor{seqshade!0}0.807 & \cellcolor{seqshade!0}0.807 & \cellcolor{seqshade!17}0.793 & \cellcolor{seqshade!100}0.710 & \cellcolor{seqshade!0}0.998 & \cellcolor{seqshade!42}0.954 & \cellcolor{seqshade!100}0.392 & \nc & \cellcolor{seqshade!6}1.319 & \cellcolor{seqshade!37}1.278 & \cellcolor{seqshade!100}0.627 & \nc \\
EasyCache & \cellcolor{seqshade!1}0.806 & \cellcolor{seqshade!7}0.801 & \cellcolor{seqshade!47}0.769 & \nc & \cellcolor{seqshade!0}0.999 & \cellcolor{seqshade!0}1.003 & \cellcolor{seqshade!57}0.939 & \cellcolor{seqshade!100}0.861 & \cellcolor{seqshade!0}1.332 & \cellcolor{seqshade!22}1.298 & \cellcolor{seqshade!42}1.271 & \cellcolor{seqshade!67}1.238 \\
MagCache & \cellcolor{seqshade!1}0.806 & \cellcolor{seqshade!1}0.806 & \nc & \nc & \cellcolor{seqshade!2}0.994 & \cellcolor{seqshade!1}0.995 & \cellcolor{seqshade!21}0.975 & \nc & \cellcolor{seqshade!9}1.315 & \nc & \nc & \nc \\
SeaCache & \cellcolor{seqshade!0}0.808 & \cellcolor{seqshade!0}0.808 & \cellcolor{seqshade!5}0.803 & \cellcolor{seqshade!0}0.808 & \cellcolor{seqshade!0}1.001 & \cellcolor{seqshade!14}0.982 & \cellcolor{seqshade!9}0.987 & \cellcolor{seqshade!79}0.917 & \cellcolor{seqshade!2}1.324 & \cellcolor{seqshade!16}1.306 & \cellcolor{seqshade!60}1.248 & \cellcolor{seqshade!78}1.223 \\
SoftCache & \cellcolor{seqshade!4}0.804 & \cellcolor{seqshade!5}0.803 & \cellcolor{seqshade!4}0.804 & \cellcolor{seqshade!10}0.799 & \cellcolor{seqshade!3}0.993 & \cellcolor{seqshade!4}0.992 & \cellcolor{seqshade!17}0.979 & \cellcolor{seqshade!36}0.960 & \cellcolor{seqshade!2}1.324 & \cellcolor{seqshade!19}1.302 & \cellcolor{seqshade!27}1.291 & \cellcolor{seqshade!54}1.256 \\
TaylorSeer & \cellcolor{seqshade!0}0.807 & \cellcolor{seqshade!1}0.806 & \cellcolor{seqshade!2}0.805 & \cellcolor{seqshade!5}0.803 & \cellcolor{seqshade!6}0.990 & \cellcolor{seqshade!53}0.943 & \cellcolor{seqshade!100}0.608 & \cellcolor{seqshade!100}-0.105 & \cellcolor{seqshade!35}1.281 & \cellcolor{seqshade!100}0.740 & \cellcolor{seqshade!100}-1.186 & \cellcolor{seqshade!100}-2.114 \\
TeaCache & \cellcolor{seqshade!2}0.805 & \cellcolor{seqshade!0}0.807 & \cellcolor{seqshade!1}0.806 & \cellcolor{seqshade!2}0.805 & \cellcolor{seqshade!0}1.002 & \cellcolor{seqshade!13}0.983 & \cellcolor{seqshade!39}0.957 & \cellcolor{seqshade!97}0.899 & \cellcolor{seqshade!2}1.324 & \cellcolor{seqshade!14}1.309 & \cellcolor{seqshade!54}1.255 & \cellcolor{seqshade!63}1.244 \\
\addlinespace[2pt]
Uncached, fewer steps & \cellcolor{seqshade!2}0.805 & \cellcolor{seqshade!2}0.805 & \cellcolor{seqshade!0}0.809 & \nc & \cellcolor{seqshade!4}0.992 & \cellcolor{seqshade!38}0.958 & \cellcolor{seqshade!95}0.901 & \nc & \cellcolor{seqshade!0}1.329 & \cellcolor{seqshade!0}1.330 & \cellcolor{seqshade!17}1.304 & \nc \\
\midrule
\rowcolor{ourshade}\cache{} & \cellcolor{seqshade!0!ourshade}0.807 & \cellcolor{seqshade!5!ourshade}0.803 & \cellcolor{seqshade!0!ourshade}0.810 & \cellcolor{seqshade!5!ourshade}0.803 & \cellcolor{seqshade!0!ourshade}1.007 & \cellcolor{seqshade!0!ourshade}1.010 & \cellcolor{seqshade!30!ourshade}0.966 & \cellcolor{seqshade!63!ourshade}0.933 & \cellcolor{seqshade!5!ourshade}1.321 & \cellcolor{seqshade!6!ourshade}1.319 & \cellcolor{seqshade!42!ourshade}1.271 & \cellcolor{seqshade!49!ourshade}1.262 \\
\bottomrule
\end{tabular}

\vspace{4pt}
\begin{tabular}{l cccc @{\hspace{10pt}} cccc}
\toprule
Method & \multicolumn{4}{c}{FLUX.1-dev, CLIP score} & \multicolumn{4}{c}{Qwen-Image-2512, CLIP score} \\
\cmidrule(lr){2-5}\cmidrule(lr){6-9}
 & $\approx$2$\times$ & $\approx$3$\times$ & $\approx$4$\times$ & $\approx$5$\times$ & $\approx$2$\times$ & $\approx$3$\times$ & $\approx$4$\times$ & $\approx$5$\times$ \\
\midrule
Uncached & \multicolumn{4}{c}{27.71} & \multicolumn{4}{c}{27.78} \\
\addlinespace[2pt]
DiCache & \cellcolor{seqshade!5}27.57 & \cellcolor{seqshade!11}27.40 & \cellcolor{seqshade!26}26.98 & \nc & \cellcolor{seqshade!1}27.75 & \cellcolor{seqshade!0}27.88 & \cellcolor{seqshade!10}27.49 & \nc \\
EasyCache & \cellcolor{seqshade!0}27.82 & \cellcolor{seqshade!0}27.79 & \cellcolor{seqshade!0}28.04 & \cellcolor{seqshade!0}28.53 & \cellcolor{seqshade!0}27.78 & \cellcolor{seqshade!0}28.18 & \cellcolor{seqshade!0}28.85 & \cellcolor{seqshade!0}29.32 \\
MagCache & \cellcolor{seqshade!0}27.73 & \cellcolor{seqshade!3}27.64 & \cellcolor{seqshade!0}28.02 & \nc & \cellcolor{seqshade!0}27.91 & \nc & \nc & \nc \\
SeaCache & \cellcolor{seqshade!2}27.66 & \cellcolor{seqshade!0}27.75 & \cellcolor{seqshade!0}27.79 & \cellcolor{seqshade!0}27.71 & \cellcolor{seqshade!0}27.84 & \cellcolor{seqshade!0}27.95 & \cellcolor{seqshade!0}27.90 & \cellcolor{seqshade!0}27.80 \\
SoftCache & \cellcolor{seqshade!2}27.66 & \cellcolor{seqshade!0}27.71 & \cellcolor{seqshade!3}27.62 & \cellcolor{seqshade!0}27.75 & \cellcolor{seqshade!0}27.77 & \cellcolor{seqshade!0}27.83 & \cellcolor{seqshade!0}27.92 & \cellcolor{seqshade!0}27.88 \\
TaylorSeer & \cellcolor{seqshade!0}27.82 & \cellcolor{seqshade!5}27.58 & \cellcolor{seqshade!41}26.58 & \cellcolor{seqshade!98}24.99 & \cellcolor{seqshade!1}27.76 & \cellcolor{seqshade!65}25.97 & \cellcolor{seqshade!100}21.55 & \cellcolor{seqshade!100}17.45 \\
TeaCache & \cellcolor{seqshade!3}27.64 & \cellcolor{seqshade!0}27.81 & \cellcolor{seqshade!7}27.52 & \cellcolor{seqshade!0}27.75 & \cellcolor{seqshade!0}27.80 & \cellcolor{seqshade!0}27.81 & \cellcolor{seqshade!0}27.79 & \cellcolor{seqshade!0}27.80 \\
\addlinespace[2pt]
Uncached, fewer steps & \cellcolor{seqshade!0}27.72 & \cellcolor{seqshade!7}27.51 & \cellcolor{seqshade!1}27.67 & \nc & \cellcolor{seqshade!0}27.79 & \cellcolor{seqshade!1}27.74 & \cellcolor{seqshade!4}27.68 & \nc \\
\midrule
\rowcolor{ourshade}\cache{} & \cellcolor{seqshade!0!ourshade}27.73 & \cellcolor{seqshade!0!ourshade}27.82 & \cellcolor{seqshade!0!ourshade}27.77 & \cellcolor{seqshade!0!ourshade}27.85 & \cellcolor{seqshade!1!ourshade}27.75 & \cellcolor{seqshade!2!ourshade}27.73 & \cellcolor{seqshade!0!ourshade}27.99 & \cellcolor{seqshade!0!ourshade}27.88 \\
\bottomrule
\end{tabular}
\end{table*}

\begin{table*}[tp]\centering\footnotesize\setlength{\tabcolsep}{4.5pt}\renewcommand{\arraystretch}{0.9}
\caption{\Cref{tab:ablation} on every model setting, at two values of $G$ each: every variant's speed-up and LPIPS, its LPIPS difference to the full design at the same $G$ and at the same speed-up, and its PSNR difference at the same speed-up. Grey: the $95\%$ interval of the paired difference includes zero. Below it, the guard on FLUX.1-dev at four further values of $G$.}
\label{tab:ablation-full}
\begin{tabular}{@{}l rr rrr @{\hspace{14pt}} rr rrr@{}}
\toprule
 & & & \multicolumn{2}{c}{$\Delta$LPIPS at the same} & $\Delta$PSNR & & & \multicolumn{2}{c}{$\Delta$LPIPS at the same} & $\Delta$PSNR \\
\cmidrule(lr){4-5}\cmidrule(lr){9-10}
Variant & Speed-up & LPIPS & $G$ & speed-up & (dB) & Speed-up & LPIPS & $G$ & speed-up & (dB) \\
\midrule
\emph{Wan2.1-14B 720p} & \multicolumn{5}{c}{$G=0.132$} & \multicolumn{5}{c}{$G=0.169$} \\
\rowcolor{ourshade}\cache{} (full design) & 3.13$\times$ & 0.060 &  &  &  & 3.52$\times$ & 0.079 &  &  &  \\
\quad Correction off & 3.23$\times$ & 0.108 & $+$0.049 & $+$0.043 & $-$0.64 & 3.62$\times$ & 0.137 & $+$0.058 & $+$0.053 & $-$0.49 \\
\quad Guidance cutoff off & 2.89$\times$ & 0.069 & $+$0.009 & $+$0.018 & $-$1.42 & 3.25$\times$ & 0.093 & $+$0.014 & $+$0.028 & $-$1.60 \\
\quad Cutoff and correction off & 2.99$\times$ & 0.099 & $+$0.040 & $+$0.044 & $-$1.37 & 3.36$\times$ & 0.128 & $+$0.049 & $+$0.058 & $-$1.31 \\
\quad Tolerance doubling off & 2.82$\times$ & 0.051 & $-$0.008 & $+$0.002 & $-$0.74 & 3.20$\times$ & 0.066 & $-$0.012 & {\color{nsgrey}$+$0.003} & $-$0.73 \\
\midrule
\emph{Wan2.1-1.3B} & \multicolumn{5}{c}{$G=0.182$} & \multicolumn{5}{c}{$G=0.221$} \\
\rowcolor{ourshade}\cache{} (full design) & 2.87$\times$ & 0.084 &  &  &  & 3.13$\times$ & 0.105 &  &  &  \\
\quad Correction off & 2.97$\times$ & 0.150 & $+$0.065 & $+$0.057 & $-$0.86 & 3.23$\times$ & 0.180 & $+$0.074 & $+$0.068 & $-$0.79 \\
\quad Guidance cutoff off & 2.71$\times$ & 0.093 & $+$0.008 & $+$0.018 & $-$1.21 & 2.95$\times$ & 0.114 & $+$0.009 & $+$0.022 & $-$1.25 \\
\quad Cutoff and correction off & 2.80$\times$ & 0.134 & $+$0.050 & $+$0.054 & $-$1.37 & 3.05$\times$ & 0.165 & $+$0.060 & $+$0.066 & $-$1.29 \\
\quad Tolerance doubling off & 2.68$\times$ & 0.072 & $-$0.012 & {\color{nsgrey}$-$0.001} & $-$0.42 & 2.94$\times$ & 0.091 & $-$0.014 & {\color{nsgrey}0.000} & $-$0.42 \\
\quad Step-index weights & 2.87$\times$ & 0.090 & $+$0.005 & $+$0.005 & $-$0.17 & 3.13$\times$ & 0.110 & $+$0.005 & $+$0.005 & $-$0.19 \\
\midrule
\emph{Wan2.1-1.3B, DPM-Solver++} & \multicolumn{5}{c}{$G=0.196$} & \multicolumn{5}{c}{$G=0.267$} \\
\rowcolor{ourshade}\cache{} (full design) & 2.83$\times$ & 0.081 &  &  &  & 3.26$\times$ & 0.111 &  &  &  \\
\quad Correction off & 2.92$\times$ & 0.143 & $+$0.061 & $+$0.054 & $-$0.90 & 3.36$\times$ & 0.190 & $+$0.078 & $+$0.068 & $-$0.69 \\
\quad Guidance cutoff off & 2.66$\times$ & 0.090 & $+$0.009 & $+$0.017 & $-$1.16 & 3.05$\times$ & 0.123 & $+$0.012 & $+$0.023 & $-$1.16 \\
\quad Cutoff and correction off & 2.74$\times$ & 0.128 & $+$0.047 & $+$0.051 & $-$1.35 & 3.17$\times$ & 0.175 & $+$0.063 & $+$0.068 & $-$1.26 \\
\quad Tolerance doubling off & 2.62$\times$ & 0.069 & $-$0.012 & {\color{nsgrey}$-$0.001} & $-$0.33 & 3.04$\times$ & 0.096 & $-$0.015 & {\color{nsgrey}$-$0.002} & $-$0.42 \\
\midrule
\emph{Wan2.2-A14B} & \multicolumn{5}{c}{$G=0.362$} & \multicolumn{5}{c}{$G=0.385$} \\
\rowcolor{ourshade}\cache{} (full design) & 2.80$\times$ & 0.178 &  &  &  & 2.88$\times$ & 0.187 &  &  &  \\
\quad Correction off & 2.89$\times$ & 0.223 & $+$0.045 & $+$0.036 & {\color{nsgrey}$+$0.04} & 2.96$\times$ & 0.234 & $+$0.046 & $+$0.036 & {\color{nsgrey}$+$0.07} \\
\quad Guidance cutoff off & 2.65$\times$ & 0.179 & {\color{nsgrey}$+$0.001} & $+$0.013 & $-$0.64 & 2.72$\times$ & 0.188 & {\color{nsgrey}$+$0.001} & $+$0.014 & $-$0.64 \\
\quad Cutoff and correction off & 2.72$\times$ & 0.218 & $+$0.040 & $+$0.045 & $-$0.51 & 2.80$\times$ & 0.228 & $+$0.041 & $+$0.048 & $-$0.45 \\
\quad Tolerance doubling off & 2.67$\times$ & 0.174 & $-$0.004 & $+$0.005 & $-$0.43 & 2.75$\times$ & 0.182 & $-$0.005 & $+$0.007 & $-$0.47 \\
\midrule
\emph{HunyuanVideo 1.0} & \multicolumn{5}{c}{$G=0.122$} & \multicolumn{5}{c}{$G=0.177$} \\
\rowcolor{ourshade}\cache{} (full design) & 2.82$\times$ & 0.027 &  &  &  & 3.29$\times$ & 0.047 &  &  &  \\
\quad Correction off & 2.85$\times$ & 0.065 & $+$0.039 & $+$0.037 & $-$3.16 & 3.34$\times$ & 0.100 & $+$0.053 & $+$0.050 & $-$2.34 \\
\quad Tolerance doubling off & 2.57$\times$ & 0.015 & $-$0.011 & $-$0.004 & {\color{nsgrey}$-$0.11} & 3.05$\times$ & 0.032 & $-$0.015 & $-$0.004 & {\color{nsgrey}$-$0.33} \\
\midrule
\emph{HunyuanVideo-1.5} & \multicolumn{5}{c}{$G=0.185$} & \multicolumn{5}{c}{$G=0.215$} \\
\rowcolor{ourshade}\cache{} (full design) & 2.84$\times$ & 0.096 &  &  &  & 3.04$\times$ & 0.107 &  &  &  \\
\quad Correction off & 2.93$\times$ & 0.139 & $+$0.042 & $+$0.038 & {\color{nsgrey}$-$0.04} & 3.15$\times$ & 0.156 & $+$0.049 & $+$0.040 & {\color{nsgrey}$+$0.17} \\
\quad Guidance cutoff off & 2.63$\times$ & 0.101 & $+$0.004 & $+$0.019 & $-$1.37 & 2.83$\times$ & 0.114 & $+$0.006 & $+$0.018 & $-$1.04 \\
\quad Cutoff and correction off & 2.72$\times$ & 0.115 & $+$0.019 & $+$0.025 & $-$0.86 & 2.93$\times$ & 0.132 & $+$0.025 & $+$0.030 & $-$0.74 \\
\quad Tolerance doubling off & 2.59$\times$ & 0.091 & $-$0.006 & $+$0.012 & $-$1.23 & 2.79$\times$ & 0.102 & $-$0.005 & $+$0.009 & $-$0.96 \\
\midrule
\emph{MiniMax H3} & \multicolumn{5}{c}{$G=0.957$} & \multicolumn{5}{c}{$G=1.138$} \\
\rowcolor{ourshade}\cache{} (full design) & 3.52$\times$ & 0.169 &  &  &  & 3.83$\times$ & 0.202 &  &  &  \\
\quad Correction off & 3.54$\times$ & 0.183 & $+$0.014 & $+$0.018 & {\color{nsgrey}$-$0.28} & 3.88$\times$ & 0.219 & $+$0.017 & $+$0.014 & {\color{nsgrey}$-$0.15} \\
\quad Tolerance doubling off & 3.40$\times$ & 0.158 & $-$0.010 & $+$0.011 & $-$0.77 & 3.71$\times$ & 0.194 & $-$0.008 & {\color{nsgrey}$+$0.002} & $-$0.32 \\
\midrule
\emph{FLUX.1-dev} & \multicolumn{5}{c}{$G=0.475$} & \multicolumn{5}{c}{$G=0.597$} \\
\rowcolor{ourshade}\cache{} (full design) & 3.42$\times$ & 0.117 &  &  &  & 3.85$\times$ & 0.156 &  &  &  \\
\quad Correction off & 3.50$\times$ & 0.163 & $+$0.046 & $+$0.037 & $-$1.03 & 3.93$\times$ & 0.199 & $+$0.043 & $+$0.038 & $-$0.78 \\
\quad Tolerance doubling off & 2.90$\times$ & 0.083 & $-$0.035 & {\color{nsgrey}$+$0.006} & $-$1.37 & 3.31$\times$ & 0.114 & $-$0.041 & {\color{nsgrey}$+$0.005} & $-$1.30 \\
\quad Step-index weights & 3.43$\times$ & 0.126 & $+$0.008 & $+$0.007 & $-$0.30 & 3.85$\times$ & 0.164 & $+$0.008 & $+$0.008 & $-$0.24 \\
\midrule
\emph{Qwen-Image-2512} & \multicolumn{5}{c}{$G=0.48$} & \multicolumn{5}{c}{$G=0.72$} \\
\rowcolor{ourshade}\cache{} (full design) & 2.74$\times$ & 0.051 &  &  &  & 3.52$\times$ & 0.095 &  &  &  \\
\quad Correction off & 2.85$\times$ & 0.081 & $+$0.030 & $+$0.023 & $-$0.83 & 3.67$\times$ & 0.146 & $+$0.052 & $+$0.039 & $-$0.75 \\
\quad Tolerance doubling off & 2.10$\times$ & 0.032 & $-$0.019 & $+$0.006 & $-$2.04 & 2.73$\times$ & 0.059 & $-$0.036 & $+$0.007 & $-$1.61 \\
\bottomrule
\end{tabular}

\vspace{6pt}
Guard off, FLUX.1-dev\\[3pt]
\setlength{\tabcolsep}{7pt}
\begin{tabular}{@{}l r rr rr@{}}
\toprule
 & & \multicolumn{2}{c}{LPIPS} & $\Delta$LPIPS & $\Delta$PSNR (dB) \\
\cmidrule(lr){3-4}
$G$ & Speed-up & full design & guard off & same $G$ & same speed-up \\
\midrule
$0.48$ & 3.44$\times$ & 0.120 & 0.134 & $+$0.014 & {\color{nsgrey}$-$0.06} \\
$0.72$ & 4.23$\times$ & 0.193 & 0.221 & $+$0.028 & $-$0.09 \\
$1$ & 4.83$\times$ & 0.256 & 0.290 & $+$0.034 & $-$0.09 \\
$2.1$ & 6.09$\times$ & 0.388 & 0.426 & $+$0.038 & {\color{nsgrey}$-$0.01} \\
\bottomrule
\end{tabular}
\end{table*}

\section{Ablations}
\label{sec:supp-ablations}
\label{sec:supp-dev-reads}
\label{sec:supp-landing}

\Cref{tab:ablation-full} extends \cref{tab:ablation} to more models and to two values of $G$ per model.
The step-index variant uses \cache{}'s skip decisions, and every other variant makes its own.

\paragraph{The guard on the multistep solvers.}
On UniPC and DPM-Solver++ a large correction does harm only at a run's last step.
Under SeaCache on Wan2.1-14B without a bound, a hold of $15$ steps or more that is corrected one or two steps before the end lowers LPIPS by $0.016$ against SeaCache alone, and one corrected at the last step raises it by $0.047$.
\cache{}'s own corrections at the last step never reach the bound of $0.2$, so it changes none of its runs.

\makeatletter
\@ifundefined{c@proposition}{\newtheorem{proposition}{Proposition}}{}
\@ifundefined{c@claim}{\newtheorem{claim}{Claim}}{}
\providecommand{\texorpdfstring}[2]{#1}
\makeatother

\section{Analysis of the correction}
\label{app:proof}

Notation follows \cref{sec:method}.
On a flow-matching model the output $m$ is the velocity $v$.
A held output is one reused at the skipped steps, and $x_a^{+}$ is the latent a skipped interval starts from, the $x_a$ of \cref{sec:method}.
$\alpha$ and $\sigma$ are the signal and noise coefficients at a step, with $\alpha=1-\sigma$ on a flow schedule, and $\lambda=\log(\alpha/\sigma)$.
The identities below are in exact arithmetic.

\subsection{The long step}
\label{sec:proof-longstep}
\label{sec:proof-telescoping}
\label{sec:proof-instances}

Consider a solver whose update with a held output $m$ is an affine map of the latent,
\begin{equation}
  x_{i+1} = A(\sigma_{i+1}, \sigma_i)\, x_i + B(\sigma_{i+1}, \sigma_i)\, m ,
  \label{eq:affine}
\end{equation}
whose coefficients compose along the schedule,
\begin{equation}
\begin{aligned}
  A(t'', t')\, A(t', t) &= A(t'', t), \\
  A(t'', t')\, B(t', t) + B(t'', t') &= B(t'', t).
\end{aligned}
\label{eq:compose}
\end{equation}
Any step that solves a linear ODE $\mathrm{d}x/\mathrm{d}t = p(t)\,x + q(t)\,m$ over the step composes this way, by uniqueness of the solution through a given point: flow Euler with a held velocity or clean estimate, DDIM~\cite{ddim} with a held noise or clean estimate, and the first-order DPM-Solver~\cite{dpmsolver}, DPM-Solver++~\cite{dpmsolverpp} and UniPC~\cite{unipc} steps, when the held quantity is the one the solver stores.
Every model we evaluate outputs a velocity.
At order two, as the paper runs UniPC and DPM-Solver++, a held interval is the long step only up to the solver's second-order terms.

\begin{proposition}[the long step]
\label{prop:longstep}
Hold the output $m_a$ from step $a$ to step $b$ under \cref{eq:affine,eq:compose}. Then
\begin{equation}
  x_b^{-} = A(\sigma_b, \sigma_a)\, x_a^{+} + B(\sigma_b, \sigma_a)\, m_a ,
  \label{eq:longstep}
\end{equation}
the latent of one step from $x_a^{+}$ at $\sigma_a$ to $\sigma_b$ with the output $m_a$.
Holding $m_a$ across the skipped steps and dropping those steps from the schedule give the same latent at $b$, so a caching method that holds an output on such a solver is the same solver run on the steps at which the network was evaluated.
\end{proposition}

\paragraph{Proof.}
After one step the state is $A(\sigma_{a+1},\sigma_a)x_a^{+}+B(\sigma_{a+1},\sigma_a)m_a$.
If the expression holds at step $j$, substituting it into the next update and applying \cref{eq:compose} gives it at $j+1$, and induction reaches $b$.\hfill$\square$

On flow Euler with the velocity held this is \cref{eq:longstep-euler}, and AutoTarget~\cite{autotarget} states the same identity when relating velocity, clean-endpoint and noise-endpoint caches.
Residual reuse lies outside it: with EasyCache's reused output $x_i+(m_a-x_a)$ the skipped steps are Euler steps of $\mathrm{d}x/\mathrm{d}\sigma=x+(m_a-x_a)$, which Euler does not solve exactly, so they do not compose.

\subsection{UniPC under a held output}
\label{sec:proof-unipc}

UniPC~\cite{unipc} corrects a predicted state using the output evaluated there, then reuses that output for its next prediction without another network evaluation.
Write $\bar m_i$ for the clean estimate stored in UniPC's history, distinct from the raw velocity $v_i$ supplied to the scheduler.
Superscripts $\mathrm{p}$ and $\mathrm{c}$ refer to UniPC's own predictor and corrector.

Let $s_0$ and $s_1$ be the previous two steps, $h_\lambda=\lambda_t-\lambda_{s_0}$,
$r=(\lambda_{s_1}-\lambda_{s_0})/h_\lambda$, and $B_h=e^{-h_\lambda}-1$, the Wan schedulers' bh2 setting.
The first-order update is
$y_t=(\sigma_t/\sigma_{s_0})x_{s_0}^{\mathrm{c}}-\alpha_t B_h\bar m_{s_0}$.
At solver order two, the predictor and corrector have the forms
\begin{equation}
\begin{aligned}
  x_t^{\mathrm{p}} &= y_t-\alpha_t B_h\tfrac12 D_1,\\
  x_t^{\mathrm{c}} &= y_t-\alpha_t B_h(\rho_1D_1+\rho_2D_{1,t}),
\end{aligned}
\label{eq:unipc}
\end{equation}
where $D_1=(\bar m_{s_1}-\bar m_{s_0})/r$,
$D_{1,t}=\bar m_t-\bar m_{s_0}$, and $(\rho_1,\rho_2)$ solve the scheduler's coefficient system in $r$ and $h_\lambda$.

\paragraph{The held history.}
The cache holds the raw velocity, and the scheduler converts it using its incoming sample,
$\bar m_i=x_i^{\mathrm{p}}-\sigma_i v_a$.
The stored estimates at the skipped steps therefore differ only through the latent, so on a flow schedule, with $m$ the raw velocity, the difference the solver forms at $b$ is $\bar m_b-\bar m_{b-1}=-\sigma_b(m_b-m_a)$ up to the corrector's move at $b-1$ and the predictor's second-order term into $b$.
That is the change of the whole interval where the uncached run's difference is the change of one step, larger by the ratio of the interval's width to its last step's for an output linear in $\sigma$, about $n+1$ on equal steps.
UniPC uses it twice at $b$, as $D_{1,t}$ in the corrector into $b$ and as $D_1$ in the predictor out of it, and DPM-Solver++(2M)~\cite{dpmsolverpp} once, in the second-order term of the step out of $b$.

\paragraph{The correction.}
\Cref{eq:blend} interpolates raw velocities, and the solver converts them at the re-integrated steps and rebuilds its history together with the trajectory.
The saved state is the one before the solver's update at $a$, the step where the network last ran, so the first re-integrated update repeats the corrector for the move into $a$ with the blended output in place of $m_a$.
After the correction the two newest entries of the history are the solver's conversions of $\hat m_{b-2}$ and $\hat m_{b-1}$ at the re-integrated latents.

\subsection{The correction's weights}
\label{sec:proof-quadrature}

Let the sub-step widths be $h_i=\sigma_i-\sigma_{i+1}$,
$i=a,\ldots,b-1$, with $H=\sigma_a-\sigma_b=\sum_i h_i$.
\Cref{eq:blend} evaluates the interpolation at each step's midpoint, with weight $w_i$.
Evaluating it at the step's noise level instead gives the weight $\omega_i=(\sigma_a-\sigma_i)/H$, so $w_i=\omega_i+h_i/(2H)$.

\paragraph{The closed form on flow Euler.}
Under a held velocity, \cref{prop:longstep} gives
$x_b^{-}=x_a^{+}-H m_a$.
Re-integrating with weights $\eta_i$ gives
\begin{equation}
\begin{aligned}
  x_b^{+}
  &=x_a^{+}-\sum_i h_i\big[m_a+\eta_i(m_b-m_a)\big]\\
  &=x_b^{-}-\Big(\sum_i h_i\eta_i\Big)(m_b-m_a).
\end{aligned}
\label{eq:closedform-sum}
\end{equation}
For the noise-level weights $\sum_i h_i\omega_i=(H^2-\sum_i h_i^2)/(2H)$.
The midpoint weights add $\sum_i h_i^2/(2H)$ to this sum, which gives
$x_b^{+}=x_a^{+}-H(m_a+m_b)/2$, exactly \cref{eq:closedform}: the trapezoidal rule over the interval, for any step spacing.

\paragraph{Why these weights.}
Against the uncached run the two sets of weights differ at leading order (\cref{sec:proof-order}), so we measured both.
For the methods that reuse an output, the midpoint weights gave lower LPIPS than the noise-level weights on the Wan models in development runs, were ahead in $17$ of $24$ cells on FLUX and tied on HunyuanVideo 1.0.
For the methods that forecast, the noise-level weights gave lower LPIPS, by $0.005$ to $0.029$ under TaylorSeer and SoftCache with a tie on FLUX, so those methods use them.

\subsection{Local error}
\label{sec:proof-order}

\begin{proposition}[local error on flow Euler]
\label{prop:order}
Let the velocity field be twice continuously differentiable near the trajectory across a skipped interval of width $H=\sigma_a-\sigma_b$.
On flow Euler the held long step~\eqref{eq:longstep-euler} has local error $O(H^2)$.
The corrected endpoint~\eqref{eq:closedform} is Heun's explicit trapezoidal step, with local error $O(H^3)$.
Both hold when an output is evaluated at the provisional state of its step, as Heun's method does at $b$ and as a chain of corrected intervals of comparable width does at $a$.
\end{proposition}
Let $x(\sigma)$ solve $\mathrm{d}x/\mathrm{d}\sigma=v(x,\sigma)$ from $x(\sigma_a)=x_a^{+}$, with $v$ twice continuously differentiable near the trajectory, and write $H=\sigma_a-\sigma_b$ and $\dot v$ for the derivative of $v$ along the trajectory.

\paragraph{The long Euler step.}
Expanding the solution, $x(\sigma_b)=x_a^{+}-Hv_a+\tfrac12H^2\dot v_a+O(H^3)$, so the held step $x_b^{-}=x_a^{+}-Hv_a$ has local error, the exact endpoint minus the computed one, $\tfrac12H^2\dot v_a+O(H^3)$.
This is the error of one Euler step of width $H$, whatever the number of skipped steps (\cref{prop:longstep}).

\paragraph{The corrected endpoint.}
By \cref{eq:closedform}, $x_b^{+}=x_a^{+}-\tfrac12H\big(v_a+v(x_b^{-},\sigma_b)\big)$, Heun's method over the interval, whose local error is $O(H^3)$~\cite{edm}.
Since $x_b^{-}-x(\sigma_b)=O(H^2)$, the output at $b$ satisfies $v(x_b^{-},\sigma_b)=v(x(\sigma_b),\sigma_b)+O(H^2)$, and it enters the trapezoidal sum with weight $\tfrac12H$, so it perturbs the endpoint by $O(H^3)$.
In a chain of intervals the output at $a$ is the one evaluated at $x_a^{-}$, before the correction there moved the state by $O(H^2)$.
It enters the held step with weight $H$ and the trapezoidal sum with weight $\tfrac12H$, so it perturbs both endpoints by $O(H^3)$ and changes neither order.
That is the order of the trapezoidal quadrature error itself, which is $O(H^3)$ for a twice continuously differentiable output.\hfill$\square$

\paragraph{Against the uncached run.}
The tables compare with the uncached run, not with the exact solution.
Take $n$ skipped steps of equal width $h$ on flow Euler, with both runs starting the interval from the same latent and an output that varies smoothly across it.
To leading order the held endpoint differs from the uncached run's by $\tfrac12n(n+1)h^2\dot v$, and the corrected endpoint by $\tfrac12(n+1)h^2\dot v$, the uncached run's own one-step errors over the interval.
The correction therefore removes the share $1-1/n$ of the drift: nothing at one skipped step, then a half, two thirds and four fifths at two, three and five.
The law is for the latent at leading order, and \cref{fig:supp-holdwidth} measures the same shape in LPIPS: the gain is smallest at one skipped step and grows with the width at every starting point but the earliest on FLUX.1-dev.

\newpage
\section{Code and records}
\label{sec:supp-release}

The code will be made publicly available: the implementation, every caching method's port, the prompt lists and the configurations.
The record and scores of every run behind this paper will be released with it as a data archive, together with the scripts that regenerate the result tables and plots from them.
The model weights are used under their own terms, and generated clips will be released where a licence allows.

\end{document}